\documentclass[twoside]{article}

\usepackage[preprint]{aistats2027}
\usepackage[round]{natbib}

\usepackage{hyperref}
\usepackage{url}
\usepackage{cite}
\usepackage{amsmath,amssymb,amsfonts}
\usepackage{algorithmic}
\usepackage{graphicx}
\usepackage{textcomp}
\usepackage[x11names]{xcolor}

\usepackage{array}
\usepackage{mathtools}
\usepackage{tcolorbox}
\usepackage{color}
\usepackage{theorem}
\usepackage{amssymb}
\usepackage{caption}
\usepackage{subcaption}
\usepackage{cite,hyperref}
\usepackage{cases}
\usepackage{url}
\usepackage{algorithm}
\usepackage{enumitem}
\usepackage{multirow}
\usepackage{hhline}
\usepackage{symbolDef}
\usepackage{booktabs} 
\usepackage{theorem}
\usepackage{titletoc}
\newtheorem{theorem}{\bf Theorem}
\newtheorem{corollary}{\bf Corollary}
\newtheorem{lemma}{\bf Lemma}
\newtheorem{proposition}{\bf Proposition}

\def \QED {$\blacksquare$}
\newenvironment{myproof}[1][$\!\!$]{{\noindent\bf Proof #1. }}
                         {\hfill\QED\medskip}

\usepackage{tikz}
\usepackage{graphicx} % Required for \resizebox
\usetikzlibrary{positioning, shapes.geometric, arrows.meta, calc, fit}
\usetikzlibrary{backgrounds, fit}

\newcommand{\cune}{CUNE}
\newcommand{\Op}{\mathcal{O}_P}
\usepackage{tikz}
\usetikzlibrary{shapes,arrows}
\usepackage{moresize}
\usepackage{pgfplots}
\usepackage{wrapfig}
\pgfplotsset{compat=1.17}
\pgfplotstableset{col sep=comma}
\begin{document}



\twocolumn[

\aistatstitle{Cumulant Neural Networks}

\aistatsauthor{ Andrea Cavallo \And Elvin Isufi }

\aistatsaddress{ Delft University of Technology, Delft, Netherlands \\ \texttt{\{a.cavallo, e.isufi-1\}@tudelft.nl} } ]

\begin{abstract}
Relational inductive biases encode known structure among data variables into neural networks, improving parameter efficiency and generalization. If these relations are unknown, statistical moments can provide a proxy for them. For example, CoVariance Neural Networks (VNNs) use the sample covariance as a graph inductive bias. This draws analogies with Principal Component Analysis (PCA), and improves expressivity and stability to finite-sample errors. Yet, the covariance captures only pairwise relations, thus neglecting multi-way interactions and non-Gaussian behaviors. To fill this gap, we introduce CUmulant NEural networks (CUNEs), graph neural networks that use fourth-order cumulants, contracted into a bank of graphs, as relational inductive biases. Via graph-spectral analysis, we show that CUNEs are the counterpart of algebraic Independent Component Analysis in the same way VNNs are of PCA. We prove that CUNEs are stable to finite-sample estimation errors of covariances and cumulants, with a perturbation that depends on the sharpness of the learned filters instead of the separation or absolute kurtosis of the sources in the data, as for algebraic ICA. On synthetic and real electrocardiography data, CUNEs outperform algebraic and neural baselines, with the largest gains when labels are scarce.

\end{abstract}

\section{Introduction}
\label{sec:intro}

Relational inductive biases~\citep{battaglia2018relational,bronstein2017geometric} specify which entities of the data interact and process every interaction with a shared rule. For example, a convolution on images relates neighboring pixels, on graphs connected nodes. The rule has a fixed number of parameters regardless of the number of entities, which restricts the degrees of freedom of the model and improves generalization. However, the paradigm requires a known structure (grids, graphs), which might be unavailable.

If the structure is unknown it can be inferred from the data~\citep[Section~4.1.2]{battaglia2018relational}, and statistical moments are a principled source. The covariance quantifies how strongly each pair of variables co-varies, i.e., a pairwise relational structure; higher-order cumulants quantify the multi-way dependence that no pairwise structure expresses, and vanish for Gaussian data. The order of the moment therefore sets the order of the relations the bias can encode. Cumulants are useful for modeling across applications, such as co-activation patterns in brain regions \citep{hindriks2024higher,santoro2023higher}, multi-way transmission in epidemic spreading \citep{santoro2023higher}, and non-Gaussian co-fluctuations in financial time series \citep{santoro2023higher,palomar2024portfolio}. 

Due to their effectiveness in providing structural information, covariances are often employed as inductive biases in neural networks, mostly as graphs. While in some works this approach is heuristic~\citep{bessadok2022graph,li2021braingnn,liao2022deep,li2021modeling}, coVariance Neural Networks (VNNs)~\citep{sihag2022covariance,sihag2026learning} theoretically study the framework of graph neural networks applied on a graph defined by the data sample covariance. Their main findings are that VNNs draw analogies with Principal Component Analysis (PCA), since via graph spectral analysis they learn polynomial filtering functions in the same space where PCA projects data; they are provably more stable than PCA to finite-sample estimation errors; and they inherit advantageous properties of GNNs such as reduced number of parameters and transferability across dimensionalities and resolutions~\citep{sihag2023transferablility}. This analysis provides a deep connection between statistics-based data processing techniques like PCA and neural learning with inductive biases. However, the current analysis is limited to covariance information, which is insufficient in several real-world complex systems. 

To fill this gap, we introduce and study CUmulant NEural networks (CUNEs), graph-based neural networks that leverage data cumulants as relational inductive biases to solve a downstream task. CUNEs consist of two stages: the covariance stage uses the sample covariance as a graph, while the higher-order stage operates on graphs defined by matrix projections of the data cumulants.
Similarly to how VNNs draw analogies with PCA, we show that via graph-spectral analysis that CUNEs are connected to algebraic Independent Component Analysis (ICA, in particular FOBI~\citep{cardoso1989source} and JADE~\citep{cardoso1993blind} implementations), where cumulants are used to identify independent sources underlying observations. Since a statistics-based inductive bias is inherently subject to estimation errors, we bound CUNEs' response to such perturbations, whose stability is governed by the learned frequency response rather than by how well the sources are separated in the cumulant bank, which conditions the estimates of algebraic ICA.
Moreover, CUNEs are trained end-to-end on a downstream task, ensuring that cumulant information is processed in a task-aware manner. This differs from traditional pipelines relying on ICA for task-agnostic feature preprocessing~\citep{yang2011independent,yu2008integration,huang2006independent,villa2011hyperspectral,falco2014study}, which might discard task-relevant information and be detrimental for performance.
Finally, we empirically show that, on synthetic and real electrocardiography data, CUNEs outperform algebraic and neural baselines, demonstrating the practical value of cumulant-based relational biases, and achieve stable performance under statistical perturbations.

\section{Preliminaries}
\label{sec:preliminaries}

\smallskip \noindent \textbf{Setting and Higher-Order Statistics.}
Consider $T$ observations, independent unless otherwise stated, of an $N$-dimensional zero-mean random vector $\vcx = [x_1, \dots, x_N]^\top \in \mathbb{R}^N$. The covariance matrix is $\mtC = \mathbb{E}[\vcx \vcx^\top]$, with empirical estimate $\mthC$.
To capture non-Gaussian characteristics, we utilize fourth-order moments and cumulants. The fourth-order moment of the variables $x_i, x_j, x_k, x_l$ is $\mathbb{E}[x_i x_j x_k x_l]$. The corresponding fourth-order cross-cumulant is defined element-wise as:
\begin{align}
\label{eq:cumulant_def}
\text{cum}(x_i, &x_j, x_k, x_l) = \mathbb{E}[x_i x_j x_k x_l] - \mathbb{E}[x_i x_j]\mathbb{E}[x_k x_l] \nonumber \\
& - \mathbb{E}[x_i x_k]\mathbb{E}[x_j x_l] - \mathbb{E}[x_i x_l]\mathbb{E}[x_j x_k].
\end{align}
Unlike raw moments, fourth-order cumulants vanish for Gaussian vectors and whenever one argument is independent of the others, so they isolate the multi-way dependence that the covariance cannot express. 

\smallskip \noindent \textbf{ICA, FOBI and JADE.}
ICA~\citep{hyvarinen2000independent,de2000introduction} models the observations as an unknown linear mixture $\vcx = \mtB\vcs$ of statistically independent, non-Gaussian sources $\vcs \in \mathbb{R}^D$, with mixing matrix $\mtB \in \mathbb{R}^{N\times D}$. Throughout, we consider the standard square case $D=N$ with $\mtB$ invertible.
% ; when $D<N$, the whitening step below also projects onto the $D$-dimensional signal subspace and what follows holds with $N$ replaced by $D$.
ICA aims to estimate a demixing matrix $\mthB$ such that the recovered signals $\vchs = \mthB\vcx$ approximate the true sources $\vcs$ up to scaling and permutation.
Algebraic ICA methods such as FOBI~\citep{cardoso1989source} and JADE~\citep{cardoso1993blind} compute $\mthB$ from fourth-order cumulants in two stages. First, a linear whitening transformation $\mtB_{\text{white}} \in \mathbb{R}^{N \times N}$, typically $\mtB_{\text{white}} = \mtC^{-1/2}$, is applied to the observations $\vcx$ to yield uncorrelated, unit-variance signals $\vcz = \mtB_{\text{white}} \vcx$. Under the model, $\vcz = \mtV\vcs$ with $\mtV = \mtC^{-1/2}\mtB$ orthogonal, so whitening reduces the unknown mixing to an unknown rotation.
Second, they exploit the fourth-order cumulants of the whitened signal $\vcz$ through the \emph{cumulant contraction} operator, defined for any matrix $\mtA \in \mathbb{R}^{N \times N}$ as
\begin{align}\label{eq:contraction_def}
[\mathcal{Q}_{\vcz}(\mtA)]_{ij} &= \mathbb{E}\big[(\vcz^\top \mtA \vcz)\, z_i z_j\big] - R_{ij}\,\text{tr}(\mtA \mtR) \\
 &- [\mtR \mtA \mtR]_{ij} - [\mtR \mtA^\top \mtR]_{ij}, \nonumber
\end{align}
where $\mtR = \mathbb{E}[\vcz\vcz^\top]$.
% , and \eqref{eq:contraction_def} is obtained by expanding~\eqref{eq:cumulant_def} in $[\mathcal{Q}_\vcz(\mtA)]_{ij} = \sum_{k,l} \text{cum}(z_i,z_j,z_k,z_l) A_{kl}$. 
% Since the cumulant is symmetric in $(k,l)$, $\mathcal{Q}_\vcz(\mtA)$ depends on $\mtA$ only through its symmetric part, so it is symmetric and linear in $\mtA$.
Under the model, there exists an orthogonal matrix $\mtV$ that diagonalizes $\mathcal{Q}_\vcz(\mtA)$ for every $\mtA$, and its columns are the whitened source directions. 
FOBI and JADE differ in which contractions they use to estimate $\mtV$.
FOBI uses the single matrix $\mathcal{Q}_\vcz(\mtI)$, whose eigenvalues under the ICA model are the excess kurtoses $\kappa_1,\dots,\kappa_N$ of the sources, and recovers $\mtV$ by eigendecomposition. This requires the source kurtoses to be distinct.
JADE constructs the set of cumulant matrices $\mathcal{M} = \{\mtM_{kl} \mid 1 \leq k \leq l \leq N\}$, $\mtM_{kl} = \zeta_{kl}\, \mathcal{Q}_{\vcz}(\vce_k \vce_l^\top)$, where $\vce_k$ is the $k$-th canonical basis vector of $\mathbb{R}^N$ and $\zeta_{kl} = \sqrt{2}$ if $k \neq l$, $\zeta_{kl} = 1$ otherwise. This remains identifiable with repeated non-zero kurtoses, at the cost of $\mathcal{O}(N^2)$ matrices.
Then, JADE estimates $\mtV$ by jointly diagonalizing all matrices in $\mathcal{M}$.
% via Joint Approximate Diagonalization, finding a rotation that maximizes the sum of squared diagonal elements across all matrices in $\mathcal{M}$, i.e.,
% $\sum_{k \leq l} \sum_{i=1}^{N}  [\mtV^\top \mtM_{kl} \mtV]_{ii} ^2.$
The final demixing matrix is $\mthB = \mtV^\top \mtB_{\text{white}}$. In practice, $\mtC$ is replaced by $\mthC$.

\smallskip \noindent \textbf{Covariance Filters and Neural Networks.}
Let $\mthC = \mthU\mthL\mthU^\top$ be the eigendecomposition of the sample covariance. A coVariance Filter (VF)~\citep{sihag2022covariance} processes a signal $\vcx \in \mathbb{R}^N$ as a polynomial in $\mthC$,
\begin{equation}\label{eq:cov_filter}
\mtH(\mthC)\,\vcx = \sum_{q=0}^Q \theta_q\, \mthC^q \vcx,
\end{equation}
with learnable coefficients $\theta_q \in \mathbb{R}$ and order $Q$. In the covariance eigenbasis, $\mthU^\top \mtH(\mthC)\vcx = \theta(\mthL)\,\mthU^\top\vcx$ with $\theta(\hat\lambda) = \sum_q \theta_q \hat\lambda^q$. That is, the filter projects the signal onto the principal directions, as PCA does, but instead of keeping the leading ones it applies a learned response $\theta(\hat\lambda_i)$ to each direction according to its variance $\hat\lambda_i$.
Formally, \eqref{eq:cov_filter} is a graph convolutional filter~\citep{isufi2024graph,gama2020graphs} in which $\mthC$ encodes the pairwise relations between the $N$ nodes (i.e., a graph shift operator).
To process multi-channel signals $\mtX \in \mathbb{R}^{N\times F}$ and map them to $F'$ features per node, while increasing expressivity, the filter is extended to a filter bank with weight matrices $\mtW_q \in \mathbb{R}^{F\times F'}$, followed by a non-linearity $\sigma(\cdot)$:
\begin{equation}\label{eq:vnn_layer}
\mtY = \sigma\Big(\sum_{q=0}^Q \mthC^q\, \mtX\, \mtW_q\Big).
\end{equation}
Stacking such layers yields a VNN~\citep{sihag2022covariance}.

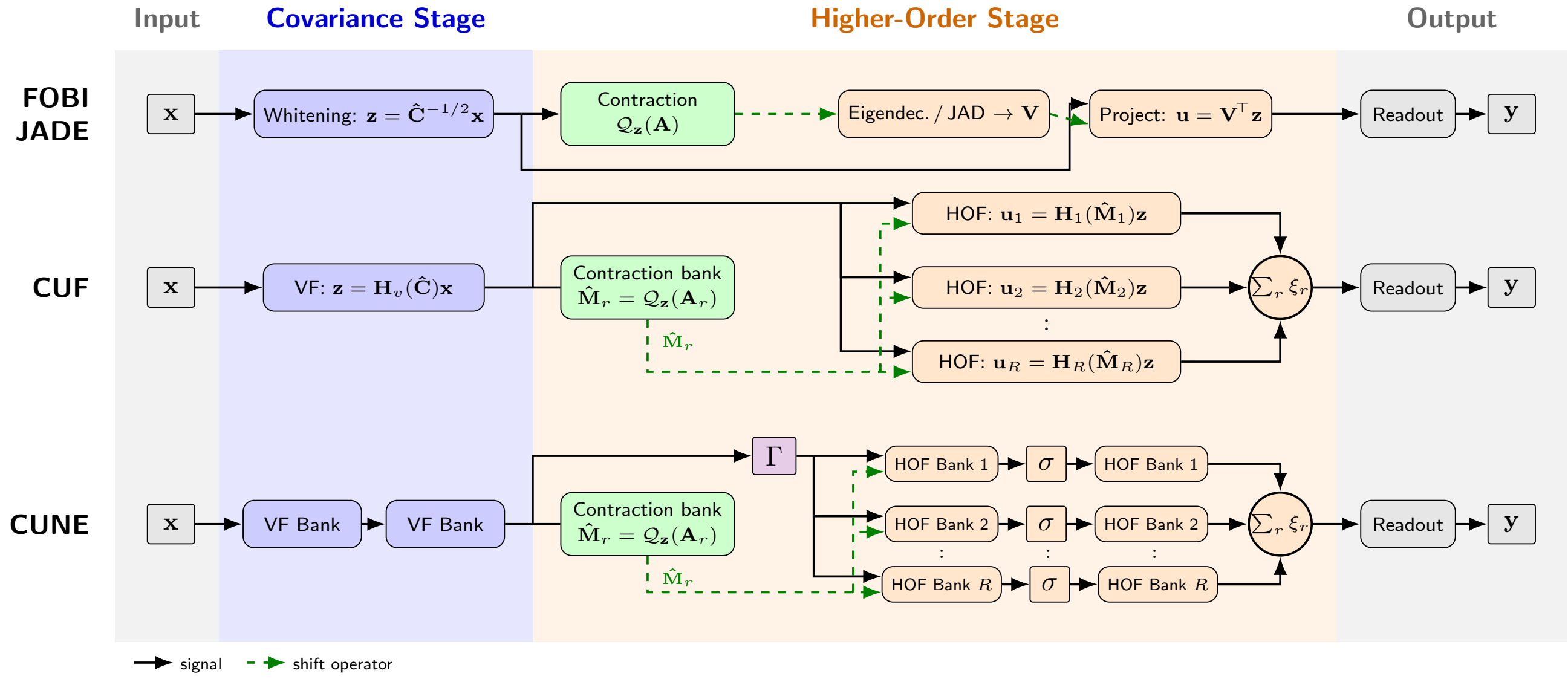
\begin{figure*}[t]
    \centering
    \resizebox{\textwidth}{!}{%
\begin{tikzpicture}[
    node distance=0.4cm and 0.6cm,
    inbox/.style={draw, rectangle, rounded corners=1pt, minimum width=0.6cm, minimum height=0.5cm, align=center, fill=gray!20, font=\sffamily\footnotesize},
    Wbox/.style={draw, rectangle, rounded corners, minimum width=1.5cm, minimum height=0.6cm, align=center, fill=blue!20, font=\sffamily\scriptsize},
    Bank/.style={draw, rectangle, rounded corners, minimum width=2.6cm, minimum height=0.6cm, align=center, fill=green!20, font=\sffamily\scriptsize},
    Gbox/.style={draw, rectangle, rounded corners=1pt, minimum width=0.55cm, minimum height=0.45cm, align=center, fill=violet!20, font=\normalsize},
    HOproc/.style={draw, rectangle, rounded corners, minimum width=3.4cm, minimum height=0.5cm, align=center, fill=orange!20, font=\sffamily\scriptsize},
    HOlayer/.style={draw, rectangle, rounded corners, minimum width=1.4cm, minimum height=0.45cm, align=center, fill=orange!20, font=\sffamily\tiny},
    HOsigma/.style={draw, rectangle, rounded corners=1pt, minimum width=0.5cm, minimum height=0.45cm, align=center, fill=orange!20, font=\normalsize},
    HOsum/.style={circle, draw, thick, minimum size=0.55cm, inner sep=0pt, fill=orange!20, font=\scriptsize},
    Outproc/.style={draw, rectangle, rounded corners, minimum width=1.2cm, minimum height=0.6cm, align=center, fill=gray!20, font=\sffamily\scriptsize},
    Outdata/.style={draw, rectangle, rounded corners=1pt, minimum width=0.6cm, minimum height=0.5cm, align=center, fill=gray!20, font=\sffamily\footnotesize},
    arrow/.style={-Latex, thick},
    oparrow/.style={-Latex, thick, dashed, green!50!black},
    rowlabel/.style={font=\sffamily\bfseries, align=right, anchor=east}
]

% ================= ROW 3: CUNE (bottom) =================
\node[inbox] (X3) {$\vcx$};
\node[Wbox, right=0.6cm of X3] (W3a) {VF Bank};
\node[Wbox, right=0.3cm of W3a] (W3b) {VF Bank};
\node[inner sep=0pt, fit=(W3a) (W3b)] (CovBankAnchor) {};

% contraction bank (operators), fed by the covariance stage
\node[Bank, right=0.7cm of W3b, minimum width=2.2cm, minimum height=0.8cm] (B3) {Contraction bank\\[1pt]$\mthM_r=\mathcal{Q}_{\vcz}(\mtA_r)$};

\node[HOlayer, right=1.9cm of B3] (H32a) {HOF Bank 2};
\node[HOsigma, right=0.35cm of H32a] (H32sig) {$\sigma$};
\node[HOlayer, right=0.35cm of H32sig] (H32b) {HOF Bank 2};
\node[HOlayer, above=0.3cm of H32a] (H31a) {HOF Bank 1};
\node[HOsigma, right=0.35cm of H31a] (H31sig) {$\sigma$};
\node[HOlayer, right=0.35cm of H31sig] (H31b) {HOF Bank 1};
\node[HOlayer, below=0.3cm of H32a] (H3Ka) {HOF Bank $R$};
\node[HOsigma, right=0.35cm of H3Ka] (H3Ksig) {$\sigma$};
\node[HOlayer, right=0.35cm of H3Ksig] (H3Kb) {HOF Bank $R$};
\path (H32a) -- (H3Ka) node[midway, font=\scriptsize] {:};
\path (H32sig) -- (H3Ksig) node[midway, font=\scriptsize] {:};
\path (H32b) -- (H3Kb) node[midway, font=\scriptsize] {:};
\node[HOsum, right=0.5cm of H32b] (Sum3) {$\textstyle\sum_r\xi_r$};
\node[inner sep=0pt, fit=(B3) (H31a) (H3Kb) (Sum3)] (HOAnchor3) {};
\node[Outproc, right=0.6cm of Sum3] (Task3) {Readout};
\node[Outdata, right=0.4cm of Task3] (Y3) {$\vcy$};

% entry points: signal enters each HOF at +0.1, operator at -0.1
\coordinate (sigin31) at ($(H31a.west)+(0,0.1)$);
\coordinate (sigin32) at ($(H32a.west)+(0,0.1)$);
\coordinate (sigin3K) at ($(H3Ka.west)+(0,0.1)$);
\coordinate (opin31)  at ($(H31a.west)+(0,-0.1)$);
\coordinate (opin32)  at ($(H32a.west)+(0,-0.1)$);
\coordinate (opin3K)  at ($(H3Ka.west)+(0,-0.1)$);
\coordinate (sbx3) at ($(H32a.west)+(-0.9,0)$);   % x of the signal bus
\coordinate (obx3) at ($(H32a.west)+(-0.4,0)$);   % x of the operator bus
\coordinate (gx3)  at ($(B3.east)+(0.5,0)$);      % x of the Gamma block

\draw[arrow] (X3) -- (W3a);
\draw[arrow] (W3a) -- (W3b);
% covariance-stage output: straight into the contraction bank, and up to the top lane
\coordinate (split3) at ($(B3.west)+(-0.35,0)$);
\draw[thick] (W3b.east) -- (split3) -- (B3.west);
% --- signal (top lane): split -> Gamma -> HOF Bank 1, bus down to the other branches
\node[Gbox] (G3) at (gx3 |- sigin31) {$\Gamma$};
\draw[arrow] (split3) |- (G3.west);
\draw[arrow] (G3.east) -- (sigin31);
\draw[arrow] (sbx3 |- sigin31) |- (sigin32);
\draw[arrow] (sbx3 |- sigin31) |- (sigin3K);
% --- operators (bottom lane): bank.south -> HOF Bank R, bus up to the other branches
\draw[oparrow] (B3.south) |- (opin3K);
\draw[oparrow] (obx3 |- opin3K) |- (opin32);
\draw[oparrow] (obx3 |- opin3K) |- (opin31);
\node[font=\sffamily\tiny, green!50!black, anchor=north west] at ($(B3.south)+(0.06,-0.03)$) {$\mthM_r$};
% --- branches and output
\draw[arrow] (H31a) -- (H31sig); \draw[arrow] (H31sig) -- (H31b);
\draw[arrow] (H32a) -- (H32sig); \draw[arrow] (H32sig) -- (H32b);
\draw[arrow] (H3Ka) -- (H3Ksig); \draw[arrow] (H3Ksig) -- (H3Kb);
\draw[arrow] (H31b.east) -| (Sum3.north);
\draw[arrow] (H32b.east) -- (Sum3.west);
\draw[arrow] (H3Kb.east) -| (Sum3.south);
\draw[arrow] (Sum3) -- (Task3);
\draw[arrow] (Task3) -- (Y3);

% ================= ROW 2: CUF (middle) =================
\def\yshiftICA{3.0cm}
\node[inbox] (X2) at ([yshift=\yshiftICA]X3) {$\vcx$};
\node[Wbox, minimum width=2.8cm] (W2) at ([yshift=\yshiftICA]CovBankAnchor.center) {VF: $\vcz=\mtH_v(\mthC)\vcx$};
\node[Bank, minimum width=2.2cm, minimum height=0.8cm] (B2) at ([yshift=\yshiftICA]B3.center) {Contraction bank\\[1pt]$\mthM_r=\mathcal{Q}_{\vcz}(\mtA_r)$};
\node[HOproc] (H2) at ([yshift=\yshiftICA]H32sig.center) {HOF: $\vcu_2=\mtH_2(\mthM_2)\vcz$};
\node[HOproc, above=0.4cm of H2] (H1) {HOF: $\vcu_1=\mtH_1(\mthM_1)\vcz$};
\node[HOproc, below=0.4cm of H2] (HK) {HOF: $\vcu_R=\mtH_R(\mthM_R)\vcz$};
\path (H2) -- (HK) node[midway, font=\footnotesize] {:};
\node[HOsum] (Sum2) at ([yshift=\yshiftICA]Sum3) {$\textstyle\sum_r\xi_r$};
\node[inner sep=0pt, fit=(B2) (H1) (HK) (Sum2)] (HOAnchor2) {};
\node[Outproc] (Task2) at ([yshift=\yshiftICA]Task3) {Readout};
\node[Outdata] (Y2) at ([yshift=\yshiftICA]Y3) {$\vcy$};

\coordinate (sigin21) at ($(H1.west)+(0,0.13)$);
\coordinate (sigin22) at ($(H2.west)+(0,0.13)$);
\coordinate (sigin2K) at ($(HK.west)+(0,0.13)$);
\coordinate (opin21)  at ($(H1.west)+(0,-0.13)$);
\coordinate (opin22)  at ($(H2.west)+(0,-0.13)$);
\coordinate (opin2K)  at ($(HK.west)+(0,-0.13)$);
\coordinate (sbx2) at ($(H2.west)+(-0.9,0)$);
\coordinate (obx2) at ($(H2.west)+(-0.4,0)$);

\draw[arrow] (X2) -- (W2);
\coordinate (split2) at ($(B2.west)+(-0.35,0)$);
\draw[thick] (W2.east) -- (split2) -- (B2.west);
% --- signal (top lane)
\draw[arrow] (split2) |- (sigin21);
\draw[arrow] (sbx2 |- sigin21) |- (sigin22);
\draw[arrow] (sbx2 |- sigin21) |- (sigin2K);
% --- operators (bottom lane)
\draw[oparrow] (B2.south) |- (opin2K);
\draw[oparrow] (obx2 |- opin2K) |- (opin22);
\draw[oparrow] (obx2 |- opin2K) |- (opin21);
\node[font=\sffamily\tiny, green!50!black, anchor=north west] at ($(B2.south)+(0.06,-0.03)$) {$\mthM_r$};
% --- output
\draw[arrow] (H1.east) -| (Sum2.north);
\draw[arrow] (H2.east) -- (Sum2.west);
\draw[arrow] (HK.east) -| (Sum2.south);
\draw[arrow] (Sum2) -- (Task2);
\draw[arrow] (Task2) -- (Y2);

% ================= ROW 1: FOBI / JADE (top) =================
\def\yshiftJADE{2.2cm}
\node[inbox] (X1) at ([yshift=\yshiftJADE]X2) {$\vcx$};
\node[Wbox, minimum width=2.8cm] (W1) at ([yshift=\yshiftJADE]W2) {Whitening: $\vcz=\mthC^{-1/2}\vcx$};
\node[Bank, minimum width=2.2cm, minimum height=0.8cm] (B1) at ([yshift=\yshiftJADE]B2.center) {Contraction\\[1pt]$\mathcal{Q}_{\vcz}(\mtA)$};
\node[HOproc, minimum width=2.0cm, minimum height=0.6cm] (DIAG) at ([yshift=\yshiftJADE, xshift=-1.3cm]H2.center) {Eigendec.\,/\,JAD $\to\mtV$};
\node[HOproc, minimum width=1.9cm, minimum height=0.6cm, right=0.5cm of DIAG] (PROJ) {Project: $\vcu=\mtV^{\!\top}\vcz$};
\node[Outproc] (Task1) at ([yshift=\yshiftJADE]Task2) {Readout};
\node[Outdata] (Y1) at ([yshift=\yshiftJADE]Y2) {$\vcy$};
\draw[arrow] (X1) -- (W1);
\coordinate (split1) at ($(W1.east)+(0.35,0)$);
\draw[thick] (W1.east) -- (split1);
\draw[arrow] (split1) -- (B1.west);
\draw[arrow] (split1) |- ($(B1.south)+(0,-0.3)$) -| ($(PROJ.west)+(-0.25,0)$) |- ($(PROJ.west)+(0,0.13)$);
\draw[oparrow] (B1) -- (DIAG);
\draw[oparrow] (DIAG.east) -- ($(PROJ.west)+(0,-0.13)$);
\draw[arrow] (PROJ) -- (Task1);
\draw[arrow] (Task1) -- (Y1);

% ================= LABELS =================
\node[rowlabel] at ([xshift=-0.6cm]X1.west) {FOBI\\JADE};
\node[rowlabel] at ([xshift=-0.6cm]X2.west) {CUF};
\node[rowlabel] at ([xshift=-0.6cm]X3.west) {CUNE};

% ================= BACKGROUNDS =================
\path (X3.west) ++(-0.4cm, 0) coordinate (X_min);
\path (X3.east) -- (W3a.west) coordinate[midway] (X_in_w);
\path (W3b.east) -- (B3.west) coordinate[midway] (X_w_ho);
\path (Sum3.east) -- (Task3.west) coordinate[midway] (X_ho_out);
\path (Y3.east) ++(0.4cm, 0) coordinate (X_max);
\path (B1.north) ++(0, 0.4cm) coordinate (Y_max);
\path (H3Kb.south) ++(0, -0.5cm) coordinate (Y_min);
\begin{scope}[on background layer]
    \fill[gray!10] (X_min |- Y_min) rectangle (X_in_w |- Y_max);
    \path (X_min |- Y_max) -- (X_in_w |- Y_max) node[midway, above=0.1cm, font=\sffamily\bfseries, text=gray!80!black] {Input};
    \fill[blue!10] (X_in_w |- Y_min) rectangle (X_w_ho |- Y_max);
    \path (X_in_w |- Y_max) -- (X_w_ho |- Y_max) node[midway, above=0.1cm, font=\sffamily\bfseries, text=blue!80!black] {Covariance Stage};
    \fill[orange!10] (X_w_ho |- Y_min) rectangle (X_ho_out |- Y_max);
    \path (X_w_ho |- Y_max) -- (X_ho_out |- Y_max) node[midway, above=0.1cm, font=\sffamily\bfseries, text=orange!80!black] {Higher-Order Stage};
    \fill[gray!10] (X_ho_out |- Y_min) rectangle (X_max |- Y_max);
    \path (X_ho_out |- Y_max) -- (X_max |- Y_max) node[midway, above=0.1cm, font=\sffamily\bfseries, text=gray!80!black] {Output};
\end{scope}
% legend for edge types
\node[font=\sffamily\tiny, anchor=north west] at ($(X_min |- Y_min)+(0.1,-0.05)$) {\tikz\draw[arrow](0,0)--(0.5,0); signal \quad \tikz\draw[oparrow](0,0)--(0.5,0); shift operator};
\end{tikzpicture}%
    }
    \caption{Comparison between algebraic ICA (FOBI and JADE), CUF, and CUNE. FOBI and JADE fix the contraction ($\mtA=\mtI$, resp.\ $\mtA=\vce_k\vce_l^\top$), recover the source basis $\mtV$ by eigendecomposition or joint diagonalization, and are followed by a separately trained readout. CUF and CUNE use the identity or learned directions $\mtA_r=\vca_r\vca_r^\top$, replace the diagonalization with polynomial higher-order filters (HOFs) on $\mthM_r$, and are trained end-to-end with the readout. In the CUNE, $\Gamma$ turns the covariance-stage output into the node features of the higher-order stage, while the contraction bank is computed from that output directly. The banks of VFs and HOFs are composed of multiple filters in parallel as per~\eqref{eq:cov_filterbanks}.}
    \label{fig:comparative_architecture}
\end{figure*}

 \section{Cumulant Filters and Neural Networks}
\label{sec:cuf_cune_def}
 
The building block of CUNEs is the CUmulant Filter (CUF), consisting of two stages: a covariance stage and a higher-order stage, following the whitening-projection stages of FOBI/JADE. Unlike ICA methods, however, these stages are implemented by graph filters on a graph defined by covariance or cumulants, as we elaborate next. 
Figure~\ref{fig:comparative_architecture} summarizes the implementation of FOBI/JADE, CUFs and CUNEs.

\smallskip \noindent \textbf{Covariance Stage.}
The covariance stage of the CUF is a VF as in~\eqref{eq:cov_filter}: $\vcz = \mtH_v(\mthC) \vcx =  \sum_{q=0}^Q \theta_q \mthC^q \vcx$.

\smallskip \noindent \textbf{Higher-Order Stage.}
The higher-order stage of the CUF is a multi-graph filterbank whose shift operators are cumulant contractions of the output of the covariance stage.
Specifically, given a bank of $R$ contraction matrices $\{\mtA_r\}_{r=1}^R$, $\mtA_r \in \mathbb{R}^{N\times N}$ symmetric (whose choice we discuss below), we compute the matrices $\mttM_r = \mathcal{Q}_{\vcz}(\mtA_r)$, $r=1,\dots,R$, using~\eqref{eq:contraction_def} on the centered output signals of the covariance stage $\vcz$.
% \textcolor{red}{, estimated from the $T$ observations.
% $\{\vcz_t\}_{t=1}^T$ available for the datum (see the appendix)}. 
To avoid numerical issues while preserving the relative scale of the $R$ matrices, we normalize them jointly by the largest spectral norm, i.e., $\mthM_r = \mttM_r / \max_{r'} \|\mttM_{r'}\|_2$.
We use these matrices as shift operators of graph convolutional filters that we term Higher-Order Filters (HOFs).
We aggregate the outputs of the HOFs via a convex combination with coefficients $\xi_r$ (e.g., $\xi_r = 1/R$ for averaging).
Overall, the higher-order stage reads
\begin{equation}
\vcy = \sum_{r=1}^R \xi_r \mtH_r(\mthM_r) \vcz = \sum_{r=1}^R \xi_r \left( \sum_{q=0}^Q \phi_{r,q} \mthM_r^q \right) \vcz,\label{eq:jad_filter}
\end{equation}
where $\phi_{r,q}$ are learnable parameters of the $r$-th filter.

\smallskip \noindent \textbf{Contractions.}
Since $\mathcal{Q}_\vcz(\cdot)$ is linear in its argument and all its outputs share the eigenbasis $\mtV$ under the ICA model, the bank $\{\mtA_r\}$ determines which fourth-order dependencies the HOFs see, in the same way the type of contractions distinguishes FOBI from JADE. We consider two variants.
\emph{(i) Identity} ($R=1$, $\mtA_1 = \mtI$): the shift operator is the FOBI matrix $\mathcal{Q}_\vcz(\mtI)$.
\emph{(ii) Learned} ($\mtA_r = \vca_r \vca_r^\top$, $r = 1,\dots,R$): the contraction directions $\vca_r \in \mathbb{R}^N$, $\|\vca_r\|_2 = 1$, are trainable parameters optimized end-to-end together with the filter coefficients, so that the network selects which fourth-order dependencies each HOF sees (i.e., it learns the relational structure). 
% Under the ICA model the eigenvalue of source $m$ in branch $r$ is $\kappa_m (\vcv_m^\top \vca_r)^2$, i.e., its kurtosis weighted by its alignment with $\vca_r$. 
A suitable direction separates all sources whenever at most one is Gaussian, and multiple directions increase the separation margin of each pair across the bank, as in JADE.
We initialize $\vca_r$ at random.

\smallskip \noindent \textbf{Generalization to Neural Networks.}
To increase the expressivity of the model and handle multi-dimensional feature transformations, we extend the single-channel filters of CUFs to multi-layer filterbank architectures, and we add non-linearities in the higher-order stage.
Consider $L_c$ layers in the covariance stage and $L_h$ layers in the higher-order stage, $L = L_c + L_h$, and consider a data record that consists of $B$ observations $\{\mtX_b\}_{b=1}^B$, $\mtX_b \in \mathbb{R}^{N\times F_0}$.
% : for sample-level tasks $T=1$ and $\mthC$, $\{\mthM_r\}$ are estimated from the training pool; for record-level tasks $T$ is the record length and they are estimated from the datum itself.}
Let the latent representations at layer $\ell$ be collected in the matrix $\mtZ_\ell^{(\cdot)} \in \mathbb{R}^{N\times F_\ell}$, where $F_\ell$ is the feature size and $(\cdot)$ is (cov)/(ho) depending on the stage.
The covariance stage acts on each observation $b$ separately,
\begin{equation}\label{eq:cov_filterbanks}
    \mtZ_{\ell,b}^{\text{(cov)}} = \sum_{q=0}^Q \mthC^q \mtZ_{\ell-1,b}^{\text{(cov)}} \mtW_{\ell,q},~~\ell = 1,\dots,L_c,
\end{equation}
with $\mtZ_{0,b}^{\text{(cov)}} = \mtX_b$, and the contractions $\mthM_r$ are computed from the channel-averaged outputs $\bar{\vcz}_b = \frac{1}{F_{L_c}}\mtZ^{\text{(cov)}}_{L_c,b}\mathbf{1}$.
We introduce a map $\Gamma$ that turns the collection $\{\mtZ^{\text{(cov)}}_{L_c,b}\}_{b=1}^B$ into the node features $\mtZ^{\text{(ho)}}_{L_c} \in \mathbb{R}^{N\times F'_{L_c}}$ of the higher-order stage, and we use two instances. For single-observation tasks (i.e., $B=1$), $\Gamma_{\text{id}}$ is the identity ($F'_{L_c}=F_{L_c}$), while for multi-observation tasks ($B>1$), $\Gamma_{\text{cov}} = [\mthC^{1}_{\vcz},\dots,\mthC^{F_{L_c}}_{\vcz}]$ concatenates the per-channel covariances $\mthC^{f}_{\vcz} = \frac{1}{B}\sum_{b} \vcz^{f}_b (\vcz^{f}_b)^\top$, where $\vcz^{f}_b$ is the centered $f$-th column of $\mtZ^{\text{(cov)}}_{L_c,b}$, so that node $n$ carries its covariances with all nodes in every channel and $F'_{L_c} = N F_{L_c}$. 
% This pooling is invariant to the order of the observations, as required by a single label per record, and keeps the per-source structure of the covariance that the HOFs act on.
Each branch $r=1, \dots, R$ of the higher-order stage is:
\begin{equation}\nonumber
    \mtZ^{\text{(ho)}}_{\ell,r} = \rho \left(\sum_{q=0}^Q \mthM_r^q \mtZ_{\ell-1,r}^{\text{(ho)}}  \mtW_{\ell,r,q} \right),~~\ell = L_c+1,\dots,L
\end{equation}
with $\mtZ^{\text{(ho)}}_{L_c,r} = \mtZ^{\text{(ho)}}_{L_c}$ for all $r$,
where $\mtW_{\ell,r,q} \in \mathbb{R}^{F_{\ell-1} \times F_{\ell}}$ are the branch-specific learnable weight matrices ($F_{L_c}$ is replaced by $F'_{L_c}$ at $\ell = L_c+1$) and $\rho(\cdot)$ is a pointwise non-linear activation function.
At the last layer, we mix the outputs of the $R$ branches by a convex combination $\mtZ_L = \sum_{r=1}^R \xi_r \mtZ^{\text{(ho)}}_{L,r}$. In practice, we set $\xi_r = 1/R$.
The output $\mtZ_{L}$ can be used directly for the downstream task or fed to a subsequent readout module. We denote a full CUNE architecture as $\mtZ_{L} = \Psi(\mthC, \mathcal{M}, \{\mtX_b\}_{b=1}^B, \mathcal{W})$, where $\mathcal{M} = \{ \mthM_r \}_{r=1, \dots, R}$ and $\mathcal{W}$ collects all trainable parameters.
We discuss CUNE's optimization in Appendix~\ref{app:optimization}.

\section{Theoretical Analysis}

We analyze the theoretical properties of CUNEs.
First, we show via spectral analysis that CUFs operate in the same spectral space as FOBI and JADE, making them a principled approach.
Then, we prove that CUNEs' stability to finite-sample estimation errors does not depend on the separation of the sources in the cumulant bank, but instead on the sharpness of their frequency response, allowing them to maintain stability in settings where ICA suffers (e.g., sources with close kurtosis for FOBI).
Theorem~\ref{th:stability_CUNE} is stated for $\Gamma=\Gamma_{\text{id}}$; Corollary~\ref{cor:stability_cov} in the Appendix extends it to $\Gamma_{\text{cov}}$.
Finally, in Appendix~\ref{sec:computational_complexity_ext}, we prove that CUNEs' computational complexity scales as $\mathcal{O}(N^2)$ with the sample dimensions, matching FOBI and improving over JADE.
We provide all proofs in the Appendix.

\begin{figure*}[t]
    \centering
    \includegraphics[width=\linewidth]{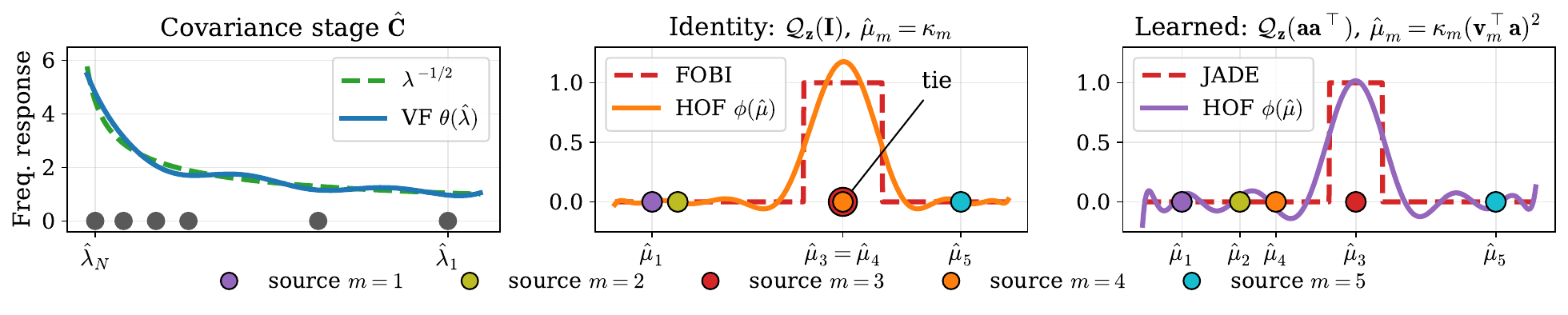}
    \caption{Spectral interpretation of FOBI, JADE and CUF. (Left) In the covariance eigenbasis, FOBI and JADE whiten via $\lambda^{-1/2}$, while the VF applies a polynomial. (Center) With the identity contraction, the spectral axis is the source excess kurtosis $\kappa_m$; sources 3 and 4 have equal kurtosis and share an eigenvalue, so FOBI and the HOF select both. (Right) With a learned direction $\vca$, the axis becomes $\kappa_m(\vcv_m^\top\vca)^2$, breaking the tie, and both HOF and JADE can select source 3. In both cases, the HOF learns a polynomial on the same spectral axis on which FOBI and JADE act as band-pass filters.}
    \label{fig:spectrum}
\end{figure*}

\subsection{Spectral Analysis and ICA}
\label{sec:spectral_analysis}
 
We characterize the spectral behavior of the two stages of the CUF.
In the covariance stage, the VF learns a polynomial $\theta(\mathbf{\hat{\Lambda}})=\theta(\hat \lambda_i)$ defined by the coefficients $\theta_{q}$ that acts on each covariance eigenvalue $\lambda_i$ separately (cf. Section~\ref{sec:preliminaries}).
In the higher-order stage, we define the $r$-th \textit{higher-order Fourier transform} as $\vcbz = \mthV_r^\Tr \vcz$, where $\mthM_r = \mthV_r \operatorname{diag}(\mu_{r,1},\mu_{r,2},\dots,\mu_{r,N}) \mthV_r^\Tr$ is the eigendecomposition of the $r$-th contraction $\mathcal{Q}_\vcz(\mtA_r)$.
If the output of the covariance stage follows the whitened ICA model $\vcz = \mtV \vcs$, then we have, for every $\mtA$,
% , with $\mtV$ orthogonal and $\vcs$ independent, unit-variance sources with excess kurtoses $\kappa_1, \dots, \kappa_N$, then a direct computation from~\eqref{eq:contraction_def} gives, for every $\mtA$,
\begin{equation}\label{eq:contraction_spectrum}
    \mathcal{Q}_\vcz(\mtA) = \mtV \operatorname{diag}\big( \kappa_1 \vcv_1^\Tr \mtA \vcv_1, \dots, \kappa_N \vcv_N^\Tr \mtA \vcv_N \big) \mtV^\Tr. 
\end{equation}
Hence, all contractions share the eigenbasis $\mtV$ and all the $R$ higher-order Fourier transforms map to the same space (i.e., the source space), up to the ordering and sign of the axes. $\mtA_r$ determines the frequency attached to each source $m$, $\mu_{r,m} = \kappa_m \vcv_m^\Tr \mtA_r \vcv_m$.
For the identity variant, $\mu_m = \kappa_m$, so the spectral axis of the HOF is the excess kurtosis of the sources.
For the learned variant, $\mu_{r,m} = \kappa_m (\vcv_m^\Tr \vca_r)^2$, so the kurtosis of source $m$ is weighted by its alignment with the learned direction $\vca_r$.
Applying the higher-order Fourier transform shows that the HOF in~\eqref{eq:jad_filter} learns a polynomial function $\phi_r(\mu_{r,m}) = \sum_{q=0}^Q \phi_{r,q} \mu_{r,m}^q$ operating on each eigenvalue separately. HOF-identity is therefore a filter on source kurtosis, while HOF-learned is a filter on a spectral axis defined by $\vca_r$. 
 
Using this spectral analysis, we connect the CUF to FOBI and JADE, which can also be interpreted as spectral functions in the CUF's Fourier space. In particular, the whitening operation corresponds to a filter $\lambda^{-1/2}$ in the space of covariance eigenvectors, while source selection corresponds to band-pass filters localized around the eigenvalue of the selected source in the (jointly) diagonalized basis for both FOBI and JADE. This indicates that CUFs operate in the same spectral space as FOBI and JADE and, via polynomial interpolation, the FOBI and JADE spectral transformations are within the space of reachable functions of CUFs (cf. Theorem~\ref{th:ica_approx} in Appendix~\ref{app:cuf_ica_theorem}).
Figure~\ref{fig:spectrum} shows example frequency responses of CUF, FOBI and JADE.

Differently from ICA, CUFs process the contraction matrix eigenspectrum via filtering functions that are optimized to solve the downstream task directly, and do not explicitly compute the sources.
This prevents the risk of discarding task-relevant information during source recovery, and positions CUFs and CUNEs as ICA-inspired methods with a different end goal (task performance instead of source recovery).
This analysis extends analogous results linking VNNs to PCA \citep[Theorem 1]{sihag2022covariance} to CUNEs and ICA.

% \subsection{Computational Complexity}
% \label{sec:computational_complexity}

% Consider a CUNE with $L_c$ covariance-stage layers, $L_h$ higher-order-stage layers, $F_\ell=F\ \forall\ell$, filter order $Q$, $R$ contractions, $\Gamma=\Gamma_{\text{id}}$, and a pool of $T$ samples from which $\mthC$ and $\{\mthM_r\}$ are estimated once for all inputs. Estimating the bank costs $\mathcal{O}(RTN^2)$ and never forms the $N^4$ cumulant tensor. The covariance stage costs $\mathcal{O}(QNF(N+F)L_c)$ per input, and the higher-order stage $\mathcal{O}(QRNF(N+F)L_h)$. Over the $T$ samples, the total is $\mathcal{O}(N^2T)$ up to constants in $Q,F,R,L_c,L_h$, and since $R$ does not depend on $N$, CUNEs scale as $\mathcal{O}(N^2)$ in the data dimension, the same as VNNs. Comparing with algebraic ICA, FOBI costs $\mathcal{O}(TN^2 + N^3)$, and CUNE-identity has the same cost for its GSO while replacing the eigendecomposition with polynomial filtering. JADE costs $\mathcal{O}(TN^4 + N^5)$, against $\mathcal{O}(RTN^2)$ for CUNE-learned bank, i.e., a factor $N^2$ lower in the data-dependent term (per forward pass, excluding training). Appendix~\ref{sec:computational_complexity_ext} gives the derivation and the analogous result for $\Gamma_{\text{cov}}$.

\subsection{Stability to Finite-Sample Errors}
\label{sec:stability_theory}
 
CUNEs estimate their shift operators from data at both the covariance and the higher-order stage. In practice, this introduces estimation errors that result in perturbations of the output of CUNEs, potentially worsening their performance and hindering reproducibility across experiments with different moment estimations. To measure this risk, we quantify how the errors related to these estimations propagate to the output, treating them as structural perturbations of the two graphs.
% \EI{there is one thing unique to this method that we do not stress enough. The perturbation errors of the covariance state enter the higher-oder graph \emph{inside} the contraction. This can be catastropic if not taken well into account, no? And I feel the theorem 2 captures it, but the paragraph below does not highlight it fully. This aspect imo makes the theorem substantially different from the VNN stability, and I would stress this explicitly there.} 
We assume the following.
 
\textbf{Assumption 1 (Finite Eighth Moments):}
The observations have finite eighth moment, $m_8 = \mathbb{E}[\|\vcx\|_2^8] < \infty$, 
% We write $m_4 = \mathbb{E}[\|\vcx\|_2^4]$ and, since $\mathbb{E}[\|\vcx\|_2^2] = \text{tr}(\mtC)$, we define the dimensionless moment ratios $c_4 = m_4 / \text{tr}(\mtC)^2$ and $c_8 = m_8 / \text{tr}(\mtC)^4$, which satisfy $1 \leq c_4 \leq \sqrt{c_8}$ by Jensen's and Cauchy--Schwarz's inequalities. 
and the fourth-order cumulant tensor $\mathcal{T}_\vcx$ of $\vcx$ has finite Frobenius norm $\tau = \|\mathcal{T}_\vcx\|_F$. 
\textbf{Assumption 2 (Bounded, Lipschitz Filters):}
% Let $\mathcal{I}_C$ be an interval containing the spectra of $\mtC$ and $\mthC$. 
Every covariance filter $\mtH_v(\mtC)$ in the $L_c$ layers of the covariance stage has a frequency response $\theta(\lambda)$ that is $P_C$-Lipschitz on an interval containing the eigenvalues of $\mtC, \mthC$, i.e., $|\theta(\lambda_i) - \theta(\lambda_j)|\leq P_C|\lambda_i-\lambda_j|$, and $\| \mtH_v(\mtC) \|_2\leq B_C$. Every HOF frequency response $\phi_r(\mu)$ is $P_H$-Lipschitz on $[-2,2]$, with $\|\mtH_r(\mtM_r)\|_2 \leq B_H$.
% \EI{why not writing this more compactly to say: every filter in the CUF either covariance of HOF is Lipshictz ....and bounded? And use a single letter for both P for Lipschit. B for boudned; no need for subscripts to make it more complex? Also do we need to bounded here at all, since in the theorem we ahve already another assumptions $B\le 1$? I would remove them from here, and in the theorem body I would say directly the norm 2 of the filters is unitary w.l.o.g.? This may make the assumption ehre more compact and focused!}
 
\textbf{Assumption 3 (Non-Degenerate Bank):}
The unnormalized population contractions $\mtbM_r = \mathcal{Q}_{\vcz}(\mtA_r)$ satisfy $\max_r \|\mtbM_r\|_2 \geq \gamma > 0$. 
 
% \rev{Because the covariance stage is linear, each of its $F$ output channels is itself a covariance filter, obtained by summing over channel paths the products of the $L_c$ per-layer filters. Assumption~2 therefore implies (Lemma~\ref{lem:composition} in the Appendix) that these end-to-end filters, and their average from which the contractions are computed, have frequency responses bounded by $\bar B_C = F^{L_c-1} B_C^{L_c}$ and $\bar P_C = L_c F^{L_c-1} B_C^{L_c-1} P_C$-Lipschitz on $\mathcal{I}_C$; these are the constants that appear in the bounds.}

\begin{theorem}[Stability of CUNE]
\label{th:stability_CUNE}
Consider a CUNE with $L_c$ layers in the covariance stage, $L_h$ in the higher-order stage, filterbanks of $F$ channels and $R$ branches with a non-expansive nonlinearity $\rho$ with $\rho(0)=0$. Let $L=L_c+L_h$ and $\vcz^L$,$\vchz^L$ be its outputs computed with the population and the sample statistics, respectively. 
Assume $B_H\leq 1, B_C \leq 1$.
Under Assumptions~1--3,
% OLD:
% \begin{align}
%     \| \vchz^L &- \vcz^L \|_2 \leq \Op \Bigg( F^{L_h}\, \|\mtC\|_2\, N \sqrt{\frac{\log N}{T}} \\
%     &\left[ \frac{L_h P_H N}{\gamma} \left( \|\mtC\|_2\, \alpha_2 + \frac{P_C \tau \alpha_F}{\sqrt N} \right) + P_C \right] \|\vcx\|_2 \Bigg). \nonumber
% \end{align}
% OLD (v3):
% {\color{red}
% \begin{align}
%     \| \vchz^L &- \vcz^L \|_2 \leq \Op \Bigg( F^{L_h}\, \|\mtC\|_2\, \frac{N}{\sqrt{T}} \\
%     &\left[ \frac{L_h P_H N}{\gamma} \left( \|\mtC\|_2\, \alpha_2 + \frac{P_C \tau \alpha_F}{N} \right) + P_C \right] \|\vcx\|_2 \Bigg). \nonumber
% \end{align}
% }
\begin{align}
    \| \vchz^L &- \vcz^L \|_2 \leq \Op \Bigg( F^{L - 1}\, \|\mtC\|_2\, \frac{N}{\sqrt{T}} \Bigg[ \frac{L_h P_H F^{4L_c-4} N}{\gamma}\nonumber \\
    & \left( \|\mtC\|_2\, \alpha_2 + \frac{L_c P_C \tau \alpha_F}{N} \right) + L_c P_C \Bigg] \|\vcx\|_2 \Bigg),
\end{align}
where $\alpha_2 = \max_r \|\mtA_r\|_2$ and $\alpha_F = \max_r \|\mtA_r\|_F$. For CUNE-identity $\alpha_2 = 1$, $\alpha_F = \sqrt{N}$; for CUNE-learned with unit directions $\alpha_2 = \alpha_F = 1$.
\end{theorem}

Theorem~\ref{th:stability_CUNE} identifies the factors that govern the stability of CUNEs and positions them with respect to VNNs and algebraic ICA.
First, the bound decays as $\mathcal{O}(T^{-1/2})$ in the number of samples, analogously to moment estimators and VNNs, and increases with the dimension as $\mathcal{O}(N^2)$ due to the contraction estimation. 
Second, CUNE-identity and CUNE-learned differ only through $\alpha_2, \alpha_F$ and through $\gamma$. The identity contraction has a larger argument ($\|\mtI\|_F=\sqrt N$), so it is more sensitive to errors propagated from the covariance stage, but under the ICA model its $\gamma$ is the largest absolute kurtosis, $\max_m|\kappa_m|$, whereas for the learned variant $\gamma = \max_{r,m} |\kappa_m|(\vcv_m^\top\vca_r)^2 \le \max_m|\kappa_m|$, smaller in general. 
In both cases, a smaller $\gamma$ indicates less fourth-order information and noisier contraction estimates. CUNEs can counteract this by learning a flatter frequency response (i.e., smaller $P_H$) and preventing an uninformative graph from negatively affecting their performance. FOBI and JADE, instead, lack this flexibility.
% In both cases $\gamma$ measures the strength of the fourth-order structure in the data, as it vanishes when all sources are Gaussian, where no fourth-order method, CUNE or ICA, can operate. 
% The estimation term, which dominates for large $N$, is the same for both.
Third, the Lipschitz constants $P_C, P_H$ encode the stability--expressivity trade-off familiar from GNNs~\citep{gama2020stability} and VNNs~\citep{sihag2022covariance}, where sharper frequency responses discriminate better between sources but amplify estimation errors. Differently from VNNs, however, the covariance filter enters the higher-order shift operator inside the contraction, so its error reaches the output also through the HOFs and $P_C$ is multiplied by $P_H/\gamma$. This compounding is specific to the cumulant structure and differentiates this analysis from~\citep{sihag2022covariance}.
Fourth, CUNEs' robustness is more controllable than in algebraic ICA. For FOBI, the error of the recovered rotation scales with the inverse gap between the kurtoses of each pair of sources~\citep{Miettinen_2015}, so two sources with similar kurtosis make it unstable, and undefined at equality. For JADE, it scales with the inverse of the sum of sources' squared kurtoses~\citep{Miettinen_2015}, so pairs of near-Gaussian sources are ill-conditioned. Both are properties of the data, and ICA must resolve every pair to deliver the rotation. A CUNE never estimates the rotation, since it outputs a Lipschitz function of the contraction, and its constant is $P_H/\gamma$. The data enter only through $\gamma$, while the pairwise margins are replaced by $P_H$, a property of the learned response. So, the filter is sharp only for the pairs the task needs to separate, and sources it does not need to distinguish can be treated jointly at no stability cost.
Moreover, Theorem~\ref{th:stability_CUNE} assumes only moment conditions (Assumptions~1--3), not the ICA model, so stability holds even when independence is violated, whereas the guarantees of ICA hinge on the model.
Finally, the theorem is both a practical and a theoretical guarantee. In practice, it certifies that a trained CUNE transfers to data whose statistics are estimated from a different or smaller sample (the setting of Section~\ref{sec:stability_exp}) and it lists the quantities one can act on to limit the degradation: more observations, smoother filters (regularizing $P_C$ and $P_H$ following existing work~\citep{gao2022learning}), smaller contraction arguments, and a well-conditioned bank. In theory, CUNEs are defined through population moments that are never available, so the bound states the estimation error of the whole architecture, not only of its shift operators.

\begin{figure*}[t]
\centering
\includegraphics[width=\textwidth]{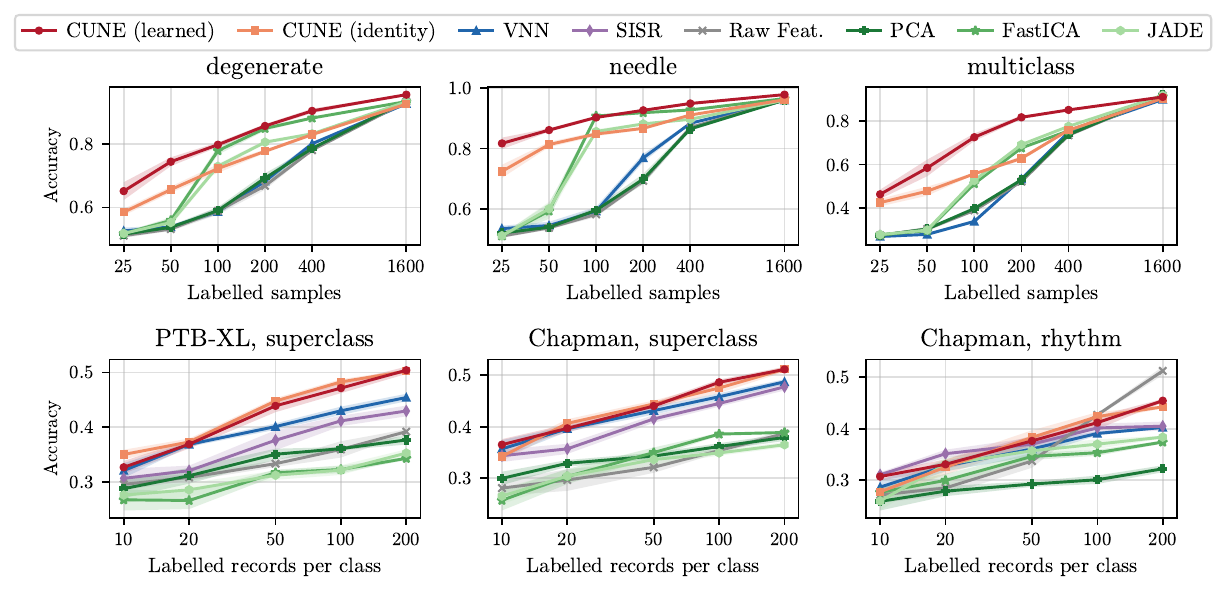}
\caption{Accuracy against the number of labelled samples in synthetic (Top) and real-world datasets (Bottom). The labeled samples are total for synthetic datasets and per-class for real datasets.}
\label{fig:main_exp}
\end{figure*}

\section{Experiments}
\label{sec:experiments}

We evaluate CUNEs under different settings. 
First, we assess differences between CUNE-learned, CUNE-identity and baselines in a controlled synthetic setup. 
Then, we evaluate CUNE's performance on real datasets from electrocardiography.
In both settings, we vary the number of labeled samples available for training, to stress the models' behavior in label-scarce scenarios.
Finally, we demonstrate the practical impact of the finite-sample stability of CUNEs.
Further details on the experimental setting are in Appendix~\ref{sec:experimental_details} and additional results are in Appendix~\ref{sec:additional_experiments}. Our code is available online\footnote{https://github.com/andrea-cavallo-98/CUNE}.

\paragraph{Baselines.}
We implement different families of baselines that highlight specific design choices for CUNEs. First, we use the best of three readouts (MLP, logistic regression and gradient boosting) on raw features (\textbf{Raw Feat.}), which ignore statistical moments.
Second, we use three linear projections followed by the best of the same readouts: \textbf{PCA}, limited to covariance information, \textbf{FastICA}~\citep{hyvarinen1997fast} and \textbf{JADE}~\citep{cardoso1993blind}, task-agnostic ICA implementations.
Third, \textbf{VNNs}~\citep{sihag2022covariance} adopt CUNE's graph neural network on statistics principle, but limited to covariances. 
Fourth, on real data only, \textbf{SISR}~\citep{mehta2025supervised} implements a supervised variant of ICA where sources are estimated jointly with the downstream task, but requires multi-objective optimization.

% OLD: \subsection{Synthetic Experiments (O1)}
\subsection{Synthetic Experiments}
\label{sec:synth}

\smallskip \noindent \textbf{Datasets.}
We generate synthetic datasets with the model $\vcx=\mtW_\text{mix}\vcs$, where
$\vcs \in \mathbb{R}^{N}$ has independent, unit-variance entries and $\mtW_\text{mix}$ is a
random $N \times N$ orthogonal matrix. A few sources
are non-Gaussian; the remaining ones are Gaussian and act as noise. 
We use a pool of unlabeled samples to compute statistical moments, and a smaller, varying number of labeled samples to evaluate model performance under different label sizes, decoupled from moment instabilities. We assign labels from source information, considering three settings.
% We generate synthetic datasets by defining samples via the mixing model $\vcx=\mtW_\text{mix} \vcs$, where $\vcs \in \mathbb{R}^{D+1}$ are source signals and $\mtW_\text{mix}$ is a mixing matrix. 
% We generate a pool of unlabeled samples to compute the statistical moments, and a (varying) smaller number of labeled samples, to evaluate the models' capability to perform under different label sizes and decouple them from moment instabilities.\EI{this sentence is long; shorten / split.} 
% The labels are assigned based on source information.  
% We consider three different types of sources and labels: \emph{degenerate, needle}, and \emph{multiclass}.\EI{if you need space, all the text till here can be condensed; there is quite some text that can be removed. A shortened version: We generate synthetic datasets via the mixing model $\vcx=\mtW_\text{mix} \vcs$, where $\vcs \in \mathbb{R}^{D+1}$ are source signals and $\mtW_\text{mix}$ is a mixing matrix. A pool of unlabeled samples is used to compute the statistical moments, while a smaller, varying number of labeled samples evaluates model performance under different label sizes, decoupled from moment instabilities. Labels are assigned from source information, and we consider three types of sources and labels.
%  }
In \textbf{degenerate}, we use two Laplace sources $s_0, s_1$ with identical kurtosis, and assign to each sample the binary label $|s_0| \geq |s_1|$. This is a challenging setting for FOBI/CUNE-identity. 
In \textbf{needle}, the binary label encodes whether $|s_0|$ exceeds its median over the samples, so the classes are balanced, and $D$ of the other sources are non-Gaussian
distractors (the rest are Gaussian).
This setting requires supervision to identify task-relevant sources.
In \textbf{multiclass}, we use 4 sources and define labels as $\arg\max_m |s_m|$. Here all sources are task-relevant and the label depends on their relative magnitudes, so the model must exploit the whole source space. 
% Since the kurtoses are distinct, this is also the regime where FOBI and JADE are identifiable, and it checks that end-to-end training does not lose anything with respect to algebraic ICA where the latter is well-posed, beyond binary labels.\EI{Add a follow-up sentence as done for the above two; for what this setup is meant or how it complements the above two.}
We use samples of size $N=20$ and an unlabeled pool of $T=4000$ datapoints to compute the covariance and cumulants.

% \smallskip \noindent \textbf{Setup and Baselines.}

% We compare CUNE-learned and CUNE-identity (both with $\Gamma=\Gamma_\text{id}$) with the best of three readouts (MLP, logistic regression and gradient boosting) on raw features (\textbf{Raw Feat.}), and the best of the same readouts on signals preprocessed via \textbf{PCA}, \textbf{FastICA}~\citep{hyvarinen1997fast} and \textbf{JADE}~\citep{cardoso1993blind} and, finally, a \textbf{VNN}~\citep{sihag2022covariance}.

\paragraph{Discussion.}
Figure~\ref{fig:main_exp} (Top) shows that CUNE-learned obtains the best performance in most configurations, with larger gains where labels are scarce.
CUNE-learned outperforms CUNE-identity, especially when the sources' kurtoses are repeated (i.e., on degenerate), confirming that using multiple contraction matrices to resolve duplicate kurtoses yields performance benefits.
Among baselines, FastICA and JADE become competitive if sufficient labels are available, since they manage to retrieve source information and correctly identify the useful portions. Covariance-based methods (VNNs and PCA) and Raw Feat. are less effective as they cannot recover source information.
Additional experiments in Appendix~\ref{sec:synth_additional} show the impact of varying $T,D$.
First, the pool has to be large enough to estimate a fourth-order statistic (i.e., $T>1000$); at $T = 250$ all methods perform close to chance due to noisy cumulant estimation. 
Second, using more distractors $D$ in the needle setting increases the gap between CUNE-learned and CUNE-identity, since more sources produce closer kurtoses, difficult for CUNE-identity to distinguish.

\subsection{Real-Data Experiments}
\label{sec:ecg}

\paragraph{Datasets.}
We use three corpora from two public databases, PTB-XL~\citep{ptb_xl} and
Chapman--Shaoxing~\citep{chapman} from PhysioNet~\citep{pollard_physionet_2026}. Both contain
clinical 12-lead electrocardiograms, i.e., multichannel recordings of the electrical activity of a single heart, measured simultaneously at several locations on the body surface. Every channel therefore observes the same underlying electrical source from a different spatial direction, making this a suitable benchmark for source separation-based techniques.
% , and under the standard quasi-static forward model a record is well
% approximated as an instantaneous linear mixture of a small number of latent generators.
% This is exactly the generative assumption a blind source separation method makes, which is
% what makes these corpora a natural test bed here.
The task considers records $\mtX \in \mathbb{R}^{N\times F}$, where $N=8$ are the eight linearly-independent leads and $F=500$ are the temporal recordings (corresponding to 5 seconds at $100$ Hz).
% The remaining four leads are dropped because they are exact linear combinations of I and II fixed by the measurement geometry, so keeping
% them would make the channel covariance singular for reasons that have nothing to do with
% the data.
% : III, aVR, aVL and aVF are exact linear combinations of I and II through the Einthoven and Goldberger relations, so keeping all twelve would make the lead covariance exactly rank deficient and whitening ill posed for reasons unrelated to the data.
Each lead is centered and scaled by training-set statistics.
% The condition number of the pooled lead correlation matrix is $17.4$, $11.9$ and $10.9$ --- well conditioned, and, by Table~\ref{tab:synth-spine}, in the regime where the synthetic model does well.
All three tasks are five-way classification. 
% we discard records with an ambiguous or multiple label, following the PTB-XL benchmark.
\textbf{PTB-XL diagnostic superclass} 
% ($16{,}244$ records) 
and \textbf{Chapman diagnostic superclass} 
% ($38{,}944$ records) 
share the same five labels, which group cardiac conditions into coarse categories by the shape of an individual heartbeat (one healthy and four abnormal classes). 
% What matters for our purposes is that this shape is a property
% of the waveform within a beat and is largely unaffected by when the beats occur, so a
% representation built from order-invariant per-record statistics is in principle sufficient.
\textbf{Chapman rhythm} 
% ($20{,}708$ records) 
instead labels the timing pattern of successive beats.
% , which depends on temporal order.
% and is therefore information our per-record moments discard by construction. We include it
% deliberately as the case our inductive bias does not cover. 
Since all three are imbalanced, we report balanced accuracy. 
% Label vocabularies and per-class counts are in Appendix~\ref{app:datasets}.
Splits are patient-disjoint.
% --- PTB-XL's own stratified folds, with folds 1--8 the labelled pool and fold 10 the test set. For Chapman, where one record is one subject, a hash of the record identifier. 
Test sets hold $1650$, $3960$ and $2086$ records.
More details on datasets are in Appendix~\ref{app:datasets}.

\begin{figure*}
    \centering
    \includegraphics[width=.9\linewidth]{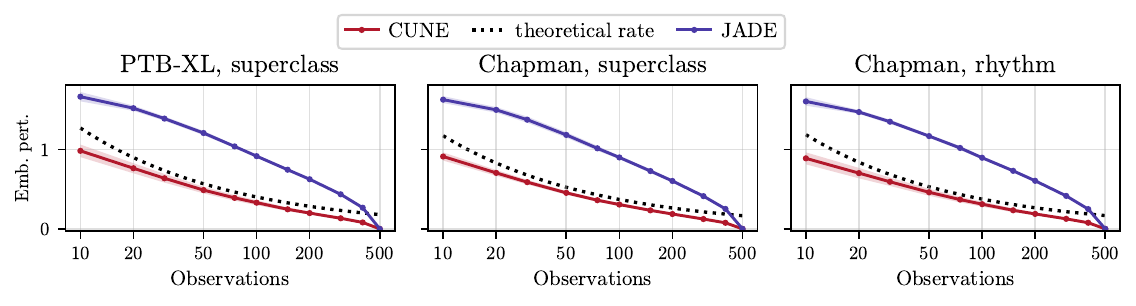}
    \caption{Stability to finite-sample estimation errors.}
    \label{fig:stability}
\end{figure*}

\paragraph{Protocol.}
We use $T_\text{lab} \in \{10, 20, 50, 100, 200\}$ labelled records per class, a disjoint validation set of the same size, and the complete held-out test split. All methods run on the same five folds and splits, and we report mean and standard deviations. 
Since task labels depend on temporal summaries, we adopt different processing functions along the temporal axis.
For MLP, PCA, FastICA and JADE, we preprocess the raw data by either concatenating the time axis or summarizing it to the log-variance and mean of each component, and report the best-performing one.
For VNNs, we use as input features the covariance of raw inputs (i.e., each node has as feature the $N$-shaped vector containing its covariances).
For CUNEs, we set $\Gamma=\Gamma_\text{cov}$ (the setting of Corollary~\ref{cor:stability_cov} in the Appendix).
% while for CUNEs we compute the covariance of the output of the covariance stage and use this as features of the higher-order stage.
For all methods, the adopted preprocessing provides better results than no preprocessing, ensuring a fair comparison.
% For CUNEs and VNNs, the time dimension is also collapsed into the covariance of each component.
% (see Appendix~\ref{sec:preprocessing} for details). 
For CUNE and VNNs, we compute covariances and cumulants per-sample from the $F$ time observations. For SISR, PCA, FastICA and JADE, we use an unlabeled pool, which provides better baseline performance ensuring a fairer comparison. 
We select hyperparameters via a grid search, providing all baselines with a maximum capacity larger than that of CUNEs. Thus, any performance gain is not due to increased capacity. Details on hyperparameters are in Appendix~\ref{app:hyperparams_implementation}.
The same results of Figure~\ref{fig:main_exp} are reported in tabular format in Table~\ref{tab:main_results} in the Appendix.

% \begin{table}[t]
% \centering
% \caption{Electrocardiography. Test balanced accuracy, mean over 5 folds with standard
% deviation in small type, hyperparameters selected on validation. $L$ is labelled records
% per class; chance is $0.200$. The four rightmost columns are preprocessings, each reported
% at whichever aggregation validation selected.}
% \label{tab:real-main}
% \scriptsize
% \setlength{\tabcolsep}{3pt}
% \input{tables/real_main}
% \end{table}

\paragraph{Discussion.}
Figure~\ref{fig:main_exp} (Bottom) shows that CUNEs achieve the best or second-best performance across most datasets-label size configurations.
The improved performance of CUNE w.r.t. each class of baselines justifies its design choices. 
Improvements w.r.t. MLP support the necessity of using statistical moments as inductive biases in label-scarce settings.
Gains w.r.t. PCA, FastICA and JADE highlight the impact of processing moments end-to-end in a task-aware manner differently from two-stage pipelines.
Improvements w.r.t. VNNs show that covariance alone is not sufficient to capture the data properties and cumulants carry relevant additional information.
Finally, gains w.r.t. SISR show that training a neural network to solve the task directly performs better than explicitly computing supervised source representations, which requires optimizing complex multi-objective losses. 

\subsection{Stability}
\label{sec:stability_exp}

We evaluate the practical impact of our stability analysis by training CUNE with covariances and cumulants computed from all the $500$ observations present in each recording. During test, we fix the trainable parameters, and re-compute the covariance and cumulant matrices from subsets of the $500$ samples. 
This injects finite-sample errors in the covariance, in the contractions and, through $\Gamma_{\text{cov}}$, in the node features, which is the setting of Corollary~\ref{cor:stability_cov} with $B$ the number of retained observations. Compared to our theoretical assumptions, two main differences are present. First, the reference is the 500-observation estimate instead of the population quantity, and second, consecutive ECG samples are not independent. However, our theoretical stability results hold for stationary temporal data by replacing $T$ with the effective sample size (cf. Appendix~\ref{app:auxiliary_results}). We report the effective sample sizes of the datasets in Appendix~\ref{app:datasets}. 
The comparison therefore serves as a realistic evaluation of CUNE's stability outside of the scope of our theoretical analysis. The synthetic experiment of Appendix~\ref{app:stability_exp_extended} tests the bound itself against population statistics.

We compare with JADE, which also depends on the same moments. First, we compute the per-sample JADE projections on all the $500$ samples, then we test re-computing these projections on a subset of samples, while aligning them to the original ones to avoid sign flips and different ordering.  

Figure~\ref{fig:stability} shows the relative perturbation of the CUNE's embeddings $\|\vcz^{L} - \vchz^{L}\|_F/\|\vcz^{L}\|_F$ and that of JADE projections.
CUNE's perturbation is consistent with the theoretical rate $\mathcal{O}(T^{-1/2})$ of Theorem~\ref{th:stability_CUNE}, showing that our theoretical results provide useful indications on the model's stability even when some assumptions are not met. Compared to JADE, CUNE's perturbation remains smaller. 
We report the stability of predictions in Appendix~\ref{app:stability_exp_extended}.

\section{Related Works}

% \smallskip \noindent \textbf{Cumulants in data analysis.} Higher-order cumulants are popular to model multiway interactions in complex systems such as brain and financial data~\citep{hindriks2024higher,santoro2023higher,palomar2024portfolio,de2021graphical}. While CUNEs also model interactions via cumulants, they specifically focus on solving a downstream task.

\smallskip \noindent \textbf{ICA.}
Linear ICA identifies latent sources by modeling non-Gaussianity via cumulants~\citep{cardoso1993blind} or other measures~\citep{hyvarinen1997fast,bell1995information}. Kernel and neural feature maps extend it to non-linear mixings, either by imposing independence on learned features~\citep{bach2002kernel,brakel2017learning} or, given auxiliary variables, with identifiability guarantees~\citep{hyvarinen1999nonlinear,hyvarinen2016unsupervised,khemakhem2020variational}. Task labels can also steer source estimation~\citep{zou2022supervised,mehta2025supervised}. In all these methods, the network is a feature transform, and independence or decorrelation is the objective it is trained for or constrained by, with the sources as output. In CUNEs, instead, the statistical moments serve as inductive biases, and the only objective is the downstream task.

% \smallskip \noindent \textbf{ICA.} 
% Linear ICA identifies latent data sources by modeling non-Gaussianity either via cumulants~\citep{cardoso1993blind} or other measures~\citep{hyvarinen1997fast,bell1995information}. If auxiliary variables are available, non-linear ICA techniques, including deep variants, can be formulated to recover sources mixed via non-linear transformations~\citep{hyvarinen1999nonlinear,hyvarinen2016unsupervised,khemakhem2020variational}.
% However, these approaches are either task-agnostic, limited in expressivity (e.g., linear), or focused on computing the latent sources rather than solving a task.  Downstream task information can also be injected in ICA source computation~\citep{zou2022supervised,mehta2025supervised}, but these methods explicitly compute latent sources, which induces complex training dynamics that might negatively affect the downstream task. CUNEs, conversely, are trained solely on the downstream task, and leverage the ICA principle via spectral processing of cumulant matrices.

\smallskip \noindent \textbf{Covariance-based neural networks.} 
Neural-based processing of data statistics is at the basis of VNNs~\citep{sihag2022covariance,sihag2026learning}, which achieve superior downstream performance, better stability than PCA and transferability across resolutions~\citep{sihag2023transferablility}.
This has led to extensions of VNNs to a variety of settings~\citep{sihag2025disentangling,roy2026covariance,cavallo2024stvnn,cavallo2024sparsevnn,cavallo2026precision}.
However, all these approaches are limited to second-order moments and ignore higher-order dependencies.

\section{Conclusion}

\smallskip \noindent \textbf{Limitations.} 
CUNEs only process second- and fourth-order cumulants.
Fourth-order cumulants are expensive to estimate, thus CUNEs, despite the favourable constants and label efficiency observed empirically, still demand more data than second-order methods. Reducing this cost (e.g., via shrinkage or robust estimators of the contractions) is a promising direction for future work.
Moreover, CUNEs treat observations as exchangeable, thus ignoring temporal ordering. Temporal extensions accounting for lagged cumulants represent promising research directions.
Finally, our real-world evaluation relied on electrocardiography alone. Extending CUNEs to moments beyond the fourth and evaluating them on other domains, such as neural recordings or audio, are natural next steps.

\smallskip \noindent \textbf{Conclusion.} 
We introduced CUNEs, graph-based neural networks using data cumulants as structural inductive bias. CUNEs perform graph convolutions on the graphs defined by the covariance and cumulant contractions of the data, and are trained end-to-end to solve a task. 
We connected CUNEs to algebraic ICA via spectral analysis, and we established their stability to finite-sample estimation errors. Empirically, CUNEs demonstrated superior performance compared to existing algebraic and neural baselines on synthetic and real-world data.

\section{Acknowledgements}

This work was supported in part by the TU Delft AI Labs programme, NWO OTP GraSPA proposal \#19497, NWO VENI proposal 222.032, and by the  SURE-AI Centre grant \#357482, Research Council of Norway.

\section{AI Use Statement}

In this work, we used generative AI tools for support in generating synthetic datasets, developing conceptual frameworks, assisting in the writing of proofs, providing feedback on research methodology or experiments, implementing methods, cleaning and reformatting datasets.
We have not used generative AI tools to formulate mathematical claims, provide critical ingredients for proving mathematical claims, propose or refine hypothesis, assist with translation, support qualitative and thematic data analysis, interpret results. 
Additionally, we used generative AI tools to create or modify scientific figures or images, create or edit software code, summarize or analyze existing literature, brainstorming, edit a research paper to improve readability, identify relevant literature. 
We have reviewed all AI-assisted work. 
We have checked, verified and tested LLM-assisted code for correctness. 
All LLM-assisted proofs were checked line by line by the authors.
We take responsibility for the final content of this work, including text, claims, or artifacts produced with the aid of generative AI.

\bibliography{citations}
\bibliographystyle{apalike}

%%%%%%%%%%%%%%%%%%%%%%%%%%%%%%%%%%%%%%%%%%%%%%%%%%%%%%%%%%%%
\section*{Checklist}

\begin{enumerate}

  \item For all models and algorithms presented, check if you include:
  \begin{enumerate}
    \item A clear description of the mathematical setting, assumptions, algorithm, and/or model. [Yes, see Section~\ref{sec:cuf_cune_def} and Appendix~\ref{app:details}]
    \item An analysis of the properties and complexity (time, space, sample size) of any algorithm. [Yes, see Appendix~\ref{sec:computational_complexity_ext}]
    \item (Optional) Anonymized source code, with specification of all dependencies, including external libraries. [Yes, as supplementary material]
  \end{enumerate}

  \item For any theoretical claim, check if you include:
  \begin{enumerate}
    \item Statements of the full set of assumptions of all theoretical results. [Yes, see Section~\ref{sec:stability_theory}]
    \item Complete proofs of all theoretical results. [Yes, see Appendixes~\ref{cuf_ica_theorem} and~\ref{sec:stab_proof}]
    \item Clear explanations of any assumptions. [Yes, see Section~\ref{sec:stability_theory}]
  \end{enumerate}

  \item For all figures and tables that present empirical results, check if you include:
  \begin{enumerate}
    \item The code, data, and instructions needed to reproduce the main experimental results (either in the supplemental material or as a URL). [Yes, see Section~\ref{sec:experiments}, Appendix~\ref{sec:experimental_details} and code in supplementary materials.]
    \item All the training details (e.g., data splits, hyperparameters, how they were chosen). [Yes, see Appendix~\ref{sec:experimental_details} and code in supplementary materials.]
    \item A clear definition of the specific measure or statistics and error bars (e.g., with respect to the random seed after running experiments multiple times). [Yes, see Section~\ref{sec:experiments}]
    \item A description of the computing infrastructure used. (e.g., type of GPUs, internal cluster, or cloud provider). [Yes, see Appendix~\ref{sec:experimental_details}]
  \end{enumerate}

  \item If you are using existing assets (e.g., code, data, models) or curating/releasing new assets, check if you include:
  \begin{enumerate}
    \item Citations of the creator If your work uses existing assets. [Yes, see Appendix~\ref{sec:experimental_details}]
    \item The license information of the assets, if applicable. [Not Applicable]
    \item New assets either in the supplemental material or as a URL, if applicable. [Not Applicable]
    \item Information about consent from data providers/curators. [Not Applicable]
    \item Discussion of sensible content if applicable, e.g., personally identifiable information or offensive content. [Not Applicable]
  \end{enumerate}

  \item If you used crowdsourcing or conducted research with human subjects, check if you include:
  \begin{enumerate}
    \item The full text of instructions given to participants and screenshots. [Not Applicable]
    \item Descriptions of potential participant risks, with links to Institutional Review Board (IRB) approvals if applicable. [Not Applicable]
    \item The estimated hourly wage paid to participants and the total amount spent on participant compensation. [Not Applicable]
  \end{enumerate}

\end{enumerate}

\clearpage
\appendix
\thispagestyle{empty}

% Supplementary material: To improve readability, you must use a single-column format for the supplementary material.
\onecolumn
% OLD (template leftovers, removed):
% \aistatstitle{Instructions for Paper Submissions to AISTATS 2027: \\
% Supplementary Materials}
% Note: You can choose whether to include you appendices as part of the main submission file (here) OR submit them separately as part of the supplementary material. The preferred option is to include appendices as part of the main submission file. It is the authors' responsibility that any supplementary material does not conflict in content with the main paper (e.g., the separately uploaded additional material is not an updated version of the one appended to the manuscript).
% \section{Formatting Instructions}
% The appendices follow the same formatting instructions as in the main paper.
% The only difference is that the supplementary material must be in a \emph{single-column} format.
% Note that reviewers are under no obligation to examine your supplementary material.
\aistatstitle{Cumulant Neural Networks: Supplementary Material}

\section{Additional Details on CUNE}
\label{app:details}

We discuss the optimization of CUNEs, their computational complexity and we formalize their connection with FOBI/JADE ICA via spectral interpretation.

\subsection{Optimization}
\label{app:optimization}

% \smallskip \noindent \textbf{Computing the GSOs.}
% The covariance stage is linear, so its output on the training observations is a linear transformation of the data whose cumulant contractions are well defined. We compute $\mthC$ once from the training set, and we recompute $\{\mthM_r\}$ from the outputs of the covariance stage (averaged over feature channels when $F_{L_c} > 1$) on the training observations at every forward pass, so that the GSOs always reflect the current representation. 
% The matrices $\mttM_r$ are estimated from $T$ centered observations $\{\vcz_t\}_{t=1}^T$ without ever forming the $N^4$ cumulant tensor. From~\eqref{eq:contraction_def}, with $w_t = \vcz_t^\top \mtA_r \vcz_t$ and $\mthR = \frac{1}{T}\sum_t \vcz_t \vcz_t^\top$,
% \begin{equation}\label{eq:contraction_estimator}
% \mttM_r = \frac{1}{T} \sum_{t=1}^T w_t\, \vcz_t \vcz_t^\top - \mthR\, \text{tr}(\mtA_r \mthR) - 2\, \mthR \mtA_r \mthR,
% \end{equation}
% which costs $\mathcal{O}(TN^2)$ per contraction and $\mathcal{O}(TN)$ for the weights $w_t$ when $\mtA_r$ has rank one.
 
Let $\Phi(\mtZ_{L})$ be the readout function parametrized by trainable parameters $\mathcal{H}$ that produces the predicted targets $\mthY$ given the CUNE output $\mtZ_{L}$, and let $\mathcal{W}$ collect all learnable parameters in the CUNE, including the contraction directions $\{\vca_r\}$ when learned.
Given a training set $\{\mtX_{\textnormal{tr}}, \mtY_\textnormal{tr}\}$, the parameters $\mathcal{H},\mathcal{W}$ are optimized end-to-end to minimize 
\begin{equation}\label{eq:training_loss}
    \min_{\mathcal{H},\mathcal{W}}~~\mathcal{L}(\Phi(\Psi(\mtC, \mathcal{M}, \mtX_{\textnormal{tr}}, \mathcal{W})), \mtY_\textnormal{tr}),
\end{equation}
where $\mathcal{L}$ is a task-specific penalty (e.g., MSE for regression tasks, negative log-likelihood for classification tasks).
In practice, we minimize~\eqref{eq:training_loss} using the Adam optimizer.

\subsection{Computational Complexity}
\label{sec:computational_complexity_ext}

Consider a CUNE with $L_c$ covariance-stage layers, $L_h$ higher-order-stage layers, $F_\ell = F\ \forall\ell$, filter order $Q$ in both stages, $R$ contractions, and a record of $B$ observations in $\mathbb{R}^N$ from which $\mthC$ and $\{\mthM_r\}$ are estimated. This is the setting of $\Gamma_{\text{cov}}$. For $\Gamma_{\text{id}}$ the statistics are instead estimated once from a pool of $T$ samples and shared by all records, so the terms below involving the statistics hold with $B$ replaced by $T$ and are amortized over the dataset, while the per-record terms are evaluated at $B=1$.

\smallskip \noindent \textbf{Statistics.} The covariance $\mthC$ costs $\mathcal{O}(BN^2)$. For one contraction, the weights $w_b = \vcz_b^\Tr \mtA_r \vcz_b$ cost $\mathcal{O}(BN)$ for the identity and for rank-one $\mtA_r$, the weighted Gram matrix $\frac{1}{B}\sum_b w_b \vcz_b\vcz_b^\Tr$ costs $\mathcal{O}(BN^2)$, and the correction terms together with the joint spectral normalization cost $\mathcal{O}(N^3)$, which is dominated for $B \geq N$. The bank thus costs $\mathcal{O}(RBN^2)$ and never forms the $N^4$ cumulant tensor.

\smallskip \noindent \textbf{Covariance stage.} Each layer applies $Q$ powers of $\mthC$ to an $N\times F$ matrix and multiplies by an $F\times F$ weight matrix, for each of the $B$ observations: $\mathcal{O}(QBNF(N+F)L_c)$. The channel average $\bar{\vcz}_b$ that feeds the contractions costs $\mathcal{O}(BNF)$.

\smallskip \noindent \textbf{Interface.} $\Gamma_{\text{id}}$ does not require any operation. $\Gamma_{\text{cov}}$ forms $F$ covariances from $B$ observations, so the cost is $\mathcal{O}(BFN^2)$.

\smallskip \noindent \textbf{Higher-order stage.} With $\Gamma_{\text{id}}$ the stage processes one $N\times F$ matrix per observation and per branch, i.e., $\mathcal{O}(QRNF(N+F)L_h)$ per record. With $\Gamma_{\text{cov}}$ it processes a single $N\times NF$ matrix per branch, so the first layer costs $\mathcal{O}(QR(N^3F + N^2F^2))$, namely $N^3F$ for $\mthM_r^q\mtZ$ and $N^2F^2$ for $\mtZ\mtW$, and each subsequent layer $\mathcal{O}(QRNF(N+F))$.

\smallskip \noindent \textbf{Total.} Per record,
\begin{align*}
\Gamma_{\text{id}}:\ & \mathcal{O}\big(QNF(N+F)(L_c + RL_h)\big) \ \text{plus}\ \mathcal{O}\big(TN^2R + QTNF(N+F)L_c\big)\ \text{once for the pool},\\
\Gamma_{\text{cov}}:\ & \mathcal{O}\big(BN^2(R+F) + QBNF(N+F)L_c + QR\,[N^3F + N^2F^2 + L_h NF(N+F)]\big).
\end{align*}

\smallskip \noindent \textbf{Discussion.} $\Gamma_\text{id}$ and $\Gamma_\text{cov}$ share the cost of the statistics and of the covariance stage, both linear in the number of observations and quadratic in $N$, and they differ in the higher-order stage. With $\Gamma_{\text{id}}$ it is run once per observation and its cost is linear in the number of samples, whereas with $\Gamma_{\text{cov}}$ it is run once per record on $N$-dimensional node features, so its cost is independent of $B$ but cubic in $N$. Whenever $B \geq \max(N,F)$, as in all our experiments, the cubic terms ($\mathcal{O}(N^3)$ corrections, $\mathcal{O}(N^3F)$ first higher-order layer) are dominated by the $\mathcal{O}(BN^2)$ statistics, and both variants cost $\mathcal{O}(N^2B)$ up to constants in $Q, F, R, L_c, L_h$. Since $R$ does not depend on $N$ ($R=1$ for the identity bank and a fixed constant for the learned one), CUNEs scale as $\mathcal{O}(N^2)$ in the data dimension for $B \geq N$, the same as VNNs, whose GSO costs $\mathcal{O}(BN^2)$ and whose layers cost $\mathcal{O}(QBNF(N+F))$.

\smallskip \noindent \textbf{Comparison with FOBI and JADE.}
FOBI computes a single $N\times N$ matrix from $B$ observations in $\mathcal{O}(BN^2)$ and eigendecomposes it in $\mathcal{O}(N^3)$, for a total of $\mathcal{O}(BN^2 + N^3)$. CUNE-identity has the same cost for its GSO and replaces the eigendecomposition with polynomial filtering. JADE computes $\mathcal{O}(N^2)$ matrices of size $N\times N$ in $\mathcal{O}(BN^4)$ and jointly diagonalizes them in $\mathcal{O}(N^3)$ per matrix, for a total of $\mathcal{O}(BN^4 + N^5)$. CUNE-learned costs $\mathcal{O}(RBN^2)$, i.e., lower by a factor $N^2$ in the data-dependent term. These figures count one forward pass, considering the setting in which a pre-trained CUNE is applied to a new dataset, on which ICA methods require recomputing the sources.
% Unlike FOBI and JADE, CUNEs additionally require training.

\subsection{Formal Connection Between CUFs and FOBI/JADE}
\label{app:cuf_ica_theorem}

We provide a theorem showing that the FOBI and JADE transformations are within the space of functions that can be learned by CUFs' frequency response.

\label{cuf_ica_theorem}
\begin{theorem}\label{th:ica_approx}
Consider a CUF as defined in Section~\ref{sec:cuf_cune_def}, with both stages of polynomial order $Q \geq N-1$ and with shift operators computed from the population statistics $\mtC$ and $\mathcal{Q}_{\vcz}(\cdot)$, and observations following the ICA model $\vcx = \mtB\vcs$ with $\mtB$ invertible and $\vcs$ independent, unit-variance sources with excess kurtoses $\kappa_1,\dots,\kappa_N$. Let $S \subseteq \{1,\dots,N\}$ be any subset of sources and $\mtV = \mtC^{-1/2}\mtB$.

\smallskip \noindent 
\textbf{Identity.} If the kurtoses are pairwise distinct (the identifiability condition of FOBI), then there exist coefficients $\{\theta_q,\phi_q\}_q$ such that the CUF with $\mtA_1=\mtI$ implements the source selection of FOBI, $\vcx \mapsto \mtV\,\mathrm{diag}(\mathbf{1}_S)\,\mtV^\top\mtC^{-1/2}\vcx$.

\smallskip \noindent 
\textbf{Learned.} If at most one $\kappa_m$ is zero (the identifiability condition of JADE), then there exist a direction $\vca\in\mathbb{R}^N$ and coefficients $\{\theta_q,\phi_q\}_q$ such that the CUF with $R=1$ and $\mtA_1=\vca\vca^\top$ implements the same source selection.
\end{theorem}

% \label{cuf_ica_theorem}
% \begin{theorem}\label{th:ica_approx}
% Consider a CUF defined in Section~\ref{sec:cuf_cune_def}, both of polynomial order $Q \geq N-1$, and observations following the ICA model $\vcx = \mtB \vcs$ with $\mtB$ invertible and $\vcs$ independent, unit-variance sources with excess kurtoses $\kappa_1,\dots,\kappa_N$. 
% % Let $S$ be any subset of sources.
% % \rev{, and say that a CUF \emph{recovers} $S$ if its output is $\mtV \operatorname{diag}(\mathbf{1}_S) \mtV^\Tr \mtC^{-1/2} \vcx$, the projection of the whitened observations onto the sources in $S$, which is the transformation FOBI and JADE compute up to the fixed rotation $\mtV^\Tr$}.

% \textbf{Identity.} If the kurtoses $\kappa_m$ are pairwise distinct (the identifiability condition of FOBI), then there exist coefficients $\{\theta_q, \phi_q\}_q$ such that the CUF with $\mtA_1 = \mtI$ implements FOBI spectral transformation.

% \textbf{Learned.} If at most one $\kappa_m\!$ is zero (the identifiability condition of JADE), then for an appropriate (learned) direction $\vca \in \mathbb{R}^N$ , there exist coefficients $\{\theta_q, \phi_q\}_q$ such that the CUF with $R=1$ and $\mtA_1 = \vca\vca^\Tr$ implements JADE spectral transformation. 
% % With $R > 1$ directions, it suffices that every pair of sources has distinct frequencies $\mu_{r,m} \neq \mu_{r,m'}$ in at least one branch $r$, which holds with probability one for randomly drawn $\{\vca_r\}_{r=1}^R$.
% \end{theorem}

\begin{myproof}
\textbf{Whitening.} Write $\mtC = \mtU \mathbf{\Lambda} \mtU^\Tr$ with eigenvalues $\lambda_1,\dots,\lambda_N > 0$ (positive since $\mtB$ is invertible). The function $\lambda \mapsto \lambda^{-1/2}$ takes at most $N$ distinct values on $\{\lambda_i\}$, so by Lagrange interpolation there is a polynomial $\theta$ of degree at most $N-1$ with $\theta(\lambda_i) = \lambda_i^{-1/2}$ for all $i$ (repeated eigenvalues receive the same value and impose no additional constraint). With these coefficients the covariance stage outputs $\vcz = \mtU \theta(\mathbf{\Lambda}) \mtU^\Tr \vcx = \mtC^{-1/2}\vcx$, which is whitened, and under the model $\vcz = \mtV\vcs$ with $\mtV = \mtC^{-1/2}\mtB$ orthogonal.
 
\textbf{Spectrum of the contractions.} For whitened $\vcz = \mtV\vcs$, $\mtR = \mtI$ and~\eqref{eq:contraction_def} reads $\mathcal{Q}_\vcz(\mtA) = \mathbb{E}[(\vcz^\Tr\mtA\vcz)\vcz\vcz^\Tr] - \mtI\,\text{tr}(\mtA) - \mtA - \mtA^\Tr$. Substituting $\vcz = \mtV\vcs$ and $\tilde{\mtA} = \mtV^\Tr\mtA\mtV$ gives $\mathcal{Q}_\vcz(\mtA) = \mtV\,\mathcal{Q}_\vcs(\tilde{\mtA})\,\mtV^\Tr$, and for independent unit-variance sources $[\mathcal{Q}_\vcs(\tilde{\mtA})]_{ij} = \sum_{k,l} \text{cum}(s_i,s_j,s_k,s_l) \tilde A_{kl} = \kappa_i \tilde A_{ii} \delta_{ij}$, because the fourth-order cross-cumulants of independent variables vanish unless all indices coincide. Since $\tilde A_{ii} = \vcv_i^\Tr \mtA \vcv_i$, this is~\eqref{eq:contraction_spectrum}.
 
\textbf{Source selection.} Let $\mu_m = \kappa_m \vcv_m^\Tr\mtA\vcv_m$ be the eigenvalue of source $m$ (for $R=1$). If the $\mu_m$ are pairwise distinct, Lagrange interpolation gives a polynomial $\phi$ of degree at most $N-1$ with $\phi(\mu_m) = \mathbf{1}[m \in S]$, and by the spectral analysis $\phi(\mathcal{Q}_\vcz(\mtA))\vcz = \mtV\operatorname{diag}(\mathbf 1_S)\mtV^\Tr\vcz = \mtV\operatorname{diag}(\mathbf 1_S)\mtV^\Tr\mtC^{-1/2}\vcx$, which is the claim. Joint normalization multiplies all $\mu_m$ by the same nonzero constant and preserves distinctness. It remains to verify distinctness in the two cases.
 
\emph{(i)} For $\mtA = \mtI$, $\vcv_m^\Tr\mtA\vcv_m = 1$ and $\mu_m = \kappa_m$, which are pairwise distinct by assumption.
 
\emph{(ii)} For $\mtA = \vca\vca^\Tr$, $\mu_m = \kappa_m (\vcv_m^\Tr\vca)^2$. Write $\vca = \sum_m c_m \vcv_m$, so that $\mu_m = \kappa_m c_m^2$. Since at most one $\kappa_m$ vanishes, there exists a $\vca$ such that the $\mu_m$ are pairwise distinct. For example, choose $c_m^2 = t_m/|\kappa_m|$ for $\kappa_m \neq 0$, with $t_1, \dots, t_N$ distinct positive numbers, and $c_m = 1$ for the (at most one) $m$ with $\kappa_m = 0$. Then $\mu_m = \operatorname{sign}(\kappa_m)\, t_m$ are pairwise distinct, and the interpolation argument of (i) applies. Normalizing $\vca$ to unit norm rescales all $\mu_m$ by the same positive constant and preserves distinctness.
\end{myproof}

Theorem~\ref{th:ica_approx} shows that the source selections implemented by FOBI and JADE are within the space of learnable functions of the CUF via polynomial interpolation. 
This makes CUNEs grounded in the ICA mechanism, supporting their formulation, and extends an analogous result connecting VNNs and PCA in~\citep[Theorem 1]{sihag2022covariance}. 
However, we highlight that ICA and CUNEs are defined with fundamentally different objectives. ICA aims to retrieve the latent sources underlying observations, ignoring label information. CUNEs, instead, solve a downstream task directly, leveraging cumulant information in an ICA-inspired manner, but without explicitly computing the sources.
Note that Theorem~\ref{th:ica_approx} is stated for population statistics. In practice, the CUF is evaluated with $\mthC$ and $\hat{\mathcal{Q}}_{\vcz}$, and its output with the same coefficients differs from the population one by the perturbation bounded by Theorem~\ref{thm:stability_simplified}.

\section{Extended Stability Analysis and Proofs}
\label{sec:stab_proof}

We provide extended results on the stability of CUFs and CUNEs to finite-sample estimation errors, along with their proofs.
  
\subsection{Notation}
Let $\vcx_1,\dots,\vcx_T$ be i.i.d. copies of $\vcx$. Population quantities carry no hat: $\mtC = \mathbb{E}[\vcx\vcx^\top]$, and the contraction operator of $\vcx$ is $\mathcal{Q}_\vcx(\mtB) = \mathbb{E}[(\vcx^\top\mtB\vcx)\vcx\vcx^\top] - \mtC\,\text{tr}(\mtB\mtC) - \mtC\mtB\mtC - \mtC\mtB^\top\mtC$. Sample quantities carry a hat and are obtained by replacing every expectation by a sample average: $\mthC = \frac1T\sum_t \vcx_t\vcx_t^\top$ and
\begin{equation}\label{eq:Qhat_def}
    \hat{\mathcal{Q}}_\vcx(\mtB) = \frac1T\sum_{t=1}^T (\vcx_t^\top\mtB\vcx_t)\vcx_t\vcx_t^\top - \mthC\,\text{tr}(\mtB\mthC) - \mthC\mtB\mthC - \mthC\mtB^\top\mthC .
\end{equation}
For the CUF, $\mtH = \bar\psi(\mtC)$ and $\mthH = \bar\psi(\mthC)$ denote the population and sample covariance filters, $\vcz = \mtH\vcx$, $\vchz = \mthH\vcx$. The unnormalized contractions are $\mtbM_r = \mathcal{Q}_{\vcz}(\mtA_r)$ (population, computed on $\vcz = \mtH\vcx$) and $\mttM_r = \hat{\mathcal{Q}}_{\vchz}(\mtA_r)$ (sample, computed on $\vchz_t = \mthH\vcx_t$), and the normalized ones are $\mtM_r = \mtbM_r/m$ and $\mthM_r = \mttM_r/\hat m$, with $m = \max_{r}\|\mtbM_{r}\|_2$ and $\hat m = \max_{r}\|\mttM_{r}\|_2$.
% OLD: \rev{Throughout the stability proofs, $\bar B_C$ and $\bar P_C$ denote the end-to-end norm and Lipschitz constants of the covariance stage given by Lemma~\ref{lem:composition} below; Assumption~2 enters only through them.}
We use $\Op(\cdot)$ for stochastic boundedness and, as is standard in first-order perturbation analysis, we keep only terms of order $T^{-1/2}$: products of two sample errors are $\Op(T^{-1})$ and are dropped.
For bounded moments, we write $m_4 = \mathbb{E}[\|\vcx\|_2^4]$ and, since $\mathbb{E}[\|\vcx\|_2^2] = \text{tr}(\mtC)$, we define the dimensionless moment ratios $c_4 = m_4 / \text{tr}(\mtC)^2$ and $c_8 = m_8 / \text{tr}(\mtC)^4$, which satisfy $1 \leq c_4 \leq \sqrt{c_8}$ by Jensen's and Cauchy--Schwarz's inequalities. 
Constants depending only on the moment ratios $c_4, c_8$ of Assumption~1 are absorbed into $\Op(\cdot)$. 
 
\subsection{Auxiliary Results}
\label{app:auxiliary_results}

All finite-sample statements below are obtained through the following fact, which we use repeatedly. If $\hat{\mtX} = \frac1T\sum_{t=1}^T \mtX_t$ is a sample mean of i.i.d. random matrices with $\mathbb{E}\mtX_t = \mtX$ and $\mathbb{E}\|\mtX_t\|_F^2 < \infty$, then
\begin{equation}\label{eq:chebyshev_frob}
    \mathbb{E}\|\hat{\mtX} - \mtX\|_F^2 = \sum_{i,j} \mathrm{Var}\big([\hat{\mtX}]_{ij}\big) = \frac1T \sum_{i,j}\mathrm{Var}\big([\mtX_t]_{ij}\big) \leq \frac{\mathbb{E}\|\mtX_t\|_F^2}{T},
\end{equation}
and therefore, by Markov's inequality, $\|\hat{\mtX} - \mtX\|_F \leq \Op\big(\sqrt{\mathbb{E}\|\mtX_t\|_F^2 / T}\big)$. This requires only a finite second moment of the summands, which holds under Assumption~1.

\smallskip\noindent\textbf{Dependent observations.} Independence enters the analysis only through~\eqref{eq:chebyshev_frob}. Let instead $\{\mtX_t\}$ be stationary with $\mathbb{E}\mtX_t=\mtX$, $\mathbb{E}\|\mtX_t\|_F^2<\infty$, and autocovariances $c_{ij}(k)=\mathrm{Cov}([\mtX_t]_{ij},[\mtX_{t+k}]_{ij})$. Then $\mathrm{Var}([\hat{\mtX}]_{ij}) = \frac1T\sum_{|k|<T}(1-\frac{|k|}{T})\,c_{ij}(k) \leq \frac1T\sum_{k\in\mathbb{Z}}|c_{ij}(k)|$, and summing over $(i,j)$,
\begin{equation}\label{eq:ess}
\mathbb{E}\|\hat{\mtX}-\mtX\|_F^2 \leq \frac{\mathbb{E}\|\mtX_t-\mtX\|_F^2}{T_{\text{eff}}}, \qquad T_{\text{eff}} := T\,\frac{\sum_{ij}c_{ij}(0)}{\sum_{ij}\sum_{k}|c_{ij}(k)|} \leq T,
\end{equation}
so~\eqref{eq:chebyshev_frob} holds with $T$ replaced by the effective sample size $T_{\text{eff}}$. If every entry has autocorrelation $\rho^{|k|}$, $T_{\text{eff}}=T\,(1-\rho)/(1+\rho)$. Thus, every statement in this appendix, and hence Theorems~\ref{th:stability_CUNE},~\ref{thm:stability_simplified} and Corollary~\ref{cor:stability_cov}, holds for dependent observations with $T$ (or $B$) replaced by $T_{\text{eff}}$.

Next, we provide two lemmas that are instrumental for the subsequent proofs.
 
\begin{lemma}[Lipschitz functional calculus in Frobenius norm]\label{lem:lipschitz_frob}
Let $\mtS, \mthS \in \mathbb{R}^{N\times N}$ be symmetric and let $h$ be $P$-Lipschitz on an interval containing the spectra of both. Then
\begin{equation}
    \|h(\mthS) - h(\mtS)\|_F \leq P\, \|\mthS - \mtS\|_F, \qquad\text{hence}\qquad \|h(\mthS) - h(\mtS)\|_2 \leq P\sqrt{N}\, \|\mthS - \mtS\|_2 .
\end{equation}
If moreover $\mtS$ and $\mthS$ commute (in particular, if $\mthS = c\,\mtS$ for a scalar $c$), then $\|h(\mthS) - h(\mtS)\|_2 \leq P\,\|\mthS - \mtS\|_2$.
\end{lemma}
\begin{myproof}
Write $\mtS = \sum_i \lambda_i \vcu_i\vcu_i^\top$ and $\mthS = \sum_j \hat\lambda_j \vchu_j\vchu_j^\top$. Since $\{\vcu_i\}$ and $\{\vchu_j\}$ are orthonormal bases, $\|\mtX\|_F^2 = \sum_{i,j} (\vcu_i^\top\mtX\vchu_j)^2$ for any $\mtX$. Now $\vcu_i^\top (h(\mtS) - h(\mthS)) \vchu_j = (h(\lambda_i) - h(\hat\lambda_j))\, \vcu_i^\top\vchu_j$ and $\vcu_i^\top (\mtS - \mthS) \vchu_j = (\lambda_i - \hat\lambda_j)\, \vcu_i^\top\vchu_j$. Therefore
\begin{equation}
    \|h(\mtS) - h(\mthS)\|_F^2 = \sum_{i,j} \big(h(\lambda_i) - h(\hat\lambda_j)\big)^2 (\vcu_i^\top\vchu_j)^2 \leq P^2 \sum_{i,j} (\lambda_i - \hat\lambda_j)^2 (\vcu_i^\top\vchu_j)^2 = P^2 \|\mtS - \mthS\|_F^2 .
\end{equation}
The second claim follows from $\|\mtX\|_2 \leq \|\mtX\|_F \leq \sqrt N \|\mtX\|_2$.
If $\mtS$ and $\mthS$ commute they share an eigenbasis, $\vchu_j = \vcu_j$, so $h(\mthS) - h(\mtS) = \sum_i (h(\hat\lambda_i) - h(\lambda_i))\vcu_i\vcu_i^\top$ has spectral norm $\max_i |h(\hat\lambda_i) - h(\lambda_i)| \leq P\max_i|\hat\lambda_i - \lambda_i| = P\|\mthS - \mtS\|_2$.
\end{myproof}

\begin{lemma}[Composition of the covariance stage]\label{lem:composition}
Under Assumption~2, each of the $F$ output channels of the covariance stage is a covariance filter $\vcx \mapsto \psi_g(\mthC)\vcx$, $g = 1,\dots,F$, and so is their average $\bar\psi = \frac1F\sum_g \psi_g$. Their frequency responses are bounded by $\bar B_C = F^{L_c-1} B_C^{L_c}$ and are $\bar P_C = L_c F^{L_c-1} B_C^{L_c-1} P_C$-Lipschitz on $\mathcal{I}_C$. In particular, $\|\psi_g(\mtS)\|_2 \leq \bar B_C$ for every symmetric $\mtS$ with spectrum in $\mathcal{I}_C$, e.g., $\mtS \in \{\mtC, \mthC\}$.
\end{lemma}
\begin{myproof}
Write layer $\ell$ of the covariance stage channel-wise as $\vcz_\ell^{g} = \sum_{f} \mtH_\ell^{gf}(\mthC)\, \vcz_{\ell-1}^{f}$, where $\mtH_\ell^{gf}(\mthC) = \sum_q [\mtW_{\ell,q}]_{fg}\, \mthC^q$ is a covariance filter with frequency response $\theta_\ell^{gf}$. Since the stage has no nonlinearity and all filters are polynomials in the same matrix $\mthC$, and hence commute, composing the $L_c$ layers from the single input channel $\vcx$ gives
\begin{equation}
    \psi_g(\mthC) = \sum_{f_1,\dots,f_{L_c-1}=1}^{F} \mtH_{L_c}^{g f_{L_c-1}}(\mthC) \cdots \mtH_2^{f_2 f_1}(\mthC)\, \mtH_1^{f_1}(\mthC),
\end{equation}
a sum over $F^{L_c-1}$ channel paths of products of $L_c$ filters. Its frequency response is the corresponding sum of products, $\bar\theta_g(\lambda) = \sum_{\text{paths}} \prod_{\ell=1}^{L_c} \theta_\ell^{(\cdot)}(\lambda)$. Each product is bounded by $B_C^{L_c}$ on $\mathcal{I}_C$, giving $|\bar\theta_g(\lambda)| \leq F^{L_c-1} B_C^{L_c} = \bar B_C$; since $\psi_g(\mtS)$ has eigenvalues $\bar\theta_g(\lambda_i(\mtS))$, this is also its spectral norm bound. For the Lipschitz constant, a product of $L_c$ functions bounded by $B_C$ and $P_C$-Lipschitz on $\mathcal{I}_C$ satisfies, by the telescoping identity $\prod_\ell a_\ell - \prod_\ell b_\ell = \sum_\ell \big(\prod_{\ell' < \ell} a_{\ell'}\big)(a_\ell - b_\ell)\big(\prod_{\ell' > \ell} b_{\ell'}\big)$,
\begin{equation}
    \Big| \prod_{\ell=1}^{L_c} \theta_\ell(\lambda) - \prod_{\ell=1}^{L_c} \theta_\ell(\lambda') \Big| \leq \sum_{\ell=1}^{L_c} B_C^{L_c-1}\, |\theta_\ell(\lambda) - \theta_\ell(\lambda')| \leq L_c B_C^{L_c-1} P_C\, |\lambda - \lambda'|,
\end{equation}
and summing over the $F^{L_c-1}$ paths gives $\bar P_C$. The average $\bar\psi$ has frequency response $\frac1F\sum_g \bar\theta_g$, an average of functions with the same bounds, so it inherits both constants.
\end{myproof}
 
% OLD:
% \begin{lemma}[Sample covariance, \citep{vershynin2018high}, Thm.~5.6.1]\label{lemma:sample_cov_convergence}
% Under Assumption~1, $\|\mthC - \mtC\|_2 \leq \Op\big( \|\mtC\|_2 \sqrt{N\log N / T} \big)$.
% \end{lemma}
\begin{lemma}[Sample covariance]\label{lemma:sample_cov_convergence}
Under Assumption~1,
\begin{equation}
    \|\mthC - \mtC\|_F \leq \Op\Big( \sqrt{\frac{m_4}{T}} \Big) \leq \Op\Big( \sqrt{c_4}\, \|\mtC\|_2\, \frac{N}{\sqrt T} \Big).
\end{equation}
\end{lemma}
\begin{myproof}
$\mthC$ is the sample mean of the i.i.d. matrices $\vcx_t\vcx_t^\top$, with $\mathbb{E}[\vcx_t\vcx_t^\top] = \mtC$ and $\|\vcx_t\vcx_t^\top\|_F^2 = \|\vcx_t\|_2^4$. Applying~\eqref{eq:chebyshev_frob} gives $\mathbb{E}\|\mthC - \mtC\|_F^2 \leq \mathbb{E}\|\vcx\|_2^4 / T = m_4/T$, and Markov's inequality gives the first bound. For the second, $m_4 = c_4\,\text{tr}(\mtC)^2 \leq c_4 N^2 \|\mtC\|_2^2$, since the trace of a positive semidefinite matrix is at most $N$ times its largest eigenvalue.
\end{myproof}
 
\begin{lemma}[Algebraic properties of the contraction]\label{lem:contraction_algebra}
Let $\mtB, \mtH \in \mathbb{R}^{N\times N}$ with $\mtB$ symmetric.
\begin{enumerate}[label=(\alph*),leftmargin=*,nosep]
    \item \emph{Filtering.} $\mathcal{Q}_{\mtH\vcx}(\mtB) = \mtH\, \mathcal{Q}_\vcx(\mtH^\top\mtB\mtH)\, \mtH^\top$, and the same identity holds for the sample operator $\hat{\mathcal{Q}}$.
    \item \emph{Norm.} $\|\mathcal{Q}_\vcx(\mtB)\|_F \leq \tau\, \|\mtB\|_F$, where $\tau = \|\mathcal{T}_\vcx\|_F$.
    % OLD:
    % \item \emph{Joint normalization.} Let $\mtbM_1,\dots,\mtbM_R$ and $\mttM_1,\dots,\mttM_R$ be two banks with $m = \max_r\|\mtbM_r\|_2 \geq \gamma$ and $\Delta = \max_r \|\mttM_r - \mtbM_r\|_2 \leq \gamma/2$. \textcolor{blue}{check how restrictive is this assumption, and if this is what is actually implemented} Then for every $r$,
    % \begin{equation}
    %     \Big\| \frac{\mttM_r}{\max_{r'}\|\mttM_{r'}\|_2} - \frac{\mtbM_r}{\max_{r'}\|\mtbM_{r'}\|_2} \Big\|_2 \leq \frac{4\Delta}{\gamma} .
    % \end{equation}
    \item \emph{Filters of jointly normalized banks.} Let $\mtbM_1,\dots,\mtbM_R$ and $\mttM_1,\dots,\mttM_R$ be two banks of symmetric matrices with $m = \max_r\|\mtbM_r\|_2 \geq \gamma$, $\hat m = \max_r \|\mttM_r\|_2$, and $\Delta = \max_r \|\mttM_r - \mtbM_r\|_F \leq \gamma/2$. Let $h$ be $P$-Lipschitz on $[-2,2]$. Then for every $r$,
    \begin{equation}
        \Big\| h\Big(\frac{\mttM_r}{\hat m}\Big) - h\Big(\frac{\mtbM_r}{m}\Big) \Big\|_2 \leq \frac{4 P \Delta}{\gamma} .
    \end{equation}
\end{enumerate}
\end{lemma}
\begin{myproof}
(a) Let $\vcz = \mtH\vcx$. Cumulants are multilinear, so $\text{cum}(z_i,z_j,z_k,z_l) = \sum_{abcd} H_{ia}H_{jb}H_{kc}H_{ld}\,\text{cum}(x_a,x_b,x_c,x_d)$. Contracting with $\mtB$,
\begin{equation}
    [\mathcal{Q}_\vcz(\mtB)]_{ij} = \sum_{ab} H_{ia}H_{jb} \sum_{cd} \text{cum}(x_a,x_b,x_c,x_d) \Big(\sum_{kl} H_{kc} B_{kl} H_{ld}\Big) = \big[\mtH\, \mathcal{Q}_\vcx(\mtH^\top\mtB\mtH)\, \mtH^\top\big]_{ij}.
\end{equation}
The sample operator is the same polynomial in sample moments, which are multilinear in the same way, so the identity holds verbatim.
(b) $[\mathcal{Q}_\vcx(\mtB)]_{ij} = \sum_{kl} [\mathcal{T}_\vcx]_{ijkl} B_{kl}$ is an inner product between the slice $[\mathcal{T}_\vcx]_{ij\cdot\cdot}$ and $\mtB$; by Cauchy--Schwarz and summing over $(i,j)$, $\|\mathcal{Q}_\vcx(\mtB)\|_F^2 \leq \sum_{ij} \|[\mathcal{T}_\vcx]_{ij\cdot\cdot}\|_F^2\, \|\mtB\|_F^2 = \tau^2\|\mtB\|_F^2$.
% OLD:
% (c) Let $\hat m = \max_r\|\mttM_r\|_2$. By the reverse triangle inequality $|\hat m - m| \leq \Delta$, so $\hat m \geq m - \Delta \geq \gamma/2$. Then
% \begin{equation}
%     \frac{\mttM_r}{\hat m} - \frac{\mtbM_r}{m} = \frac{\mttM_r - \mtbM_r}{\hat m} + \mtbM_r\, \frac{m - \hat m}{\hat m\, m},
% \end{equation}
% whose spectral norm is at most $\Delta/\hat m + (\|\mtbM_r\|_2/m)\,\Delta/\hat m \leq 2\Delta/\hat m \leq 4\Delta/\gamma$, using $\|\mtbM_r\|_2 \leq m$.
(c) By the reverse triangle inequality and $\|\cdot\|_2 \leq \|\cdot\|_F$, $|\hat m - m| \leq \max_r\|\mttM_r - \mtbM_r\|_2 \leq \Delta$, so $\hat m \geq m - \Delta \geq \gamma/2$. All three matrices $\mttM_r/\hat m$, $\mtbM_r/m$ and $\mtbM_r/\hat m$ have spectral norm at most $2$ (the first two at most $1$, and $\|\mtbM_r\|_2/\hat m \leq m/\hat m \leq 1 + \Delta/\hat m \leq 2$), so their spectra lie in $[-2,2]$ where $h$ is $P$-Lipschitz. Adding and subtracting $h(\mtbM_r/\hat m)$,
\begin{equation}
    \Big\| h\Big(\frac{\mttM_r}{\hat m}\Big) - h\Big(\frac{\mtbM_r}{m}\Big) \Big\|_2 \leq \Big\| h\Big(\frac{\mttM_r}{\hat m}\Big) - h\Big(\frac{\mtbM_r}{\hat m}\Big) \Big\|_2 + \Big\| h\Big(\frac{\mtbM_r}{\hat m}\Big) - h\Big(\frac{\mtbM_r}{m}\Big) \Big\|_2 .
\end{equation}
The first term compares two matrices that differ by the estimation error: by Lemma~\ref{lem:lipschitz_frob} in Frobenius norm it is at most $P\|\mttM_r - \mtbM_r\|_F/\hat m \leq 2P\Delta/\gamma$. The second term compares two multiples of the same matrix, which commute, so by the last claim of Lemma~\ref{lem:lipschitz_frob} it is at most $P\|\mtbM_r\|_2\,|1/\hat m - 1/m| = P\,(\|\mtbM_r\|_2/m)\,|m - \hat m|/\hat m \leq P\Delta/\hat m \leq 2P\Delta/\gamma$. Summing gives the claim. 
\end{myproof}

% OLD:
% \begin{lemma}[Finite-sample error of a contraction]\label{lem:contraction_concentration}
% Let $\mtB \in \mathbb{R}^{N\times N}$ be a fixed symmetric matrix. Under Assumption~1, 
% \begin{equation}
%     \|\hat{\mathcal{Q}}_\vcx(\mtB) - \mathcal{Q}_\vcx(\mtB)\|_2 \leq \Op\left( \|\mtB\|_2\, \|\mtC\|_2^2\, N^{3/2} \sqrt{\frac{\log N}{T}} \right).
% \end{equation}
% \end{lemma}
\begin{lemma}[Finite-sample error of a contraction]\label{lem:contraction_concentration}
Let $\mtB \in \mathbb{R}^{N\times N}$ be a fixed symmetric matrix. Under Assumption~1, 
\begin{equation}
    \|\hat{\mathcal{Q}}_\vcx(\mtB) - \mathcal{Q}_\vcx(\mtB)\|_F \leq \Op\left( \sqrt{c_8}\, \|\mtB\|_2\, \|\mtC\|_2^2\, \frac{N^2}{\sqrt{T}} \right).
\end{equation}
\end{lemma}
\begin{myproof}
Split~\eqref{eq:Qhat_def} into the fourth-moment term and the correction terms,
\begin{equation}\label{eq:Q_split}
    \hat{\mathcal{Q}}_\vcx(\mtB) - \mathcal{Q}_\vcx(\mtB) = \underbrace{\big(\mthK_\mtB - \mtK_\mtB\big)}_{\text{(I)}} - \underbrace{\big(\mthC\,\text{tr}(\mtB\mthC) - \mtC\,\text{tr}(\mtB\mtC)\big)}_{\text{(II)}} - 2\underbrace{\big(\mthC\mtB\mthC - \mtC\mtB\mtC\big)}_{\text{(III)}},
\end{equation}
where $\mtK_\mtB = \mathbb{E}[(\vcx^\top\mtB\vcx)\vcx\vcx^\top]$ and $\mthK_\mtB = \frac1T\sum_t (\vcx_t^\top\mtB\vcx_t)\vcx_t\vcx_t^\top$.

\emph{Term (I).} $\mthK_\mtB$ is the sample mean of the i.i.d. matrices $\mtW_t = (\vcx_t^\top\mtB\vcx_t)\vcx_t\vcx_t^\top$, with $\mathbb{E}\mtW_t = \mtK_\mtB$. Since $\|\vcx_t\vcx_t^\top\|_F = \|\vcx_t\|_2^2$ and $|\vcx_t^\top\mtB\vcx_t| \leq \|\mtB\|_2\|\vcx_t\|_2^2$,
\begin{equation}
    \|\mtW_t\|_F^2 = (\vcx_t^\top\mtB\vcx_t)^2\, \|\vcx_t\|_2^4 \leq \|\mtB\|_2^2\, \|\vcx_t\|_2^8, \qquad\text{so}\qquad \mathbb{E}\|\mtW_t\|_F^2 \leq \|\mtB\|_2^2\, m_8 .
\end{equation}
Applying~\eqref{eq:chebyshev_frob} and Markov's inequality,
\begin{equation}
    \|\mthK_\mtB - \mtK_\mtB\|_F \leq \Op\Big( \|\mtB\|_2 \sqrt{\frac{m_8}{T}} \Big) = \Op\Big( \sqrt{c_8}\, \|\mtB\|_2\, \text{tr}(\mtC)^2\, \frac{1}{\sqrt T} \Big) \leq \Op\Big( \sqrt{c_8}\, \|\mtB\|_2\, \|\mtC\|_2^2\, \frac{N^2}{\sqrt T} \Big),
\end{equation}
where we used $m_8 = c_8\,\text{tr}(\mtC)^4$ and $\text{tr}(\mtC) \leq N\|\mtC\|_2$. 
 
\emph{Term (II).} Adding and subtracting $\mtC\,\text{tr}(\mtB\mthC)$,
% OLD:
% \begin{equation}
%     \|\text{(II)}\|_2 \leq \|\mthC - \mtC\|_2\, |\text{tr}(\mtB\mthC)| + \|\mtC\|_2\, |\text{tr}(\mtB(\mthC - \mtC))| . \label{eq:2term0}
% \end{equation}
% Since $\mthC-\mtC$ is symmetric, we use the Cauchy-Schwartz inequality to get
% \begin{equation}
%     |\text{tr}(\mtB(\mthC-\mtC))| \leq \|\mtB\|_F \|\mthC-\mtC\|_F \leq N \|\mtB\|_2 \|\mthC-\mtC\|_2 \label{eq:2term1}.
% \end{equation}
\begin{equation}
    \|\text{(II)}\|_F \leq \|\mthC - \mtC\|_F\, |\text{tr}(\mtB\mthC)| + \|\mtC\|_F\, |\text{tr}(\mtB(\mthC - \mtC))| . \label{eq:2term0}
\end{equation}
By the Cauchy--Schwarz inequality for the trace inner product,
\begin{equation}
    |\text{tr}(\mtB(\mthC-\mtC))| \leq \|\mtB\|_F \|\mthC-\mtC\|_F \leq \sqrt{N} \|\mtB\|_2 \|\mthC-\mtC\|_F \label{eq:2term1},
\end{equation}
and $\|\mtC\|_F \leq \sqrt N\|\mtC\|_2$.
Next, we have
\begin{align}
    \text{tr}(\mtB\mthC) \leq \|\mtB\|_2\,\text{tr}(\mthC) &\leq N \|\mtB\|_2\|\mthC\|_2 \\
    &\leq N \|\mtB\|_2 (\|\mtC\|_2 + \|\mthC-\mtC\|_2) \label{eq:2term2},
\end{align}
where we used $\text{tr}(\mtB\mthC) \leq \|\mtB\|_2\,\text{tr}(\mthC)$ for a positive semidefinite $\mthC$, we added and subtracted $\mtC$ and used triangle inequality. 
Plugging \eqref{eq:2term1} and \eqref{eq:2term2} into \eqref{eq:2term0} yields
% OLD:
% \begin{equation}
% \|\text{(II)}\|_2 \leq 2N\|\mtB\|_2\|\mtC\|_2\|\mthC - \mtC\|_2 + \mathcal{O}(\|\mthC - \mtC\|_2^2).    
% \end{equation}
\begin{equation}
\|\text{(II)}\|_F \leq 2N\|\mtB\|_2\|\mtC\|_2\|\mthC - \mtC\|_F + \mathcal{O}(\|\mthC - \mtC\|_F^2).    
\end{equation}
 
\emph{Term (III).} Rearranging the term, and adding and subtracting $\mtC$, gives
\begin{equation}
    \mthC\mtB\mthC - \mtC\mtB\mtC = (\mthC - \mtC)\mtB\mthC + \mtC\mtB(\mthC - \mtC) = (\mthC - \mtC)\mtB(\mtC - \mtC + \mthC) + \mtC\mtB(\mthC - \mtC).
\end{equation}
% OLD:
% Computing the norm and using triangle inequality yields
% \begin{align}
%     \|\text{(III)}\|_2 &\leq \|\mthC - \mtC\|_2\|\mtB\|_2\|\mtC\|_2 + \|\mtC\|_2\|\mtB\|_2\|\mthC - \mtC\|_2 + \|\mtB\|_2\|\mthC - \mtC\|_2^2 \\
%     &\leq 2\|\mtB\|_2\|\mtC\|_2\|\mthC-\mtC\|_2 + \mathcal{O}(\|\mthC - \mtC\|_2^2).
% \end{align}
Computing the Frobenius norm, using the triangle inequality and $\|\mtX\mtY\|_F \leq \|\mtX\|_F\|\mtY\|_2$, yields
\begin{align}
    \|\text{(III)}\|_F &\leq \|\mthC - \mtC\|_F\|\mtB\|_2\|\mtC\|_2 + \|\mtC\|_2\|\mtB\|_2\|\mthC - \mtC\|_F + \|\mtB\|_2\|\mthC - \mtC\|_F^2 \\
    &\leq 2\|\mtB\|_2\|\mtC\|_2\|\mthC-\mtC\|_F + \mathcal{O}(\|\mthC - \mtC\|_F^2).
\end{align}

% OLD: Substituting Lemma~\ref{lemma:sample_cov_convergence} into (II) and (III) gives $\Op(N\|\mtB\|_2\|\mtC\|_2^2\sqrt{N\log N/T}) = \Op(\|\mtB\|_2\|\mtC\|_2^2 N^{3/2}\sqrt{\log N/T})$, the same order as (I). Summing the three terms proves the claim.
Substituting Lemma~\ref{lemma:sample_cov_convergence} into (II) gives $\Op(2\sqrt{c_4}\,\|\mtB\|_2\|\mtC\|_2^2 N^2/\sqrt T)$, the same order as (I), while (III) is smaller by a factor $N$. Summing the three terms and using $\sqrt{c_4} \leq \sqrt{c_8}$ proves the claim.
\end{myproof}
 
\subsection{Perturbation of the Higher-Order Shift Operators}
 
The following proposition bounds the error of the sample contractions computed on the output of the sample covariance filter, and is the core of both stability theorems.
 
\begin{proposition}\label{prop:contraction_perturbation}
Under Assumptions~1--3, let $\Delta_H = \|\mthH - \mtH\|_2$. For every $r$,
% OLD:
% \begin{equation}\label{eq:unnormalized_bound}
%     \|\mttM_r - \mtbM_r\|_2 \leq B_C^2\, \|\hat{\mathcal{Q}}_\vcx(\bar{\mtA}_r) - \mathcal{Q}_\vcx(\bar{\mtA}_r)\|_2 + 4 B_C^3\, \tau\, \|\mtA_r\|_F\, \Delta_H + \Op\Big(\frac1T\Big), \qquad \bar{\mtA}_r = \mtH^\top\mtA_r\mtH,
% \end{equation}
% and consequently, with $\Delta_M = \max_r \|\mttM_r - \mtbM_r\|_2$,
% \begin{equation}\label{eq:DeltaM_bound}
%     \Delta_M \leq \Op\left( \|\mtC\|_2\, N^{3/2} \sqrt{\frac{\log N}{T}} \Big( B_C^4 \|\mtC\|_2\, \alpha_2 + 4 B_C^3 P_C\, \tau\, \frac{\alpha_F}{\sqrt N} \Big) \right),
%     \qquad
%     \|\mthM_r - \mtM_r\|_F \leq \frac{4\sqrt N}{\gamma}\, \Delta_M .
% \end{equation}
\begin{equation}\label{eq:unnormalized_bound}
    \|\mttM_r - \mtbM_r\|_F \leq \bar{B}_C^2\, \|\hat{\mathcal{Q}}_\vcx(\bar{\mtA}_r) - \mathcal{Q}_\vcx(\bar{\mtA}_r)\|_F + 4 \bar{B}_C^3\, \tau\, \|\mtA_r\|_F\, \Delta_H + \Op\Big(\frac1T\Big), \qquad \bar{\mtA}_r = \mtH^\top\mtA_r\mtH,
\end{equation}
and consequently, with $\Delta_M = \max_r \|\mttM_r - \mtbM_r\|_F$,
\begin{equation}\label{eq:DeltaM_bound}
    \Delta_M \leq \Op\left( \|\mtC\|_2\, \frac{N^2}{\sqrt{T}} \Big( \bar{B}_C^4 \|\mtC\|_2\, \alpha_2 + 4 \bar{B}_C^3 \bar{P}_C\, \tau\, \frac{\alpha_F}{N} \Big) \right),
    \qquad
    \|\mtH_r(\mthM_r) - \mtH_r(\mtM_r)\|_2 \leq \frac{4 P_H}{\gamma}\, \Delta_M .
\end{equation}
\end{proposition}
\begin{myproof}
By Lemma~\ref{lem:contraction_algebra}(a), applied to the sample operator with $\mthH$ and to the population operator with $\mtH$,
\begin{equation}
    \mttM_r = \mthH\, \hat{\mathcal{Q}}_\vcx(\hat{\mtA}_r)\, \mthH^\top, \qquad \mtbM_r = \mtH\, \mathcal{Q}_\vcx(\bar{\mtA}_r)\, \mtH^\top, \qquad \hat{\mtA}_r = \mthH^\top\mtA_r\mthH,\ \ \bar{\mtA}_r = \mtH^\top\mtA_r\mtH .
\end{equation}

Since $\hat{\mathcal{Q}}_\vcx$ and $\mathcal{Q}_\vcx$ are linear in their argument, we can rearrange the error as
\begin{align}
    \mttM_r - \mtbM_r
    &= \underbrace{\mthH\, \big(\hat{\mathcal{Q}}_\vcx - \mathcal{Q}_\vcx\big)(\bar{\mtA}_r)\, \mthH^\top}_{E_1\ \text{(estimation)}}
     + \underbrace{\mthH\, \mathcal{Q}_\vcx(\hat{\mtA}_r - \bar{\mtA}_r)\, \mthH^\top}_{E_2\ \text{(filter error inside)}} \nonumber\\
    &\quad + \underbrace{\mthH\, \mathcal{Q}_\vcx(\bar{\mtA}_r)\, \mthH^\top - \mtH\, \mathcal{Q}_\vcx(\bar{\mtA}_r)\, \mtH^\top}_{E_3\ \text{(filter error outside)}}
     + \underbrace{\mthH\, \big(\hat{\mathcal{Q}}_\vcx - \mathcal{Q}_\vcx\big)(\hat{\mtA}_r - \bar{\mtA}_r)\, \mthH^\top}_{E_4\ \text{(cross term)}} .\label{eq:4terms}
\end{align}
The point of the split is that $E_1$ has a \emph{deterministic} argument $\bar{\mtA}_r$, so Lemma~\ref{lem:contraction_concentration} applies to it, while the sample-dependent argument $\hat{\mtA}_r$ appears only inside the population operator ($E_2$) or multiplied by a second sample error ($E_4$).
 
Before bounding each term, we derive two additional bounds.
From $\|\mthH\|_2 \leq \|\mtH\|_2 + \Delta_H \leq \bar{B}_C + \Delta_H$ we get
\begin{equation}\label{eq:H2}
    \|\mthH\|_2^2 \leq \bar{B}_C^2 + \mathcal{O}(\Delta_H).
\end{equation}
Moreover, we have
\begin{align}
    \|\hat{\mtA}_r - \bar{\mtA}_r\|_F &= \|(\mthH - \mtH)^\top\mtA_r\mthH + \mtH^\top\mtA_r(\mthH - \mtH)\|_F \\
    &\leq \Delta_H\, \|\mtA_r\|_F\, (\|\mthH\|_2 + \|\mtH\|_2) \\
    & \leq \Delta_H\, \|\mtA_r\|_F\, (2\|\mtH\|_2 + \|\mthH - \mtH\|_2) \\
    &\leq 2\bar{B}_C\, \|\mtA_r\|_F\, \Delta_H + \mathcal{O}(\Delta_H^2), \label{eq:argument_error}
\end{align}
where we used $\|\mtX\mtY\|_F \leq \|\mtX\|_2\|\mtY\|_F$, triangle inequality and we added and subtracted $\mtH$.
 
Now, we proceed to bound the 4 terms in \eqref{eq:4terms}, all in Frobenius norm, using $\|\mtX\mtY\mtZ\|_F \leq \|\mtX\|_2\|\mtY\|_F\|\mtZ\|_2$.

\smallskip \noindent $E_1$. We have
% OLD:
% \begin{equation}
%     \|E_1\|_2 \leq \|\mthH\|_2^2\, \|(\hat{\mathcal{Q}}_\vcx - \mathcal{Q}_\vcx)(\bar{\mtA}_r)\|_2 \leq B_C^2\, \|(\hat{\mathcal{Q}}_\vcx - \mathcal{Q}_\vcx)(\bar{\mtA}_r)\|_2 + \mathcal{O}(\Delta_H^{2}) \label{eq:e1},
% \end{equation}
\begin{equation}
    \|E_1\|_F \leq \|\mthH\|_2^2\, \|(\hat{\mathcal{Q}}_\vcx - \mathcal{Q}_\vcx)(\bar{\mtA}_r)\|_F \leq \bar{B}_C^2\, \|(\hat{\mathcal{Q}}_\vcx - \mathcal{Q}_\vcx)(\bar{\mtA}_r)\|_F + \Op\Big(\frac1T\Big) \label{eq:e1},
\end{equation}
which follows from \eqref{eq:H2} and the fact that both $\Delta_H$ and the estimation error are $\Op(T^{-1/2})$.

\smallskip \noindent 
$E_2$. By Lemma~\ref{lem:contraction_algebra}(b) and~\eqref{eq:argument_error}, 
\begin{equation}\label{eq:e2}
    \|E_2\|_{{F}} \leq \|\mthH\|_2^2\, \tau\, \|\hat{\mtA}_r - \bar{\mtA}_r\|_F \leq 2\bar{B}_C^3\,\tau\,\|\mtA_r\|_F\,\Delta_H + \mathcal{O}(\Delta_H^2).
\end{equation}

\smallskip \noindent 
$E_3$. Writing $E_3 = (\mthH - \mtH)\mathcal{Q}_\vcx(\bar{\mtA}_r)\mthH^\top + \mtH\mathcal{Q}_\vcx(\bar{\mtA}_r)(\mthH - \mtH)^\top$ and using $\|\mathcal{Q}_\vcx(\bar{\mtA}_r)\|_{{F}} \leq \tau\|\bar{\mtA}_r\|_F \leq \tau \bar{B}_C^2\|\mtA_r\|_F$, we get 
\begin{equation}\label{eq:e3}
\|E_3\|_{{F}} \leq 2\bar{B}_C^3\,\tau\,\|\mtA_r\|_F\,\Delta_H + \mathcal{O}(\Delta_H^2).    
\end{equation}

\smallskip \noindent 
$E_4$. 
% OLD: Every entry of the tensor $\hat{\mathcal{T}}_\vcx - \mathcal{T}_\vcx$ is a polynomial in sample means of bounded random variables minus its population value, hence $\Op(T^{-1/2})$.
Every entry of the tensor $\hat{\mathcal{T}}_\vcx - \mathcal{T}_\vcx$ is a polynomial in sample means of moments of order at most four of $\vcx$ minus its population value. These sample means have finite variance under Assumption~1, hence are $\Op(T^{-1/2})$ by~\eqref{eq:chebyshev_frob}, and so is every entry of the tensor difference. Since the tensor has finitely many ($N^4$) entries, $\|\hat{\mathcal{T}}_\vcx - \mathcal{T}_\vcx\|_F = \Op(T^{-1/2})$.
By the argument of Lemma~\ref{lem:contraction_algebra}(b), $\|(\hat{\mathcal{Q}}_\vcx - \mathcal{Q}_\vcx)(\hat{\mtA}_r - \bar{\mtA}_r)\|_F \leq \|\hat{\mathcal{T}}_\vcx - \mathcal{T}_\vcx\|_F\|\hat{\mtA}_r - \bar{\mtA}_r\|_F = \Op(T^{-1/2})\|\hat{\mtA}_r - \bar{\mtA}_r\|_F$. Combined with~\eqref{eq:argument_error}, where $\Delta_H = \mathcal{O}_P(T^{-1/2})$, yields
\begin{equation}\label{eq:e4}
    \|E_4\|_{{F}} = \Op(T^{-1/2})\cdot\Op(T^{-1/2}) = \Op(T^{-1}),
\end{equation}
which is negligible compared to the $\Op(T^{-1/2})$ terms.

Replacing \eqref{eq:e1},\eqref{eq:e2},\eqref{eq:e3},\eqref{eq:e4} in \eqref{eq:4terms} gives~\eqref{eq:unnormalized_bound}. 

Finally, we compute the convergence rates. 
% OLD: By Lemma~\ref{lem:lipschitz_frob} and Lemma~\ref{lemma:sample_cov_convergence},
% \begin{equation}\label{eq:DeltaH_rate}
%     \Delta_H = \|\bar\psi(\mthC) - \bar\psi(\mtC)\|_2 \leq P_C\sqrt N\,\|\mthC - \mtC\|_2 \leq \Op\Big( P_C\, \|\mtC\|_2\, N\sqrt{\frac{\log N}{T}} \Big),
% \end{equation}
% and by Lemma~\ref{lem:contraction_concentration} with $\|\bar{\mtA}_r\|_2 \leq B_C^2\|\mtA_r\|_2 \leq B_C^2\alpha_2$,
% \begin{equation}
%     \|(\hat{\mathcal{Q}}_\vcx - \mathcal{Q}_\vcx)(\bar{\mtA}_r)\|_2 \leq \Op\Big( B_C^2\, \alpha_2\, \|\mtC\|_2^2\, N^{3/2}\sqrt{\frac{\log N}{T}} \Big).
% \end{equation}
% Substituting both into~\eqref{eq:unnormalized_bound}, taking the maximum over $r$ and factoring $\|\mtC\|_2 N^{3/2}\sqrt{\log N/T}$ gives the bound on $\Delta_M$ in~\eqref{eq:DeltaM_bound}. Finally, for $T$ large enough that $\Delta_M \leq \gamma/2$, Lemma~\ref{lem:contraction_algebra}(c) gives $\|\mthM_r - \mtM_r\|_2 \leq 4\Delta_M/\gamma$, and $\|\cdot\|_F \leq \sqrt N\|\cdot\|_2$ yields the last claim.
By Lemma~\ref{lem:lipschitz_frob} (the frequency response of $\bar\psi$ is $\bar{P}_C$-Lipschitz on $\mathcal{I}_C$ by Lemma~\ref{lem:composition}) and Lemma~\ref{lemma:sample_cov_convergence},
\begin{equation}\label{eq:DeltaH_rate}
    \Delta_H = \|\bar\psi(\mthC) - \bar\psi(\mtC)\|_2 \leq \|\bar\psi(\mthC) - \bar\psi(\mtC)\|_F \leq \bar{P}_C\,\|\mthC - \mtC\|_F \leq \Op\Big( \bar{P}_C\, \|\mtC\|_2\, \frac{N}{\sqrt{T}} \Big),
\end{equation}
and by Lemma~\ref{lem:contraction_concentration} with $\|\bar{\mtA}_r\|_2 \leq \bar{B}_C^2\|\mtA_r\|_2 \leq \bar{B}_C^2\alpha_2$,
\begin{equation}
    \|(\hat{\mathcal{Q}}_\vcx - \mathcal{Q}_\vcx)(\bar{\mtA}_r)\|_F \leq \Op\Big( \bar{B}_C^2\, \alpha_2\, \|\mtC\|_2^2\, \frac{N^2}{\sqrt{T}} \Big).
\end{equation}
Substituting both into~\eqref{eq:unnormalized_bound}, taking the maximum over $r$ and factoring $\|\mtC\|_2 N^2/\sqrt T$ gives the bound on $\Delta_M$ in~\eqref{eq:DeltaM_bound}. 
% the estimation term contributes $\bar{B}_C^4\|\mtC\|_2\alpha_2$, and the covariance-propagation term $4\bar{B}_C^3\tau\alpha_F \cdot \bar{P}_C\|\mtC\|_2 N/\sqrt T$ contributes $4\bar{B}_C^3\bar{P}_C\tau\alpha_F/N$ after factoring. 
Finally, for $T$ large enough that $\Delta_M \leq \gamma/2$, Lemma~\ref{lem:contraction_algebra}(c) applied to the frequency response $\phi_r$ of $\mtH_r$, which is $P_H$-Lipschitz on $[-2,2]$ by Assumption~2, gives $\|\mtH_r(\mthM_r) - \mtH_r(\mtM_r)\|_2 \leq 4P_H\Delta_M/\gamma$, the last claim.
\end{myproof}
 
\subsection{Filter Stability}

We provide a bound for the stability of a CUF, which we then extend to the complete CUNE.

\begin{theorem}[Finite-Sample Stability of CUF]
\label{thm:stability_simplified}
Let $\vcx \in \mathbb{R}^N$ be zero-mean with covariance $\mtC$, and let $\vcy = \sum_{r} \xi_r \mtH_r(\mtM_r)\vcz$ and $\vchy = \sum_r \xi_r \mtH_r(\mthM_r)\vchz$ be the outputs of a CUF computed with the population and the sample statistics from $T$ samples, respectively, with $\xi$ in the simplex. Under Assumptions~1--3,
% OLD:
% \begin{align}
% \label{eq:simplified_bound}
%     \|\vchy &- \vcy\|_2 \leq \Op \bigg( \frac{P_H B_C^4\, \|\mtC\|_2\, N^{2} \sqrt{\log N}}{\gamma \sqrt{T}} \left( B_C \|\mtC\|_2\, \alpha_2 + \frac{P_C\, \tau\, \alpha_F}{\sqrt{N}} \right) \|\vcx\|_2 \bigg).
% \end{align}
% In particular, for the identity variant and for the learned variant with unit directions, the bracket reduces to $B_C \|\mtC\|_2 + P_C\tau$ and $B_C\|\mtC\|_2 + P_C\tau/\sqrt{N}$, respectively.
% OLD (v3):
% {\color{red}
% \begin{align}
% \label{eq:simplified_bound}
%     \|\vchy &- \vcy\|_2 \leq \Op \bigg( \frac{P_H B_C^4\, \|\mtC\|_2\, N^{2}}{\gamma \sqrt{T}} \left( B_C \|\mtC\|_2\, \alpha_2 + \frac{P_C\, \tau\, \alpha_F}{N} \right) \|\vcx\|_2 \bigg).
% \end{align}
% In particular, for the identity variant and for the learned variant with unit directions, the bracket reduces to $B_C \|\mtC\|_2 + P_C\tau/\sqrt N$ and $B_C\|\mtC\|_2 + P_C\tau/N$, respectively.}
\begin{align}
\label{eq:simplified_bound}
\|\vchy - \vcy\|_2 \leq \Op \bigg( \|\mtC\|_2\, \frac{N}{\sqrt{T}} \bigg[ \frac{P_H \bar{B}_C^4\, N}{\gamma} \left( \bar{B}_C \|\mtC\|_2\, \alpha_2 + \frac{\bar{P}_C\, \tau\, \alpha_F}{N} \right) + B_H \bar{P}_C \bigg] \|\vcx\|_2 \bigg),\end{align}
where $\bar B_C, \bar P_C$ are the end-to-end constants of the covariance stage (Lemma~\ref{lem:composition}), and $B_H$ the bound of Assumption 2. In particular, for the identity variant and for the learned variant with unit directions, the inner parenthesis reduces to $\bar B_C \|\mtC\|_2 + \bar P_C\tau/\sqrt N$ and $\bar B_C\|\mtC\|_2 + \bar P_C\tau/N$, respectively.
\end{theorem}
 
\begin{myproof}
Since weights $\xi_r$ are normalized such that $\sum_r \xi_r = 1$, we have that 
\begin{equation}
    \|\vchy - \vcy\|_2 \leq \sum_r \xi_r\, \|\mtH_r(\mthM_r)\vchz - \mtH_r(\mtM_r)\vcz\|_2 \leq \max_r \|\mtH_r(\mthM_r)\vchz - \mtH_r(\mtM_r)\vcz\|_2.
\end{equation}
That is, bounding the output corresponds to bounding a single branch. Adding and subtracting $\mtH_r(\mtM_r)\vchz$,
\begin{equation}\label{eq:triangle_decomp}
    \|\mtH_r(\mthM_r)\vchz - \mtH_r(\mtM_r)\vcz\|_2 \leq \underbrace{\|\mtH_r(\mthM_r) - \mtH_r(\mtM_r)\|_2\, \|\vchz\|_2}_{\text{(a) higher-order operator error}} + \underbrace{\|\mtH_r(\mtM_r)\|_2\, \|\vchz - \vcz\|_2}_{\text{(b) covariance stage error}} .
\end{equation}
 
\emph{Term (b).} $\|\mtH_r(\mtM_r)\|_2 \leq B_H$ and $\|\vchz - \vcz\|_2 = \|(\mthH - \mtH)\vcx\|_2 \leq \Delta_H\|\vcx\|_2$, so by~\eqref{eq:DeltaH_rate}
% OLD:
% \begin{equation}\label{eq:term_b}
%     \text{(b)} \leq \Op\Big( B_H P_C \|\mtC\|_2\, N \sqrt{\frac{\log N}{T}}\, \|\vcx\|_2 \Big).
% \end{equation}
{
\begin{equation}\label{eq:term_b}
    \text{(b)} \leq \Op\Big( B_H \bar{P}_C \|\mtC\|_2\, \frac{N}{\sqrt{T}}\, \|\vcx\|_2 \Big).
\end{equation}}
 
% OLD:
% \emph{Term (a).} By Lemma~\ref{lem:lipschitz_frob} applied to the higher-order filter and Proposition~\ref{prop:contraction_perturbation},
% \begin{equation}
%     \|\mtH_r(\mthM_r) - \mtH_r(\mtM_r)\|_2 \leq P_H\, \|\mthM_r - \mtM_r\|_F \leq \frac{4 P_H \sqrt N}{\gamma}\, \Delta_M ,
% \end{equation}
% and $\|\vchz\|_2 \leq \|\mthH\|_2\|\vcx\|_2 \leq (B_C + \Delta_H)\|\vcx\|_2$. Keeping the leading order and inserting~\eqref{eq:DeltaM_bound},
% \begin{equation}\label{eq:term_a}
%     \text{(a)} \leq \frac{4 P_H B_C \sqrt N}{\gamma}\, \Delta_M\, \|\vcx\|_2 \leq \Op\left( \frac{P_H B_C^4\, \|\mtC\|_2\, N^2 \sqrt{\log N}}{\gamma\sqrt T} \Big( B_C\|\mtC\|_2\,\alpha_2 + \frac{4 P_C\,\tau\,\alpha_F}{\sqrt N} \Big) \|\vcx\|_2 \right).
% \end{equation}
\emph{Term (a).} By the last claim of Proposition~\ref{prop:contraction_perturbation},
\begin{equation}
    \|\mtH_r(\mthM_r) - \mtH_r(\mtM_r)\|_2 \leq \frac{4 P_H}{\gamma}\, \Delta_M ,
\end{equation}
and $\|\vchz\|_2 \leq \|\mthH\|_2\|\vcx\|_2 \leq (\bar{B}_C + \Delta_H)\|\vcx\|_2$. Keeping the leading order and inserting~\eqref{eq:DeltaM_bound},
\begin{equation}\label{eq:term_a}
    \text{(a)} \leq \frac{4 P_H \bar{B}_C}{\gamma}\, \Delta_M\, \|\vcx\|_2 \leq \Op\left( \frac{P_H \bar{B}_C^4\, \|\mtC\|_2\, N^2}{\gamma\sqrt T} \Big( \bar{B}_C\|\mtC\|_2\,\alpha_2 + \frac{4 \bar{P}_C\,\tau\,\alpha_F}{N} \Big) \|\vcx\|_2 \right).
\end{equation}
 
% Term (b) is of order $N$ and term (a) of order $N^2$ in the dimension, so (a) dominates. 
Summing and absorbing the constant $4$ into $\Op(\cdot)$ gives~\eqref{eq:simplified_bound}. The two special cases follow from $(\alpha_2,\alpha_F) = (1,\sqrt N)$ for $\mtA = \mtI$ and $(1,1)$ for $\mtA = \vca\vca^\top$ with $\|\vca\|_2 = 1$.
\end{myproof}
 
\subsection{Proof of Theorem~\ref{th:stability_CUNE}}

We first state Theorem~\ref{th:stability_CUNE} in a more general form, then provide its proof.

\begin{theorem}[Stability of CUNE]
Consider a CUNE whose covariance stage has $F$ output channels, whose higher-order stage has $L_h$ layers of $F$-channel filterbanks over $R$ branches with a non-expansive pointwise nonlinearity $\rho$, and whose branches are mixed by a convex combination $\xi$. Let $\vcz^L$ and $\vchz^L$ be its outputs computed with the population and the sample statistics, respectively. Under Assumptions~1--3,
% OLD:
% \begin{align}
%     \| \vchz^L &- \vcz^L \|_2 \leq \Op \Bigg( F^{L_h} B_H^{L_h-1}\, \|\mtC\|_2\, N \sqrt{\frac{\log N}{T}} \left[ \frac{L_h P_H B_C^4 N}{\gamma} \left( B_C \|\mtC\|_2\, \alpha_2 + \frac{P_C \tau \alpha_F}{\sqrt N} \right) + B_H P_C \right] \|\vcx\|_2 \Bigg).
% \end{align}

\begin{align}
    \| \vchz^L &- \vcz^L \|_2 \leq \Op \Bigg( F^{L_h} B_H^{L_h-1}\, \|\mtC\|_2\, \frac{N}{\sqrt{T}} \left[ \frac{L_h P_H \bar{B}_C^4 N}{\gamma} \left( \bar{B}_C \|\mtC\|_2\, \alpha_2 + \frac{\bar{P}_C \tau \alpha_F}{N} \right) + B_H \bar{P}_C \right] \|\vcx\|_2 \Bigg).
\end{align}
Theorem~\ref{th:stability_CUNE} follows by setting $B_C \leq 1$ and $B_H \leq 1$ in Assumption~2, so that $\bar B_C \leq F^{L_c-1}$ and $\bar P_C \leq L_c F^{L_c-1} P_C$ by Lemma~\ref{lem:composition}, and factoring $F^{L_c-1}$ out of the square bracket.
\end{theorem}

\textbf{Setup.} The covariance stage outputs $F$ channels $\vcz^{0,f} = \psi_f(\mtC)\vcx$ (population) and $\vchz^{0,f} = \psi_f(\mthC)\vcx$ (sample), $f = 1,\dots,F$. Each branch $r$ of the higher-order stage computes, for $\ell = 1,\dots,L_h$,
\begin{equation}
    \vcz_r^{\ell,g} = \rho\Big( \sum_{f=1}^F \mtH_r^{\ell,gf}(\mtM_r)\, \vcz_r^{\ell-1,f} \Big), \qquad \vchz_r^{\ell,g} = \rho\Big( \sum_{f=1}^F \mtH_r^{\ell,gf}(\mthM_r)\, \vchz_r^{\ell-1,f} \Big),
\end{equation}
with $\vcz_r^{0,f} = \vcz^{0,f}$, and the output is $\vcz^L = \sum_r \xi_r \vcz_r^{L_h}$. Define
% OLD:
% \begin{equation}
%     \Gamma_H = \max_{r,\ell,g,f} \|\mtH_r^{\ell,gf}(\mthM_r) - \mtH_r^{\ell,gf}(\mtM_r)\|_2 \leq \frac{4 P_H\sqrt N}{\gamma}\,\Delta_M,
% \end{equation}
% where the inequality is Lemma~\ref{lem:lipschitz_frob} together with Proposition~\ref{prop:contraction_perturbation}, exactly as in~\eqref{eq:term_a}.
{
\begin{equation}
    \Gamma_H = \max_{r,\ell,g,f} \|\mtH_r^{\ell,gf}(\mthM_r) - \mtH_r^{\ell,gf}(\mtM_r)\|_2 \leq \frac{4 P_H}{\gamma}\,\Delta_M,
\end{equation}
where the inequality is the last claim of Proposition~\ref{prop:contraction_perturbation}, exactly as in~\eqref{eq:term_a}.}

\smallskip \noindent \textbf{Proof.}
By Lemma~\ref{lem:composition}, $\|\vcz^{0,f}\|_2 \leq \bar{B}_C\|\vcx\|_2$, and by~\eqref{eq:DeltaH_rate} applied to each $\psi_f$,
% OLD:
% \begin{equation}\label{eq:e0}
%     e_0 := \max_f \|\vchz^{0,f} - \vcz^{0,f}\|_2 \leq \Delta_H\, \|\vcx\|_2 \leq \Op\Big( P_C\|\mtC\|_2\, N\sqrt{\frac{\log N}{T}}\, \|\vcx\|_2 \Big).
% \end{equation}
\begin{equation}\label{eq:e0}
    e_0 := \max_f \|\vchz^{0,f} - \vcz^{0,f}\|_2 \leq \Delta_H\, \|\vcx\|_2 \leq \Op\Big( \bar{P}_C\|\mtC\|_2\, \frac{N}{\sqrt{T}}\, \|\vcx\|_2 \Big).
\end{equation}
 
Since $\rho$ is non-expansive with $\rho(\mathbf 0) = \mathbf 0$ and $\|\mtH_r^{\ell,gf}(\mtM_r)\|_2 \leq B_H$,
\begin{equation}\label{eq:norm_recursion}
    \|\vcz_r^{\ell,g}\|_2 \leq \sum_f B_H \|\vcz_r^{\ell-1,f}\|_2 \leq F B_H \max_f \|\vcz_r^{\ell-1,f}\|_2 \quad\Longrightarrow\quad \max_g\|\vcz_r^{\ell,g}\|_2 \leq (F B_H)^{\ell} \bar{B}_C \|\vcx\|_2 .
\end{equation}
We now consider the error at a layer $\ell$. Let $e_\ell = \max_{r,g}\|\vchz_r^{\ell,g} - \vcz_r^{\ell,g}\|_2$. Using non-expansiveness of $\rho$, the triangle inequality over $f$, and adding and subtracting $\mtH_r^{\ell,gf}(\mthM_r)\vcz_r^{\ell-1,f}$,
\begin{align}
    \|\vchz_r^{\ell,g} - \vcz_r^{\ell,g}\|_2
    &\leq \sum_f \Big( \|\mtH_r^{\ell,gf}(\mthM_r) - \mtH_r^{\ell,gf}(\mtM_r)\|_2\, \|\vcz_r^{\ell-1,f}\|_2 + \|\mtH_r^{\ell,gf}(\mthM_r)\|_2\, \|\vchz_r^{\ell-1,f} - \vcz_r^{\ell-1,f}\|_2 \Big) \nonumber\\
    &\leq F\,\Gamma_H\, (F B_H)^{\ell-1} \bar{B}_C \|\vcx\|_2 + F (B_H + \Gamma_H)\, e_{\ell-1}, \label{eq:error_recursion}
\end{align}
where we used~\eqref{eq:norm_recursion} and $\|\mtH_r^{\ell,gf}(\mthM_r)\|_2 \leq B_H + \Gamma_H$. Keeping the leading order, $e_\ell \leq a_\ell + F B_H\, e_{\ell-1}$ with $a_\ell = F\Gamma_H (F B_H)^{\ell-1} \bar{B}_C\|\vcx\|_2$. Unrolling the linear recursion,
\begin{equation}\label{eq:unrolled}
    e_{L_h} \leq \sum_{\ell=1}^{L_h} (F B_H)^{L_h - \ell}\, a_\ell + (F B_H)^{L_h} e_0 = L_h\, F\, \Gamma_H\, (F B_H)^{L_h-1} \bar{B}_C \|\vcx\|_2 + (F B_H)^{L_h} e_0 ,
\end{equation}
since every summand equals $F\Gamma_H (FB_H)^{L_h-1}\bar{B}_C\|\vcx\|_2$.
Summing over the branches yields
\begin{equation}
    \|\vchz^L - \vcz^L\|_2 \leq \sum_r \xi_r\, \|\vchz_r^{L_h} - \vcz_r^{L_h}\|_2 \leq e_{L_h} ,
\end{equation}
so the number of branches does not enter the bound because the coefficients $\xi_r$ sum to 1.
 
% OLD:
% Finally, we compute the convergence rates. Inserting $\Gamma_H \leq 4P_H\sqrt N\Delta_M/\gamma$ with $\Delta_M$ from~\eqref{eq:DeltaM_bound}, and $e_0$ from \eqref{eq:e0},
% \begin{align}
%     \|\vchz^L - \vcz^L\|_2
%     &\leq (F B_H)^{L_h-1} F \Big[ L_h B_C\, \frac{4 P_H \sqrt N}{\gamma}\,\Delta_M + B_H\,\Delta_H \Big] \|\vcx\|_2 \nonumber\\
%     &\leq \Op\Bigg( F^{L_h} B_H^{L_h-1}\, \|\mtC\|_2\, N\sqrt{\frac{\log N}{T}} \left[ \frac{L_h P_H B_C^4 N}{\gamma}\Big( B_C\|\mtC\|_2\,\alpha_2 + \frac{P_C\tau\,\alpha_F}{\sqrt N} \Big) + B_H P_C \right] \|\vcx\|_2 \Bigg),
% \end{align}
% where the common factor $\|\mtC\|_2 N\sqrt{\log N/T}$ has been pulled out of both terms and numerical constants absorbed. This is the claim.
Finally, we compute the convergence rates. Inserting $\Gamma_H \leq 4P_H\Delta_M/\gamma$ with $\Delta_M$ from~\eqref{eq:DeltaM_bound}, and $e_0$ from \eqref{eq:e0},
\begin{align}
    \|\vchz^L - \vcz^L\|_2
    &\leq (F B_H)^{L_h-1} F \Big[ L_h \bar{B}_C\, \frac{4 P_H}{\gamma}\,\Delta_M + B_H\,\Delta_H \Big] \|\vcx\|_2 \nonumber\\
    &\leq \Op\Bigg( F^{L_h} B_H^{L_h-1}\, \|\mtC\|_2\, \frac{N}{\sqrt{T}} \left[ \frac{L_h P_H \bar{B}_C^4 N}{\gamma}\Big( \bar{B}_C\|\mtC\|_2\,\alpha_2 + \frac{\bar{P}_C\tau\,\alpha_F}{N} \Big) + B_H \bar{P}_C \right] \|\vcx\|_2 \Bigg),
\end{align}
where the common factor $\|\mtC\|_2 N/\sqrt T$ has been pulled out of both terms and numerical constants absorbed. This is the claim.

\hfill\QED

\smallskip\noindent\textbf{Extension to $\Gamma_{\text{cov}}$.} 
Next, we extend Theorem~\ref{th:stability_CUNE} to consider  $\Gamma_{\text{cov}}$. In this case, the higher-order stage receives estimated node features, so the input itself is perturbed. Since each channel of the covariance stage is a polynomial $\psi_f(\mthC)$, its output covariance is a matrix function of $\mthC$ alone, $\mthC^f_{\vcz} = \psi_f(\mthC)\,\mthC\,\psi_f(\mthC) = g_f(\mthC)$ with $g_f(\lambda)=\theta_f(\lambda)^2\lambda$, which is bounded and Lipschitz on the spectral interval. The input perturbation therefore inherits the $\mathcal{O}_P(N/\sqrt{B})$ rate of the sample covariance and enters the recursion of the proof of Theorem~\ref{th:stability_CUNE} as an additional additive term.
\begin{corollary}[Stability with $\Gamma_{\text{cov}}$]\label{cor:stability_cov}
Consider the CUNE of Theorem~\ref{th:stability_CUNE} with $\Gamma=\Gamma_{\text{cov}}$ and statistics estimated from the $B$ observations of a record, let $\lambda_C$ bound the spectra of $\mtC,\mthC$, and let $\bar{B}_C,\bar{P}_C$ be the end-to-end constants of the covariance stage (Lemma~\ref{lem:composition}). Under Assumptions~1--3, every output channel satisfies
\begin{align}
\|\hat{\vcz}^L &- \vcz^L\|_2 \leq \Op\bigg( N F^{L_h} B_H^{L_h-1}\, \|\mtC\|_2\, \frac{N}{\sqrt{B}} \bigg[ \frac{L_h P_H \bar{B}_C^5\, \|\mtC\|_2\, N}{\gamma} \Big( \bar{B}_C \|\mtC\|_2\, \alpha_2 + \frac{\bar{P}_C\, \tau\, \alpha_F}{N} \Big) + B_H \bar{B}_C \big( \bar{B}_C + \bar{P}_C \lambda_C \big) \bigg] \bigg). \label{eq:cune_stability_cov}
\end{align}
\end{corollary}
Corollary~\ref{cor:stability_cov} has the form of Theorem~\ref{th:stability_CUNE} with three substitutions: the record length $B$ replaces $T$; the input norm $\bar{B}_C\|\vcx\|_2$ and input error $\bar{P}_C\|\vcx\|_2$ of the signal are replaced by those of the covariance features, $\bar{B}_C^2\|\mtC\|_2$ and $\bar{B}_C(\bar{B}_C+2\bar{P}_C\lambda_C)$; and an extra factor $N$ appears because the first higher-order layer aggregates $NF$ input channels. The rate is unchanged, and the leading dependence on the dimension becomes $N^3$, the price of $N$-dimensional node features. 

\begin{myproof}
    With $\Gamma_{\text{cov}}$, the higher-order stage receives the $NF$ columns of $[\mthC^1_{\vcz},\dots,\mthC^F_{\vcz}]$, with $\mthC^f_{\vcz} = \frac1B\sum_b \psi_f(\mthC)\vcx_b\vcx_b^\top\psi_f(\mthC) = \psi_f(\mthC)\,\mthC\,\psi_f(\mthC)$ and population counterpart $\mtC^f_{\vcz} = \psi_f(\mtC)\,\mtC\,\psi_f(\mtC)$. Since $\psi_f(\mthC)$ is a polynomial in $\mthC$, both are matrix functions of the covariance, $\mthC^f_{\vcz} = g_f(\mthC)$ and $\mtC^f_{\vcz}=g_f(\mtC)$ with $g_f(\lambda)=\bar\theta_f(\lambda)^2\lambda$. On $\mathcal{I}_C$, by Lemma~\ref{lem:composition}, $|g_f| \leq \bar{B}_C^2\lambda_C$ and $|g_f'| \leq 2\bar{B}_C\bar{P}_C\lambda_C + \bar{B}_C^2 =: P_g$. We now follow the proof of Theorem~\ref{th:stability_CUNE} with the input channels indexed by $(f,n)$, $\vcz^{0,(f,n)} = \mtC^f_{\vcz}\vce_n$, $\hat{\vcz}^{0,(f,n)} = \mthC^f_{\vcz}\vce_n$ (where $\vce_n$ is the $n$-th canonical basis vector of $\mathbb{R}^N$). Their norm is bounded by $\|\mtC^f_{\vcz}\|_2 \leq \bar{B}_C^2\|\mtC\|_2$, which replaces $\bar{B}_C\|\vcx\|_2$ in~\eqref{eq:norm_recursion}, and their error by
\begin{equation}
e_0 = \max_{f,n}\|(\mthC^f_{\vcz}-\mtC^f_{\vcz})\vce_n\|_2 \leq \max_f \|g_f(\mthC)-g_f(\mtC)\|_F \leq P_g \|\mthC-\mtC\|_F \leq \Op\Big(P_g\|\mtC\|_2\frac{N}{\sqrt{B}}\Big),
\end{equation}
by Lemmas~\ref{lem:lipschitz_frob} and~\ref{lemma:sample_cov_convergence}, which replaces~\eqref{eq:e0}. The contractions are estimated from the same $B$ observations, so $\Delta_M$ is given by~\eqref{eq:DeltaM_bound} with $T$ replaced by $B$. The first higher-order layer sums over $NF$ input channels instead of $F$, so the factor $F$ multiplying $a_1$ and $e_0$ in~\eqref{eq:error_recursion} becomes $NF$, while subsequent layers are unchanged. Unrolling as in~\eqref{eq:unrolled} gives
\begin{equation}
\|\hat{\vcz}^L-\vcz^L\|_2 \leq (FB_H)^{L_h-1} NF \Big[ L_h \bar{B}_C^2\|\mtC\|_2 \frac{4P_H}{\gamma}\Delta_M + B_H P_g \|\mthC-\mtC\|_F \Big],
\end{equation}
and inserting $\Delta_M$ from~\eqref{eq:DeltaM_bound} and the bound on $\|\mthC-\mtC\|_F$, then factoring $\|\mtC\|_2 N/\sqrt{B}$ and absorbing numerical constants, yields~\eqref{eq:cune_stability_cov}. 
\end{myproof}

\section{Experimental Details}
\label{sec:experimental_details}

We report additional information on the datasets and settings of our experiments.

\subsection{Datasets}
\label{app:datasets}

We provide details on the electrocardiography (ECG) datasets and preprocessing used in this work.

\smallskip
\noindent \textbf{PTB-XL}~\citep{ptb_xl} contains 21{,}799 clinical 12-lead ECGs of 10 seconds
from 18{,}869 patients, annotated by cardiologists with diagnostic, form and rhythm
statements. We use the version sampled at 100 Hz (downloaded
from\footnote{\url{https://physionet.org/content/ptb-xl/1.0.3/}}) and keep the first 5 seconds
of the eight linearly independent leads (I, II, V1--V6), so that each record is
$\mtX \in \mathbb{R}^{8 \times 500}$. For \textbf{PTB-XL diagnostic superclass}, the labels are
the five diagnostic superclasses provided with the dataset: normal ECG (NORM), myocardial
infarction (MI), ST/T change (STTC), conduction disturbance (CD) and hypertrophy (HYP). We keep
the 16{,}244 records whose diagnostic statements belong to a single superclass. We use the
patient-wise folds provided with the dataset, with folds 1--8 as training pool and fold 10 as
test set.

\smallskip
\noindent \textbf{Chapman--Shaoxing}~\citep{chapman} contains 45{,}152 12-lead ECGs of 10 seconds
sampled at 500 Hz, one per subject, recorded at Chapman University and Shaoxing People's
Hospital and at Ningbo First Hospital (downloaded
from\footnote{\url{https://physionet.org/content/ecg-arrhythmia/1.0.0/}}). Each record carries
one or more diagnostic labels. We decimate the signals to 100 Hz with an anti-aliasing filter
and keep the first 5 seconds of the same eight leads as for PTB-XL. We build two tasks. For
\textbf{Chapman diagnostic superclass}, we map Chapman classes to the coarser PTB-XL
superclasses based on the clinical meaning of each label: a record is normal if it only
carries sinus-rhythm labels, and a record whose labels fall into several superclasses is
assigned to the most specific one. Exact mappings are reported in the code attached to the
submission. This results in 38{,}944 records. For \textbf{Chapman rhythm}, we keep the records
carrying a single label and the five most frequent labels, which are all rhythms: sinus
bradycardia (SB), sinus rhythm (SR), sinus tachycardia (ST), atrial flutter (AFL) and sinus
irregularity (SA), resulting in 20{,}708 records. Since Chapman provides no folds, we assign
each record to one of 10 folds by hashing its identifier, and use folds 1--8 as training pool
and fold 10 as test set, as for PTB-XL.

\smallskip
\noindent \textbf{Label budgets and preprocessing.} For a budget of
$T_\text{lab} \in \{10, 20, 50, 100, 200\}$ labelled records per class, we draw $T_\text{lab}$ records per class for
training and $T_\text{lab}$ further records per class for validation from the training pool, with 5
independent draws (folds). The test set is the whole test fold and is the same for every
budget and draw. Each lead is standardized with the mean and standard deviation of 50{,}000
observations sampled from the records of the training pool.

\begin{table}[t]
    \centering
    \caption{Lag-1 autocorrelation of the within-record observations and resulting effective sample size $B_{\text{eff}} = B\,(1-\rho_1)/(1+\rho_1)$ for $B=500$, averaged over records.}
    \label{tab:ess}
    \begin{tabular}{lcc}
        \toprule
        Dataset & $\rho_1$ & $T_{\text{eff}}$ (of 500) \\
        \midrule
        PTB-XL, superclass  & 0.77 & 104 \\
        Chapman, superclass & 0.74 & 111 \\
        Chapman, rhythm     & 0.73 & 108 \\
        \bottomrule
    \end{tabular}
\end{table}

\smallskip
\noindent \textbf{Effective sample sizes.}
Table~\ref{tab:ess} reports the autocorrelation and effective sample sizes of ECG records, confirming that within-record samples are correlated. While this contradicts our independence assumption, our theoretical results hold by replacing $T$ with the effective sample sizes.

\subsection{Hyperparameters and Implementation Details}
\label{app:hyperparams_implementation}

For all models on all datasets, we select the best hyperparameters on a validation set, per
dataset, label budget and fold, using balanced accuracy.
The selected configurations are available in the code attached to the submission.
We specify the grids below.

For \cune{} on the ECG corpora, we optimize the order of the polynomial front end
$K_p \in \{3,6\}$, the number of contractions in the operator bank $R \in \{4,8\}$, the
filter order $K \in \{1,2\}$, the number of filter layers $L \in \{1,2\}$ and the hidden
size $F \in \{16,32\}$. The identity-bank ablation has $R = 1$ by construction, so we widen
its hidden size to $F \in \{16,32,64\}$ to reach a parameter capacity comparable to
CUNE-learned. On the synthetic mixtures we use $F_{\text{cov}} \in \{1,16\}$, and optimize
$K \in \{1,2,3\}$, $R \in \{4,8\}$ and the node aggregation among
$\{\operatorname{cat}, \operatorname{mean}\}$ with hidden size $F = 16$ and $2$ filter
layers.

For VNNs, we optimize the number of layers $L \in \{1,2,3\}$, the embedding size
$F \in \{16,32,64\}$, the filter order $K \in \{2,3,4\}$, the covariance normalization among
$\{\text{spectral}, \text{trace}\}$ and the node aggregation among
$\{\operatorname{cat}, \operatorname{mean}\}$, giving $108$ configurations. The downstream
readout is an MLP of $2$ layers and hidden size $F$.

For PCA, FastICA and JADE we set the number of components to the number of channels ($8$ on
ECG, $20$ on the synthetic mixtures). The Raw Feat.\ baseline applies the same predictors
directly to the input. The predictor is selected among logistic regression with
$C \in \{0.01, 0.1, 1, 10\}$, gradient boosting with $\{150, 300\}$ iterations and learning
rate $\{0.05, 0.1\}$, and MLPs. On the synthetic mixtures the MLPs have hidden sizes
$\{(64), (128,128), (256,256,256)\}$ and $\ell_2$ penalty $\alpha \in \{10^{-3}, 10^{-1}\}$,
giving $14$ candidates. 
On ECG, two predictor families are searched and validation keeps the better one. The first
is an MLP with hidden sizes $\{(8), (32), (64,64), (128,128), (64,64,64), (128,128,128),
(256,256,256)\}$ and $\alpha \in \{10^{-3}, 10^{-1}\}$, evaluated on both aggregations of
every input, the $4{,}000$-column $\operatorname{concat}$ included. The second is the
synthetic grid (logistic regression, gradient boosting and MLPs of $\{(64), (128,128),
(256,256,256)\}$), evaluated on the $\operatorname{logvar}$ aggregation of the projections
and on the $\operatorname{concat}$ aggregation of the raw input; in this family the
$(256,256,256)$ MLP is offered only below $512$ input features, so on the raw
$\operatorname{concat}$ its deepest MLP is $(128,128)$. The largest predictor reaches
$137{,}221$ parameters on the $16$-column aggregation and $1{,}157{,}125$ on the
$4{,}000$-column one on ECG, both from the first family, and $137{,}988$ on the synthetic
mixtures, against $39{,}244$ and $21{,}860$ for the largest \cune{}, so no baseline is
capacity-limited relative to the model (Table~\ref{tab:capacity}).

PCA, FastICA and JADE estimate a single projection matrix on a pool of unlabelled
observations and apply it to every record: on the synthetic mixtures, the unlabelled pool of
$T$ observations; on ECG, $50{,}000$ observations sampled from the training records. While
this differs from \cune{} and VNNs, which estimate covariances and cumulants per record, it
results in better performance for these baselines. Therefore, we opt for this formulation to
ensure that baselines are used in their best variant.

For SISR we use the authors' implementation of the stochastic algorithm from the public repository\footnote{https://github.com/ronakdm/SISR}, and we adapt it to our setting. Since each record
carries a single label, we supervise the whole source vector instead of a single source. The
prediction model is a linear classifier on the upper triangle of the covariance of the
estimated sources, the statistic used by \cune{} and VNNs, and its gradient with respect to
every row of the unmixing matrix enters the proximal update. We optimize the supervision
weight $\lambda \in \{3\cdot 10^{-5}, 1, 10, 30, 100\}$ and the model learning rate
$\eta_p \in \{10^{-4}, 10^{-3}\}$ over $3$ seeds, with $\eta_u = 10^{-3}$, batch shape
$(32, 64)$, the Huber density and weight decay $10^{-2}$. We train for at most $10{,}000$
iterations and keep the checkpoint with the best validation balanced accuracy, evaluated
every $250$ iterations. As the jointly trained model has only $249$ parameters, we also fix
the unmixing matrix of the selected fit and train a separate predictor on its sources, with
either the upper triangle of their covariance or their $\operatorname{logvar}$ aggregation
as features, as suggested in the original paper~\citep{mehta2025supervised}. This predictor is selected among the union of the ECG predictors above:
logistic regression, gradient boosting and MLPs with hidden sizes $\{(8), (32), (64),
(64,64), (128,128), (64,64,64), (128,128,128), (256,256,256)\}$ and
$\alpha \in \{10^{-3}, 10^{-1}\}$, giving $24$ candidates per feature set, the largest with
$142{,}341$ parameters. For each fold, we report the jointly trained model or this
predictor, whichever has the higher validation balanced accuracy.

We implement \cune{}, the VNNs and SISR in PyTorch~\citep{paszke2019pytorch}. We train
\cune{} and the VNNs for at most $300$ epochs with patience $30$ on validation balanced
accuracy, batch size $64$, and the Adam optimizer with learning rate $3\cdot 10^{-3}$ and
weight decay $10^{-5}$, minimizing a class-weighted negative log-likelihood. We standardize
every channel using statistics computed on the unlabelled training pool, normalize the
covariance shift operator by its spectral norm, and normalize the operator bank jointly, by
the largest spectral norm among its $R$ matrices, so that the relative scale of the
contractions is preserved. We implement PCA, FastICA, the MLPs, logistic regression and
gradient boosting with scikit-learn~\citep{scikit-learn}, and JADE following Cardoso's
reference implementation.

For the finite-sample stability experiments, we use the best hyperparameter configuration
from the main experiments for each dataset, fold and task, with $200$ labeled records per
class, and evaluate on the full test set. Since the perturbation acts on each record's own
observations, JADE is refit per record on the same subset of observations as \cune{}, and
its predictor is a fixed MLP with hidden sizes $(128,128)$ trained on the unperturbed
features.

Neural models are trained on an NVIDIA A40 GPU; SISR, the decompositions and the
scikit-learn predictors run on CPU.

\begin{table}[t]
\centering
\caption{Maximum number of trainable parameters over each model's hyperparameter grid.}
\label{tab:capacity}
\small
\begin{tabular}{lrr}
\toprule
Model & Synthetic ($N = 20$) & ECG ($N = 8$) \\
\midrule
\cune{} (learned)            & $21{,}860$  & $39{,}244$ \\
\cune{} (identity)           & $7{,}364$   & $47{,}116$ \\
VNN                          & $123{,}716$ & $76{,}869$ \\
SISR                         & --          & $142{,}405$ \\
PCA / FastICA / JADE         & $137{,}988$ & $1{,}157{,}125$ \\
Raw Feat.                    & $137{,}988$ & $1{,}157{,}125$ \\
\bottomrule
\end{tabular}
\end{table}

\section{Additional Experiments}
\label{sec:additional_experiments}

We provide additional results by extending our synthetic evaluation, reporting task-accuracy under finite-sample estimation errors and measuring wall-clock times to corroborate our time complexity analysis.

\subsection{Extended Synthetic Experiments}
\label{sec:synth_additional}

\begin{figure}
    \centering
    \includegraphics[width=.9\linewidth]{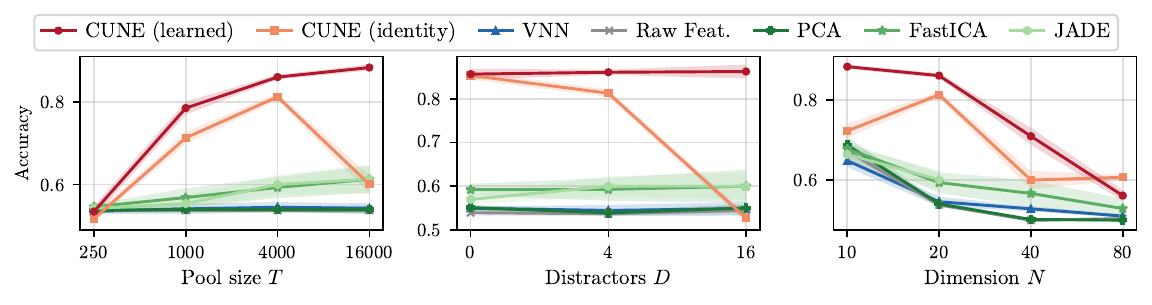}
    \caption{Impact of parameters $T,D$ on the synthetic dataset \textbf{needle}.}
    \label{fig:synth_extra}
\end{figure}

Figure~\ref{fig:synth_extra} shows the performance of CUNE and baselines on the synthetic dataset \textbf{needle} described in Section~\ref{sec:synth} when varying the number of samples in the unlabeled pool $T$, the number of distractor sources $D$ and the sample dimension $N$. 
At $T=250$, all models produce near-random accuracy as statistical moments are poorly estimated. From $T=1000$, increasing $T$ yields improvements in CUNE-learned, JADE and FastICA, since they are better at estimating relevant sources for the task. PCA and VNNs are insensitive to the pool size, since the second-order statistics they consider are not relevant for the task. 
CUNE-identity drops at $T=16000$, since a more accurate moment estimation makes the sources less distinguishable in this setting, which is by design unfavorable to CUNE-identity.
Analogously, increasing the number of distractor sources $D$ affects CUNE-identity significantly, since it makes it more difficult to discern task-relevant sources from distractors.
All methods perform worse as $N$ increases, but the advantage of CUNEs compared to alternatives remains as both variants always outperform the baselines. We do not report JADE's results for $N=40, 80$ because its computation time did not meet our time cutoff.

\begin{figure}
    \centering
    \includegraphics[width=\linewidth]{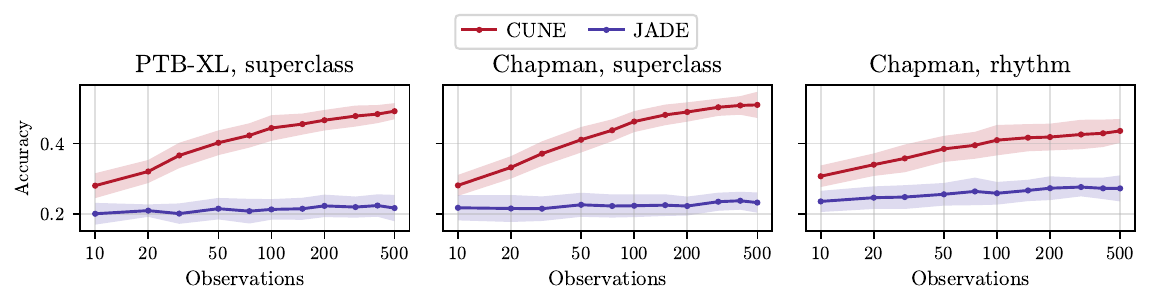}
    \caption{Accuracy under finite-sample perturbations.}
    \label{fig:stab_acc}
\end{figure}

\begin{figure}
    \centering
    \includegraphics[width=\linewidth]{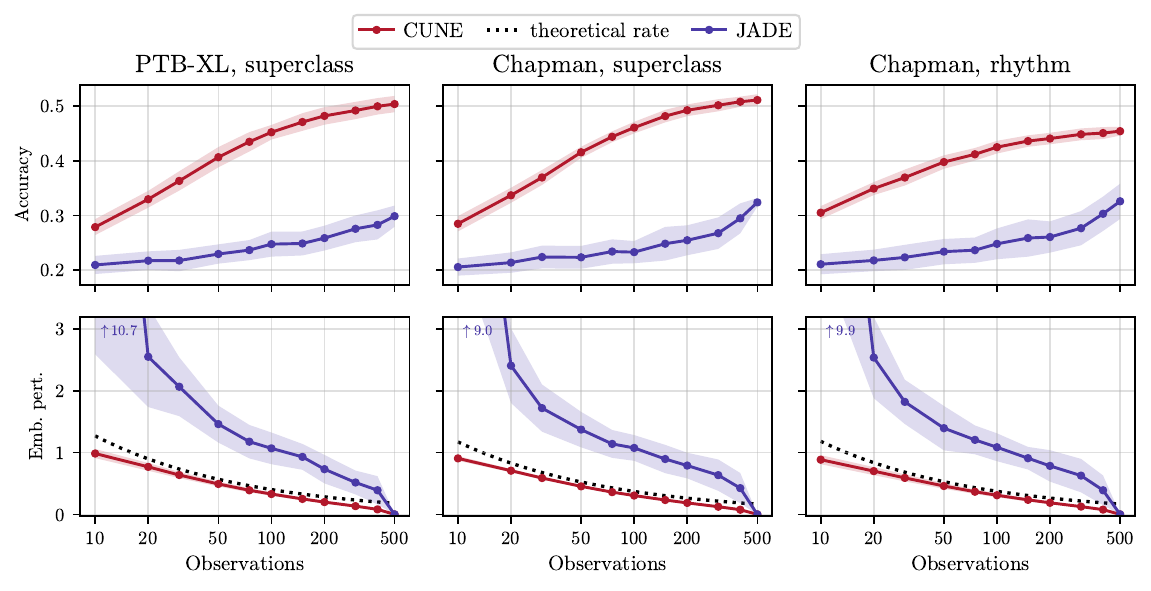}
    \caption{Accuracy and embedding perturbations under finite-sample estimation errors with JADE's cumulants estimated from a pool instead of per-record.}
    \label{fig:stab_acc_pool}
\end{figure}

\begin{figure}
    \centering
    \includegraphics[width=\linewidth]{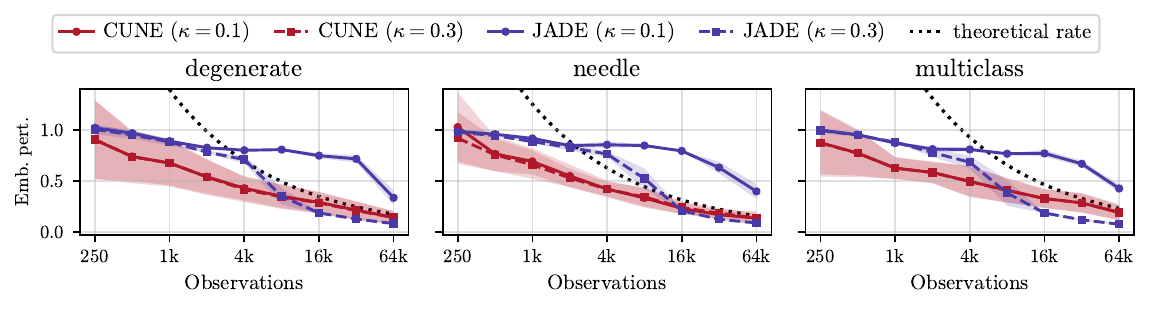}
    \caption{Embedding perturbations under finite-sample estimation errors on synthetic datasets where sources have different kurtosis $\kappa$.}
    \label{fig:stab_synth}
\end{figure}

\begin{figure}
    \centering
    \includegraphics[width=\linewidth]{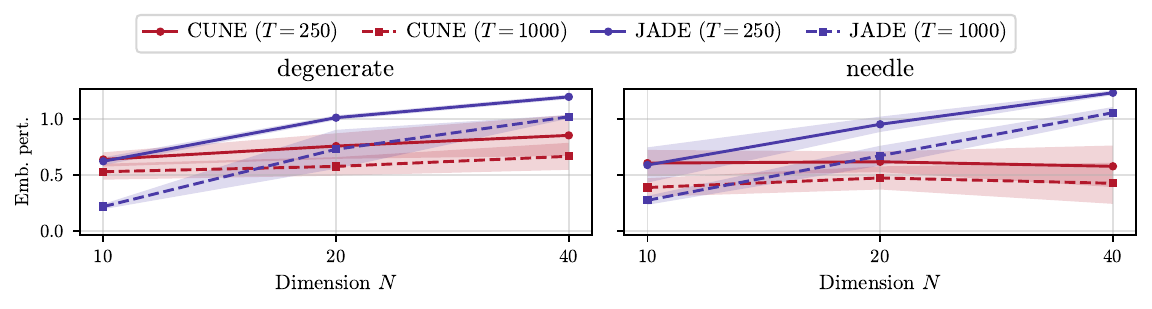}
    \caption{Embedding perturbations under finite-sample estimation errors for varying data dimension $N$.}
    \label{fig:stab_synth_N}
\end{figure}

\subsection{Extended Stability Analysis}
\label{app:stability_exp_extended}

We report extended results for the stability analysis under the same protocol of the main paper. 

\smallskip \noindent \textbf{Accuracy under perturbations.}
Figure~\ref{fig:stab_acc} shows the task accuracy of CUNE and JADE under finite-sample perturbations. CUNE maintains a consistent performance up to 200 samples, then suffers from a decrease in extreme low-sample regimes. JADE is less affected, although the sample projection is noisier (cf. Figure~\ref{fig:stability}), because the prediction quality is lower in general (i.e., close to random guessing). 

\smallskip \noindent \textbf{JADE with pool estimations.}
Figure~\ref{fig:stab_acc_pool}, instead, reports the stability of CUNE and JADE when JADE's cumulants are computed from a pool instead of per-sample, with the pool size matched to the number of samples CUNE uses to estimate its statistics. Thus, this setting is closer to that of the main experiments in Figure~\ref{fig:main_exp}. Also in this case, JADE's performance remains worse than CUNE across perturbations, and its embedding perturbations are significantly larger.

\smallskip \noindent \textbf{Stability of synthetic data.}
Figure~\ref{fig:stab_synth} shows the stability results in a synthetic setting where all our theoretical assumptions are met. We evaluate two datasets where sources have different kurtosis values $\kappa$, which affects JADE.
Consistently with the theoretical results, JADE's stability largely depends on the source kurtosis, and for $\kappa=0.1$ the embedding perturbation is large already with 32k samples. CUNE, instead, is significantly less sensitive to the source kurtosis.
We also evaluate the impact of the data dimensionality $N$ in Figure~\ref{fig:stab_synth_N}. Here, JADE's stability is more significantly impacted by larger $N$ than CUNE, which produces more consistent embeddings.

\begin{table}[t]
\centering
\caption{Balanced test accuracy on the ECG tasks for CUNE and control models.}
\label{tab:ecg_ablation}
\small
\setlength{\tabcolsep}{4pt}
\begin{tabular}{rccccc}
\toprule
Labels/class & CUNE-id & CUNE-learned & CUNE-random & Cov.\ swap & MLP control \\
\midrule
\multicolumn{6}{l}{\textit{PTB-XL (superclass)}} \\
10 & \textbf{35.0} $\pm$ 1.9 & 32.7 $\pm$ 2.6 & 34.7 $\pm$ 1.2 & 29.9 $\pm$ 4.5 & 29.5 $\pm$ 0.9 \\
20 & \textbf{37.3} $\pm$ 1.4 & 36.9 $\pm$ 1.7 & 36.7 $\pm$ 3.2 & 35.0 $\pm$ 1.7 & 31.0 $\pm$ 1.9 \\
50 & \textbf{44.8} $\pm$ 1.2 & 43.9 $\pm$ 2.6 & 44.1 $\pm$ 1.8 & 39.8 $\pm$ 1.1 & 35.2 $\pm$ 3.1 \\
100 & \textbf{48.3} $\pm$ 1.1 & 47.1 $\pm$ 2.1 & 47.6 $\pm$ 1.6 & 41.9 $\pm$ 1.5 & 38.6 $\pm$ 1.4 \\
200 & 50.2 $\pm$ 0.7 & \textbf{50.4} $\pm$ 1.5 & 49.5 $\pm$ 1.5 & 45.7 $\pm$ 1.5 & 41.0 $\pm$ 1.1 \\
\midrule
\multicolumn{6}{l}{\textit{Chapman (superclass)}} \\
10 & 34.2 $\pm$ 2.0 & \textbf{36.5} $\pm$ 2.4 & 32.9 $\pm$ 2.9 & 32.8 $\pm$ 3.5 & 32.4 $\pm$ 3.5 \\
20 & \textbf{40.6} $\pm$ 1.8 & 39.7 $\pm$ 1.8 & 39.7 $\pm$ 2.1 & 36.6 $\pm$ 2.4 & 34.6 $\pm$ 2.6 \\
50 & \textbf{44.4} $\pm$ 1.5 & 44.0 $\pm$ 1.6 & 43.8 $\pm$ 2.3 & 42.6 $\pm$ 1.5 & 38.1 $\pm$ 0.8 \\
100 & 47.5 $\pm$ 2.2 & \textbf{48.6} $\pm$ 1.2 & 47.2 $\pm$ 1.2 & 45.4 $\pm$ 1.9 & 40.3 $\pm$ 1.7 \\
200 & 51.1 $\pm$ 1.1 & 51.1 $\pm$ 1.1 & \textbf{51.5} $\pm$ 0.9 & 48.0 $\pm$ 1.7 & 42.6 $\pm$ 1.4 \\
\midrule
\multicolumn{6}{l}{\textit{Chapman (rhythm)}} \\
10 & 27.8 $\pm$ 2.4 & \textbf{30.7} $\pm$ 1.8 & 27.0 $\pm$ 1.6 & 27.9 $\pm$ 1.1 & 28.7 $\pm$ 2.6 \\
20 & 32.5 $\pm$ 3.3 & 33.1 $\pm$ 2.2 & \textbf{33.2} $\pm$ 1.9 & 31.8 $\pm$ 3.6 & 30.4 $\pm$ 3.4 \\
50 & \textbf{38.3} $\pm$ 3.1 & 37.6 $\pm$ 2.2 & 37.8 $\pm$ 2.4 & 36.1 $\pm$ 2.4 & 33.4 $\pm$ 4.5 \\
100 & \textbf{42.4} $\pm$ 1.9 & 41.2 $\pm$ 2.8 & 39.6 $\pm$ 1.0 & 38.6 $\pm$ 2.2 & 35.7 $\pm$ 1.5 \\
200 & 44.2 $\pm$ 0.6 & \textbf{45.4} $\pm$ 0.8 & 44.5 $\pm$ 1.5 & 41.4 $\pm$ 1.5 & 38.3 $\pm$ 0.8 \\
\bottomrule
\end{tabular}
\end{table}

\begin{table}[t]
\centering
\caption{Balanced test accuracy on the synthetic tasks ($N = 20$, $T = 4000$) for CUNE-id, CUNE-learned and CUNE-random.}
\label{tab:synth_bank}
\small
\setlength{\tabcolsep}{4pt}
\begin{tabular}{rccc}
\toprule
Labels/class & CUNE-id & CUNE-learned & CUNE-random \\
\midrule
\multicolumn{4}{l}{\textit{Degenerate (chance 50\%)}} \\
25 & 58.5 $\pm$ 2.4 & \textbf{65.1} $\pm$ 6.3 & 63.5 $\pm$ 6.1 \\
50 & 65.6 $\pm$ 2.2 & \textbf{74.4} $\pm$ 3.1 & 69.2 $\pm$ 2.0 \\
100 & 72.2 $\pm$ 3.1 & \textbf{79.8} $\pm$ 1.7 & 70.5 $\pm$ 0.9 \\
200 & 77.7 $\pm$ 1.2 & \textbf{85.7} $\pm$ 1.3 & 73.5 $\pm$ 2.3 \\
400 & 83.0 $\pm$ 1.1 & \textbf{90.4} $\pm$ 1.6 & 80.9 $\pm$ 1.0 \\
1600 & 92.6 $\pm$ 0.9 & \textbf{95.5} $\pm$ 0.5 & 93.7 $\pm$ 0.9 \\
\midrule
\multicolumn{4}{l}{\textit{Needle (chance 50\%)}} \\
25 & 72.4 $\pm$ 4.9 & \textbf{81.7} $\pm$ 4.3 & 75.3 $\pm$ 3.9 \\
50 & 81.3 $\pm$ 1.9 & \textbf{86.1} $\pm$ 1.3 & 79.9 $\pm$ 2.3 \\
100 & 84.8 $\pm$ 1.6 & \textbf{90.3} $\pm$ 1.2 & 85.8 $\pm$ 1.8 \\
200 & 86.7 $\pm$ 1.2 & \textbf{92.7} $\pm$ 0.8 & 88.3 $\pm$ 0.9 \\
400 & 91.1 $\pm$ 0.6 & \textbf{94.9} $\pm$ 1.1 & 91.5 $\pm$ 1.1 \\
1600 & 96.2 $\pm$ 0.7 & \textbf{97.9} $\pm$ 0.5 & 96.8 $\pm$ 0.7 \\
\midrule
\multicolumn{4}{l}{\textit{Multiclass (chance 25\%)}} \\
25 & 42.4 $\pm$ 3.9 & \textbf{46.3} $\pm$ 4.8 & 35.5 $\pm$ 2.5 \\
50 & 47.7 $\pm$ 4.7 & \textbf{58.4} $\pm$ 8.6 & 39.8 $\pm$ 3.4 \\
100 & 55.7 $\pm$ 0.9 & \textbf{72.6} $\pm$ 3.9 & 44.3 $\pm$ 2.0 \\
200 & 62.8 $\pm$ 2.3 & \textbf{81.8} $\pm$ 1.9 & 51.0 $\pm$ 1.3 \\
400 & 75.9 $\pm$ 0.9 & \textbf{85.2} $\pm$ 0.3 & 70.3 $\pm$ 2.1 \\
1600 & 90.5 $\pm$ 0.5 & \textbf{91.2} $\pm$ 0.8 & 89.7 $\pm$ 0.6 \\
\bottomrule
\end{tabular}
\end{table}

\subsection{Additional Experimental Controls}
\label{app:controls}

We present here the results of additional variants of CUNEs to validate their specific implementation.
First, we evaluate a CUNE where the contraction matrices are selected at random, to validate the impact of learning multiple contraction directions. 
Second, we assess an MLP that receives in input the same statistics as CUNE-learned, to validate the need of graph-based neural networks.
Third, we replace a covariance matrix instead of the cumulant matrix of a trained CUNE, to validate the need of cumulant-based graphs.

On the synthetic tasks, where the label depends on a few specific source directions, CUNE-learned beats both identity and random, while random does not improve over identity (cf. Tables~\ref{tab:synth_bank} and~\ref{tab:ecg_ablation}). 
On ECG, all three banks are close, with random marginally below the other two. This shows that adding random contractions is not beneficial on its own, and learning the relevant ones is required.
As for the MLP and the covariance swap controls, they both perform worse than CUNE on real datasets (cf. Table~\ref{tab:ecg_ablation}). This justifies the effectiveness of graph-based neural networks and cumulant graphs, as opposed to alternative choices.

\begin{figure}[t]
    \centering
    \includegraphics[width=0.6\linewidth]{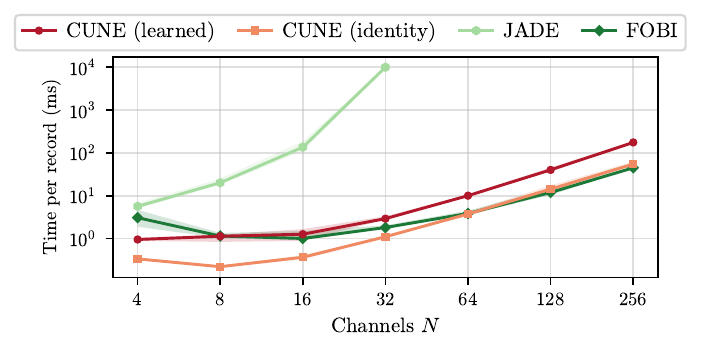}
    \caption{Wall-clock times for CUNE, FOBI and JADE on synthetic data of increasing dimensionality $N$.}
    \label{fig:timing}
\end{figure}

\subsection{Wall-Clock Times}
\label{sec:timing}

Figure~\ref{fig:timing} shows a timing comparison between CUNEs, JADE and FOBI (followed by MLP readouts). CUNEs are pre-trained and the timing considers a forward pass, while for ICA baselines we also compute the time for source recovery. This corresponds to the scenario where these methods are applied to unseen data. Pre-trained CUNEs can be directly applied on re-computed data statistics, while ICA-based methods require to recover the sources first. This is also the setting considered in our complexity analysis in Section~\ref{sec:computational_complexity_ext}.

Consistently with our theory, CUNEs and FOBI scale with the same rate with $N$, while JADE's complexity increases much faster due to the $\mathcal{O}(N^2)$ contraction matrices it computes. CUNE-learned and CUNE-identity are shifted by a fixed offset related to the $R$ contraction matrices of CUNE-learned as opposed to the one of CUNE-identity. However, $R$ is independent from $N$, which avoids the expensive scaling of JADE.

\smallskip \noindent \textbf{Main results.} Table~\ref{tab:main_results} reports the same results as Figure~\ref{fig:main_exp} in a tabular form for more detailed comparisons.
We also performed a one-sided paired t-test over the 5 folds for CUNEs vs VNNs and CUNEs vs JADE. On synthetic datasets, CUNEs' improvements are statistically significant for all datasets and label sizes ($p \leq 0.009$), except for multiclass with 1600 labelled samples, where JADE performs comparably. On real datasets, CUNEs significantly outperform JADE at every label size on both superclass tasks ($p \leq 0.010$), and at 10, 100 and 200 labels per class on rhythm ($p \leq 0.037$). Against VNNs, the gains are significant from 50 labels per class onwards on all three ECG tasks ($p \leq 0.046$). At 10–20 labels per class the two are comparable. The test averaged over budgets is significant in all comparisons ($p \leq 0.007$).

\begin{table*}[t]
\centering
\caption{Balanced test accuracy (\%, mean $\pm$ SD over 5 folds) of every method in Figure~3. Synthetic tasks ($N = 20$, $T = 4000$): budget = total number of labelled samples, chance 50\% (degenerate, needle) and 25\% (multiclass). ECG tasks: budget = labelled records per class, chance 20\%. Best mean per row in bold.}
\label{tab:main_results}
\footnotesize
\setlength{\tabcolsep}{3pt}
\begin{tabular}{rcccccccc}
\toprule
Budget & \begin{tabular}[c]{@{}c@{}}CUNE\\(learned)\end{tabular} & \begin{tabular}[c]{@{}c@{}}CUNE\\(identity)\end{tabular} & VNN & SISR & \begin{tabular}[c]{@{}c@{}}Raw\\Feat.\end{tabular} & PCA & FastICA & JADE \\
\midrule
\multicolumn{9}{l}{\textit{Degenerate (synthetic, labelled samples)}} \\
25 & \textbf{65.1} $\pm$ 6.3 & 58.5 $\pm$ 2.4 & 52.6 $\pm$ 2.3 & -- & 51.1 $\pm$ 1.6 & 51.5 $\pm$ 1.4 & 51.7 $\pm$ 1.0 & 51.8 $\pm$ 1.3 \\
50 & \textbf{74.4} $\pm$ 3.1 & 65.6 $\pm$ 2.2 & 53.8 $\pm$ 1.1 & -- & 53.2 $\pm$ 1.4 & 53.7 $\pm$ 1.5 & 55.9 $\pm$ 2.2 & 55.2 $\pm$ 2.5 \\
100 & \textbf{79.8} $\pm$ 1.7 & 72.2 $\pm$ 3.1 & 58.7 $\pm$ 2.0 & -- & 58.9 $\pm$ 2.7 & 59.0 $\pm$ 2.4 & 77.9 $\pm$ 2.8 & 72.9 $\pm$ 1.7 \\
200 & \textbf{85.7} $\pm$ 1.3 & 77.7 $\pm$ 1.2 & 68.3 $\pm$ 2.8 & -- & 66.8 $\pm$ 2.7 & 69.2 $\pm$ 3.4 & 84.9 $\pm$ 1.7 & 80.6 $\pm$ 1.4 \\
400 & \textbf{90.4} $\pm$ 1.6 & 83.0 $\pm$ 1.1 & 80.1 $\pm$ 1.3 & -- & 78.1 $\pm$ 0.7 & 78.6 $\pm$ 1.1 & 88.2 $\pm$ 0.7 & 83.2 $\pm$ 0.7 \\
1600 & \textbf{95.5} $\pm$ 0.5 & 92.6 $\pm$ 0.9 & 92.7 $\pm$ 1.2 & -- & 93.4 $\pm$ 0.4 & 93.6 $\pm$ 0.5 & 93.4 $\pm$ 0.6 & 93.3 $\pm$ 0.5 \\
\midrule
\multicolumn{9}{l}{\textit{Needle (synthetic, labelled samples)}} \\
25 & \textbf{81.7} $\pm$ 4.3 & 72.4 $\pm$ 4.9 & 53.5 $\pm$ 2.1 & -- & 51.0 $\pm$ 1.3 & 52.0 $\pm$ 1.4 & 51.1 $\pm$ 1.2 & 51.1 $\pm$ 0.9 \\
50 & \textbf{86.1} $\pm$ 1.3 & 81.3 $\pm$ 1.9 & 54.5 $\pm$ 2.8 & -- & 53.7 $\pm$ 1.3 & 53.9 $\pm$ 1.3 & 59.3 $\pm$ 5.8 & 60.0 $\pm$ 5.2 \\
100 & 90.3 $\pm$ 1.2 & 84.8 $\pm$ 1.6 & 59.2 $\pm$ 3.1 & -- & 58.2 $\pm$ 2.0 & 59.5 $\pm$ 2.1 & \textbf{90.8} $\pm$ 0.9 & 85.6 $\pm$ 1.7 \\
200 & \textbf{92.7} $\pm$ 0.8 & 86.7 $\pm$ 1.2 & 76.9 $\pm$ 3.0 & -- & 69.3 $\pm$ 1.5 & 69.9 $\pm$ 3.9 & 91.9 $\pm$ 0.9 & 88.2 $\pm$ 0.8 \\
400 & \textbf{94.9} $\pm$ 1.1 & 91.1 $\pm$ 0.6 & 88.4 $\pm$ 0.8 & -- & 87.0 $\pm$ 1.3 & 86.5 $\pm$ 1.4 & 92.8 $\pm$ 1.1 & 89.7 $\pm$ 0.9 \\
1600 & \textbf{97.9} $\pm$ 0.5 & 96.2 $\pm$ 0.7 & 96.0 $\pm$ 0.8 & -- & 96.1 $\pm$ 0.6 & 96.1 $\pm$ 0.5 & 96.6 $\pm$ 0.5 & 96.0 $\pm$ 0.4 \\
\midrule
\multicolumn{9}{l}{\textit{Multiclass (synthetic, labelled samples)}} \\
25 & \textbf{46.3} $\pm$ 4.8 & 42.4 $\pm$ 3.9 & 26.8 $\pm$ 1.4 & -- & 27.4 $\pm$ 1.0 & 27.3 $\pm$ 1.4 & 27.6 $\pm$ 1.7 & 27.6 $\pm$ 1.4 \\
50 & \textbf{58.4} $\pm$ 8.6 & 47.7 $\pm$ 4.7 & 27.8 $\pm$ 1.6 & -- & 30.3 $\pm$ 2.4 & 30.2 $\pm$ 1.5 & 29.5 $\pm$ 0.8 & 29.8 $\pm$ 1.0 \\
100 & \textbf{72.6} $\pm$ 3.9 & 55.7 $\pm$ 0.9 & 33.8 $\pm$ 1.5 & -- & 38.8 $\pm$ 1.6 & 39.7 $\pm$ 1.8 & 51.2 $\pm$ 1.5 & 52.6 $\pm$ 1.7 \\
200 & \textbf{81.8} $\pm$ 1.9 & 62.8 $\pm$ 2.3 & 53.3 $\pm$ 1.4 & -- & 52.1 $\pm$ 1.8 & 52.9 $\pm$ 1.0 & 67.7 $\pm$ 1.1 & 69.2 $\pm$ 1.3 \\
400 & \textbf{85.2} $\pm$ 0.3 & 75.9 $\pm$ 0.9 & 75.0 $\pm$ 1.9 & -- & 73.5 $\pm$ 1.0 & 73.8 $\pm$ 1.2 & 75.6 $\pm$ 1.0 & 77.6 $\pm$ 0.6 \\
1600 & 91.2 $\pm$ 0.8 & 90.5 $\pm$ 0.5 & 90.1 $\pm$ 0.5 & -- & 91.8 $\pm$ 1.0 & \textbf{92.1} $\pm$ 1.1 & 91.4 $\pm$ 0.4 & 91.9 $\pm$ 0.4 \\
\midrule
\multicolumn{9}{l}{\textit{PTB-XL, superclass (labelled records per class)}} \\
10 & 32.7 $\pm$ 2.6 & \textbf{35.0} $\pm$ 1.9 & 32.1 $\pm$ 3.0 & 30.7 $\pm$ 3.9 & 29.6 $\pm$ 2.3 & 28.8 $\pm$ 3.8 & 26.7 $\pm$ 4.4 & 27.6 $\pm$ 3.1 \\
20 & 36.9 $\pm$ 1.7 & \textbf{37.3} $\pm$ 1.4 & 36.9 $\pm$ 0.9 & 32.1 $\pm$ 2.1 & 30.8 $\pm$ 1.3 & 31.1 $\pm$ 3.2 & 26.6 $\pm$ 3.5 & 28.6 $\pm$ 2.8 \\
50 & 43.9 $\pm$ 2.6 & \textbf{44.8} $\pm$ 1.2 & 40.1 $\pm$ 1.3 & 37.6 $\pm$ 4.1 & 33.3 $\pm$ 1.4 & 35.1 $\pm$ 2.3 & 31.7 $\pm$ 1.3 & 31.2 $\pm$ 1.9 \\
100 & 47.1 $\pm$ 2.1 & \textbf{48.3} $\pm$ 1.1 & 43.0 $\pm$ 1.7 & 41.1 $\pm$ 2.1 & 35.9 $\pm$ 3.3 & 36.1 $\pm$ 0.7 & 32.3 $\pm$ 1.5 & 32.2 $\pm$ 2.0 \\
200 & \textbf{50.4} $\pm$ 1.5 & 50.2 $\pm$ 0.7 & 45.4 $\pm$ 1.5 & 43.0 $\pm$ 2.2 & 39.2 $\pm$ 1.0 & 37.7 $\pm$ 1.9 & 34.3 $\pm$ 0.6 & 35.3 $\pm$ 1.5 \\
\midrule
\multicolumn{9}{l}{\textit{Chapman, superclass (labelled records per class)}} \\
10 & \textbf{36.5} $\pm$ 2.4 & 34.2 $\pm$ 2.0 & 35.7 $\pm$ 3.8 & 34.4 $\pm$ 2.7 & 28.1 $\pm$ 3.2 & 30.0 $\pm$ 2.9 & 25.7 $\pm$ 4.4 & 26.5 $\pm$ 3.4 \\
20 & 39.7 $\pm$ 1.8 & \textbf{40.6} $\pm$ 1.8 & 39.6 $\pm$ 1.3 & 35.7 $\pm$ 2.2 & 29.7 $\pm$ 4.7 & 32.9 $\pm$ 1.4 & 30.3 $\pm$ 3.3 & 30.4 $\pm$ 2.7 \\
50 & 44.0 $\pm$ 1.6 & \textbf{44.4} $\pm$ 1.5 & 43.1 $\pm$ 1.7 & 41.5 $\pm$ 1.7 & 32.1 $\pm$ 2.4 & 34.3 $\pm$ 1.4 & 35.0 $\pm$ 2.2 & 33.6 $\pm$ 2.3 \\
100 & \textbf{48.6} $\pm$ 1.2 & 47.5 $\pm$ 2.2 & 45.8 $\pm$ 1.5 & 44.5 $\pm$ 1.4 & 35.4 $\pm$ 1.0 & 36.2 $\pm$ 1.5 & 38.6 $\pm$ 0.6 & 34.9 $\pm$ 1.2 \\
200 & \textbf{51.1} $\pm$ 1.1 & \textbf{51.1} $\pm$ 1.1 & 48.7 $\pm$ 1.1 & 47.7 $\pm$ 1.6 & 38.7 $\pm$ 1.5 & 37.9 $\pm$ 1.5 & 38.9 $\pm$ 0.5 & 36.5 $\pm$ 1.1 \\
\midrule
\multicolumn{9}{l}{\textit{Chapman, rhythm (labelled records per class)}} \\
10 & 30.7 $\pm$ 1.8 & 27.8 $\pm$ 2.4 & 28.7 $\pm$ 3.2 & \textbf{31.1} $\pm$ 1.1 & 27.1 $\pm$ 3.5 & 25.9 $\pm$ 4.0 & 27.7 $\pm$ 2.3 & 26.0 $\pm$ 4.0 \\
20 & 33.1 $\pm$ 2.2 & 32.5 $\pm$ 3.3 & 32.8 $\pm$ 2.2 & \textbf{35.2} $\pm$ 1.7 & 28.5 $\pm$ 3.1 & 27.9 $\pm$ 2.2 & 30.0 $\pm$ 2.9 & 33.1 $\pm$ 3.1 \\
50 & 37.6 $\pm$ 2.2 & \textbf{38.3} $\pm$ 3.1 & 36.1 $\pm$ 3.1 & 37.0 $\pm$ 2.9 & 33.7 $\pm$ 2.9 & 29.3 $\pm$ 1.2 & 34.6 $\pm$ 1.5 & 35.7 $\pm$ 2.3 \\
100 & 41.2 $\pm$ 2.8 & 42.4 $\pm$ 1.9 & 39.1 $\pm$ 0.9 & 40.2 $\pm$ 1.8 & \textbf{42.7} $\pm$ 0.7 & 30.1 $\pm$ 1.8 & 35.3 $\pm$ 1.4 & 37.0 $\pm$ 2.1 \\
200 & 45.4 $\pm$ 0.8 & 44.2 $\pm$ 0.6 & 40.2 $\pm$ 0.6 & 40.5 $\pm$ 2.0 & \textbf{51.2} $\pm$ 1.8 & 32.2 $\pm$ 1.5 & 37.4 $\pm$ 0.6 & 38.4 $\pm$ 0.6 \\
\bottomrule
\end{tabular}
\end{table*}

\end{document}